\documentclass[10pt,a4paper]{article}
\usepackage{fontspec}
\usepackage[margin=1in]{geometry}
\usepackage[expansion=false]{microtype}
\usepackage{amsmath,amssymb,graphicx,booktabs,tabularx,array,multirow,longtable,colortbl,xcolor,tikz,placeins}
\usetikzlibrary{arrows.meta,positioning,fit,calc}
\definecolor{BrandPurple}{HTML}{660874}
\definecolor{BrandTint}{HTML}{F1E9F2}
\usepackage{titlesec}
\titleformat{\section}{\normalfont\Large\bfseries\color{BrandPurple}}{\thesection}{1em}{}
\titleformat{\subsection}{\normalfont\large\bfseries\color{BrandPurple}}{\thesubsection}{1em}{}
\titleformat{\subsubsection}{\normalfont\normalsize\bfseries\color{BrandPurple}}{\thesubsubsection}{1em}{}
\IfFontExistsTF{Liberation Serif}{\newfontfamily\coverabstractfont{Liberation Serif}}{\IfFontExistsTF{texgyretermes-regular.otf}{\newfontfamily\coverabstractfont{texgyretermes-regular.otf}}{\newfontfamily\coverabstractfont{lmroman10-regular.otf}}}
\definecolor{CoverRoleInk}{HTML}{193D59}
\newfontfamily\coverrolefont{texgyreheros-regular.otf}[BoldFont=texgyreheros-bold.otf]
\newsavebox{\coverabstractbox}
\usepackage[numbers,sort&compress]{natbib}
\usepackage{caption,needspace}
\usepackage{tcolorbox}
\newtcolorbox{surveybox}[1]{
  title={#1},fonttitle=\bfseries,coltitle=white,
  colbacktitle=BrandPurple,colframe=BrandPurple,colback=BrandTint,
  boxrule=.8pt,arc=4pt,boxsep=0pt,left=10pt,right=10pt,
  lefttitle=10pt,righttitle=10pt,toptitle=4pt,bottomtitle=4pt,
  top=6pt,bottom=6pt,before skip=6pt,after skip=7pt
}
\usepackage[colorlinks=true,linkcolor=BrandPurple,citecolor=BrandPurple,urlcolor=BrandPurple]{hyperref}
\usepackage{url}
\newcolumntype{Y}{>{\raggedright\arraybackslash}X}
\ifdefined\CtwoTableSetup\else
\newcommand{\CtwoTableSetup}[1][3.3pt]{%
  \small\setlength{\tabcolsep}{#1}%
  \renewcommand{\arraystretch}{1.16}%
  \renewcommand{\multirowsetup}{\centering}%
}
\newcolumntype{G}{!{\color{BrandPurple!32}\vrule width .35pt}}
\newcommand{\CtwoTableHead}[1]{\textcolor{BrandPurple!85!black}{\textbf{#1}}}
\newcommand{\CtwoBest}[1]{\cellcolor{BrandPurple!19}\textbf{#1}}
\newcommand{\CtwoSecond}[1]{\cellcolor{BrandPurple!8}\underline{#1}}
\newcommand{\CtwoSpot}[1]{\cellcolor{BrandPurple!10}\textbf{#1}}
\newcommand{\CtwoTableNote}[1]{%
  \par\smallskip\noindent\begin{minipage}{\linewidth}\raggedright\footnotesize
  \textit{Note.}\enspace#1\end{minipage}\par
}

\newcommand{\CtwoStage}[2]{%
  \tikz[baseline=(step.base)]{\node[circle,fill=BrandPurple!13,text=BrandPurple,%
    font=\sffamily\bfseries\scriptsize,inner sep=0pt,minimum size=10pt] (step) {#1};}%
  \nobreakspace\textbf{#2}%
}
\colorlet{CtwoRouteDirect}{black!8}
\colorlet{CtwoRouteCode}{BrandPurple!23}
\colorlet{CtwoRouteHybrid}{BrandPurple!12}
\colorlet{CtwoRouteReview}{black!16}
\newcommand{\CtwoRoute}[1]{%
  {\setlength{\fboxsep}{1.3pt}\colorbox{CtwoRoute#1}{%
    \sffamily\bfseries\footnotesize\textcolor{BrandPurple!80!black}{#1}}}%
}
\newcommand{\CtwoShift}[2]{\mbox{\ensuremath{#1\mathrel{\textcolor{BrandPurple}{\to}}#2}}}
\newcommand{\CtwoSignedBar}[2]{%
  \begin{tikzpicture}[x=36pt,baseline=-.45ex]
    \pgfmathsetmacro{\endpoint}{max(-.5,min(.5,.5*(#1)/(#2)))}%
    \path[use as bounding box] (-.5,-2pt) rectangle (.5,2pt);
    \draw[black!20,line width=.35pt] (-.5,0) -- (.5,0);
    \ifdim\endpoint pt<0pt\colorlet{CtwoBarInk}{black!55}%
    \else\colorlet{CtwoBarInk}{BrandPurple!77}\fi
    \draw[CtwoBarInk,line width=2.55pt] (0,0) -- (\endpoint,0);
    \draw[black!65,line width=.45pt] (0,-1.9pt) -- (0,1.9pt);
  \end{tikzpicture}%
}
\newcommand{\CtwoDelta}[3]{\shortstack[c]{#3\\[.5pt]\CtwoSignedBar{#1}{#2}}}
\newcommand{\CtwoRange}[2]{%
  \begin{tikzpicture}[x=.42pt,baseline=-.35ex]
    \path[use as bounding box] (-2,-2pt) rectangle (102,2pt);
    \draw[black!24,line width=.45pt] (0,0) -- (100,0);
    \draw[BrandPurple,line width=.75pt] (#1,0) -- (#2,0);
    \draw[BrandPurple,fill=white,line width=.55pt] (#1,0) circle (1.35pt);
    \fill[BrandPurple] (#2,0) circle (1.35pt);
  \end{tikzpicture}%
}
\newcommand{\CtwoRate}[2]{\shortstack[c]{\CtwoShift{#1}{#2}\\[.5pt]\CtwoRange{#1}{#2}}}
\fi

\newcommand{\phead}[1]{\smallskip\noindent\textbf{#1.}\quad}

\title{\textbf{Coding2Anything}}
\hypersetup{pdftitle={Coding2Anything}}
\author{}\date{}
\begin{document}

\nocite{r1,r2,r3,r4,r5,r6,r7,r8,r9,r10,r11,r12,r13,r14,r15,r16,r17,r18,r19,r20,r21,r22,r23,r24,r25,r26,r27,r28,r29,r30,r31,r32,r33,r34,r35,r36,r37,r38,r39,r40,r41,r42,r43,r44,r45,r46,r47,r48,r49,r50,r51,r52,r53,r54,r55,r56,r57,r58,r59,r60,r61,r62,r63,r64,r65,r66,r67,r68,r69,r70,r71,r72,r73,r74,r75,r76,r77,r78,r79,r80,r81,r82,r83,r84,r85,r86,r87,r88,r89,r90,r91,r92,r93,r94,r95,r96,r97,r98,r99,r100,r101,r102,r103,r104,r105,r106,r107,r108,r109,r110,r111,r112,r113,r114,r115,r116,r117,r118,r119,r120,r121,r122,r123,r124,r125,r126,r127,r128,r129,r130,r131,r132,r133,r134,r135,r136,r137,r138,r139,r140,r141,r142,r143,r144,r145,r146,r147,r148,r149,r150,r151,r152,r153,r154,r155,r156,r157,r158,r159,r160,r161,r162,r163,r164,r165,r166,r167,r168,r169,r170,r171,r172,r173,r174,r175,r176,r177}
\thispagestyle{empty}
\AddToHookNext{shipout/foreground}{%
  \put(46,-453){}%
}
\noindent\begin{tikzpicture}[remember picture,overlay]
\node[anchor=north west,inner sep=0pt] at (current page.north west)
  {\includegraphics[width=\paperwidth,height=\paperheight]{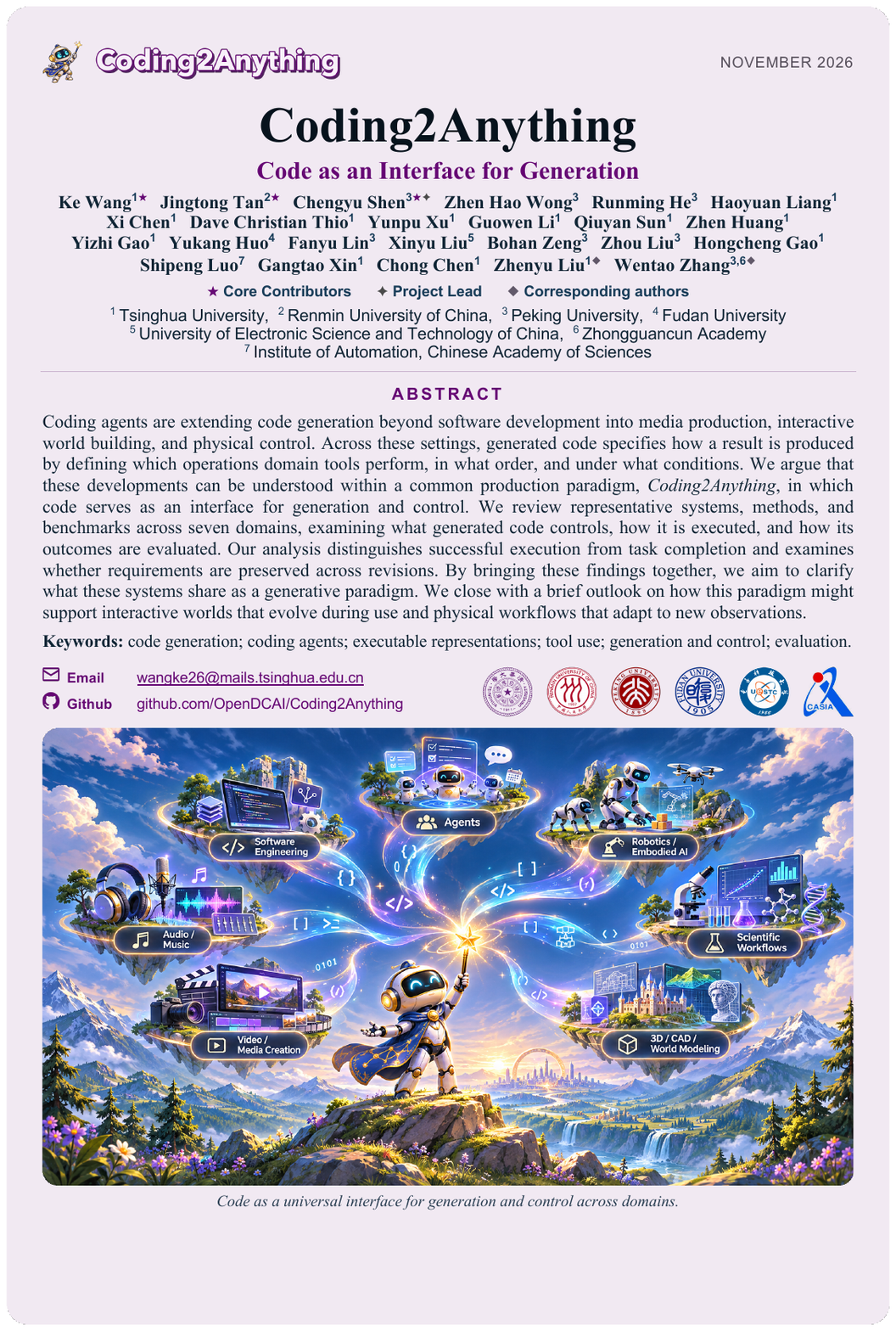}};
\end{tikzpicture}\null
\clearpage
\tableofcontents
\clearpage
\section{Introduction}\label{sec:intro}

A language model can explain a mathematical argument, describe a mechanical part, or outline a simulation. In practice, a mathematician may need a proof that a checker can verify, an engineer may need a part that can be edited, and a researcher may need a simulation that can be rerun. Specialists have long written programs to produce such results. Coding agents can now take on part of that work by writing task-specific programs, executing them in existing tools, and revising them in response to what happens.

Mathematical formalization makes the role of code especially clear. To formalize an existing proof in Lean, the agent must express its definitions, lemmas, and derivations in a form that the proof assistant can check. Anthropic reports that a team of agents based on Claude Fable 5.2 reproduced a Lean formalization of Fermat's Last Theorem, using intermediate statements and lemmas supplied from an earlier formalization~\cite{r151}. The formal proof is the deliverable, and the proof checker provides feedback as the agents work toward it.

Code can also serve as a means of production. In BenchCAD, agents write CAD code that a geometry engine executes to reconstruct a part from multiple views \cite{openai2026gpt6astra}. In a separate engineering demonstration, GPT-6.2 Astra wrote a Python solver to simulate tire and suspension dynamics and animated the results in Blender \cite{openai2026gpt62astra}. The first workflow uses code to specify a construction. The second uses code to carry out a computation whose results feed another production tool. Both raise a practical question. If a user changes a dimension or a simulation parameter, can the agent revise the result while preserving the requirements that still apply?

\subsection{From Coding Agents to Domain Tasks}

A coding agent can write programs, call tools directly, and act through a graphical interface. We use \textbf{Coding2Anything} to study how such agents apply general-purpose foundation models to domain-specific tasks, with particular attention to what becomes possible when agents can generate, run, and revise executable programs. Some tasks explicitly require a program or formal proof. Others can be completed through several interfaces, making it possible to compare when writing code improves the result.

Consider a user who asks an agent to increase the distance between two holes in an existing bracket while preserving its thickness and outer dimensions. The agent could edit the part through the CAD interface or write a script that changes the relevant parameters. Both routes can be evaluated against the same geometric requirements. The comparison becomes more informative when the user returns with a second request. The agent must work from the part it actually delivered, identify the affected dimensions, and check both the new requirement and the earlier constraints. This example motivates three questions.

\begin{surveybox}{Key Questions}
\begin{tabularx}{\linewidth}{@{}>{\bfseries}l@{\hspace{.55em}}Y@{}}
Q1. & \textbf{What capabilities can coding make available to an agent?} Section~\ref{sec:foundation} examines how executable programs let agents use capabilities already present in proof assistants, geometry kernels, simulators, and other domain tools. \\[3pt]
Q2. & \textbf{How do agents realize those capabilities?} Section~\ref{sec:method} traces how agents plan, write, run, verify, and revise programs. It examines how the harness determines what the model can do and observe, and how post-training changes how it uses those opportunities. \\[3pt]
Q3. & \textbf{How can the contribution of coding be measured?} Section~\ref{sec:eval} examines task completion, preservation through edits, and reuse on new tasks, and asks how to distinguish effects of the model, interface, execution environment, and budget. \\
\end{tabularx}
\end{surveybox}

\begin{figure}[htbp]
\centering
\includegraphics[width=\linewidth]{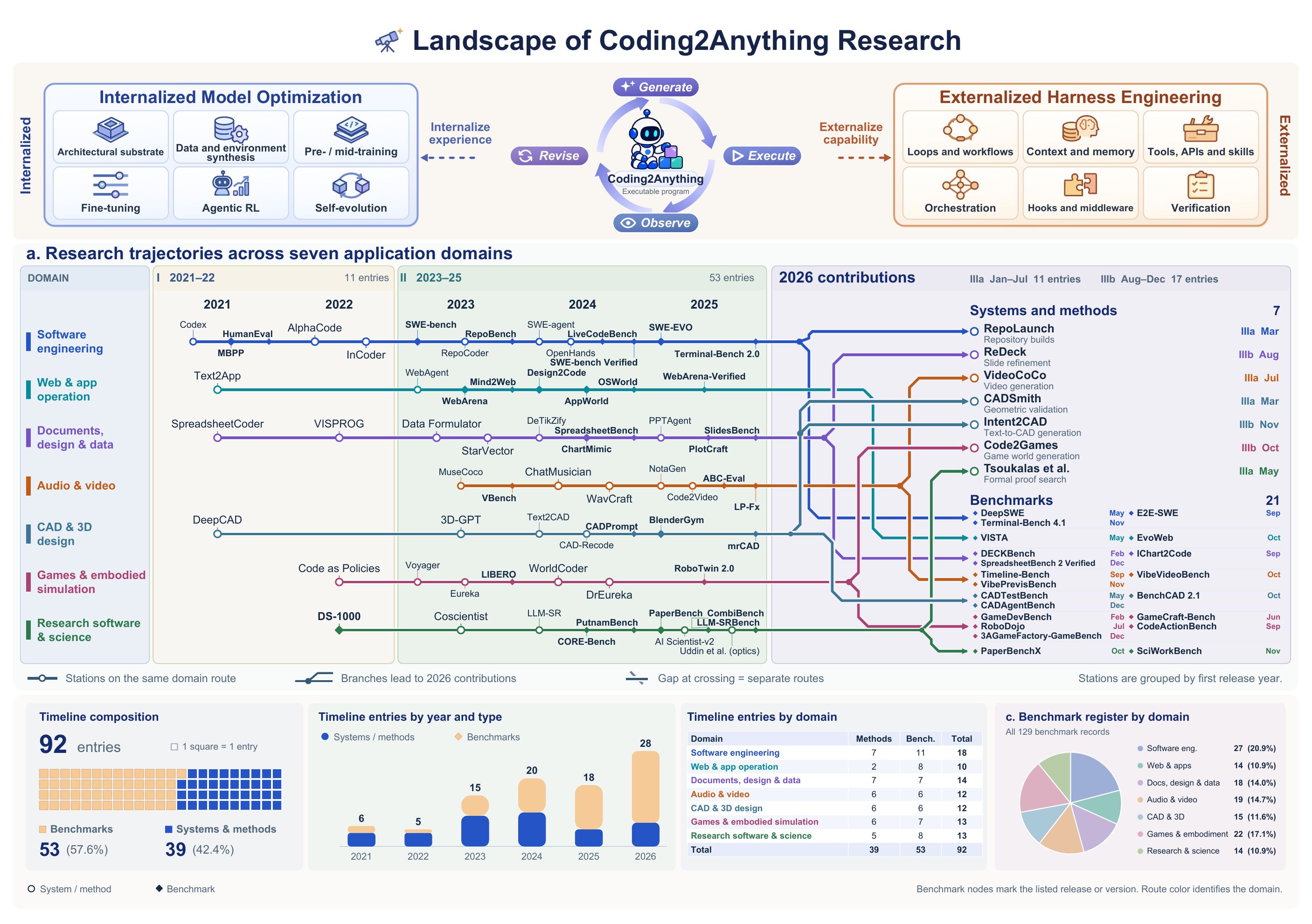}
\caption{Landscape of Coding2Anything research, 2021--2026. The timeline maps 92 selected entries (39 systems and methods, 53 benchmarks) across seven application domains. Colored tracks group entries by domain, with branches leading to selected 2026 contributions. The lower panels summarize the timeline and show the domain distribution of the separate 129-record benchmark register.}\label{fig:evolution}
\end{figure}

Figure~\ref{fig:evolution} traces representative systems and benchmarks across seven domains, showing how these questions recur as the work expands from individual programs to editable artifacts and interactive environments.

\subsection{Coding as an Interface to Domain Capabilities}

Code connects a model's decisions to operations that a domain system can carry out. It gives the agent a way to specify which objects to act on, how to compute intermediate values, which operations to compose, and how to respond to the results. In the bracket example, a program can express the requested hole spacing and the dimensions that should stay fixed. The geometry kernel rebuilds the solid and makes the resulting dimensions available for inspection.

The program can play several roles in this process. It can be the deliverable, as with a Lean proof or an implementation. It can specify an artifact that a domain engine constructs, as with a parametric CAD model or a scene description. It can also coordinate existing components, for example by passing outputs from a numerical solver to a visualization tool. These roles can coexist in one workflow. What matters is which task decisions the agent places in code and which operations the executor supplies.

Execution gives the agent evidence it can act on. A proof checker can identify an unresolved goal, a geometry kernel can report a violated constraint, and a simulator can expose unexpected behavior. The agent can use that evidence to revise a program and check the affected requirements again. A harness determines which actions and observations are available during this process. Post-training can improve the model's ability to choose actions, interpret diagnostics, and revise its work. This cycle of programming, execution, and revision is how an agent can turn a general capability into repeated performance on a domain task.

\Needspace{8\baselineskip}
\phead{Three implications of the interface view}
First, code extends an agent's reach when the program can express the user's requirements and invoke the operations that realize them (Section~\ref{sec:foundation}). Second, the quality of execution feedback shapes what the agent can repair in the current task and what it can learn for later tasks (Section~\ref{sec:method}). Third, execution confirms that the program ran. Delivery, task satisfaction, preservation through edits, and gains from reuse each require their own checks. Comparisons with matched tool access and budgets help establish what the coding interface contributes (Section~\ref{sec:eval}).

\subsection{Research Claims and Positioning}

The survey is organized around three claims that can be examined against published evidence.

\begin{enumerate}
\item \textbf{Code can expand the set of tasks an agent can complete.} When a domain tool exposes useful operations, a generated program can compose those operations into a procedure specific to the user's request. The evidence is the artifact or state produced by running the procedure and checking it against the task requirements.
\item \textbf{Editable programs can improve performance across revisions.} When a program records the dependencies affected by an edit, the agent can change the relevant part and rerun the checks that still matter. In the bracket example, that means measuring the new hole spacing and checking that the original thickness and outer dimensions survived. Evidence for reuse extends this test to a new task and measures what carrying forward the program or procedure contributes.
\item \textbf{The benefit of coding depends on the task and the system that executes it.} To estimate that benefit, comparisons should hold the model, task, available operations, and budget as comparable as possible while varying the action interface. Separate comparisons can vary the harness or the training procedure. Task acceptance, preservation through revision, time, and retries together show where a coding route pays off.
\end{enumerate}

Existing surveys examine code-enabled agents, agent harnesses, multimodal code intelligence, and agentic artifact creation~\cite{r10,r11,r12,r13}. Recent surveys also examine how GUI actions are executed and evaluated across platforms (P13) and how video models render programmatic or simulated structure specified upstream (P19). Table~\ref{tab:related} positions our survey alongside these and related reviews. Our contribution is a common analysis across seven domains that follows the program from the requirements it expresses, through the operations the executor supplies, to the evidence used to accept the result. We use that analysis to organize methods, interpret benchmarks and empirical comparisons, and identify open problems that recur across applications.

\begin{table}[!t]
\centering
\caption{Positioning of Coding2Anything among 32 representative surveys.}
\label{tab:related}
\begingroup\CtwoTableSetup[2.35pt]
\scriptsize
\renewcommand{\arraystretch}{1.13}
\newcommand{\posF}{\textcolor{BrandPurple}{\ensuremath{\checkmark}}}
\newcommand{\posP}{\textcolor{black!63}{\ensuremath{\circ}}}
\newcommand{\posN}{\textcolor{black!50}{\textendash}}
\newcommand{\posU}{\textcolor{black!60}{\ensuremath{\diamond}}}
\begin{tabularx}{\linewidth}{@{}YcG*{7}{c}G*{6}{c}@{}}
\toprule
& & \multicolumn{7}{c}{\CtwoTableHead{Application scope}} & \multicolumn{6}{c}{\CtwoTableHead{Analytical emphasis}}\\
\cmidrule(lr){3-9}\cmidrule(l){10-15}
\CtwoTableHead{Survey} & \CtwoTableHead{Year} &
\CtwoTableHead{SE} & \CtwoTableHead{Web} & \CtwoTableHead{Doc} & \CtwoTableHead{A/V} & \CtwoTableHead{CAD} & \CtwoTableHead{Emb} & \CtwoTableHead{Sci} &
\shortstack{\CtwoTableHead{Code}\\\CtwoTableHead{role}} &
\shortstack{\CtwoTableHead{Exec.}\\\CtwoTableHead{verify}} &
\shortstack{\CtwoTableHead{Exec.}\\\CtwoTableHead{learn}} &
\shortstack{\CtwoTableHead{Cross-}\\\CtwoTableHead{domain}} &
\shortstack{\CtwoTableHead{Edit}\\\CtwoTableHead{retain}} &
\shortstack{\CtwoTableHead{Reuse/}\\\CtwoTableHead{transfer}}\\[2pt]
\midrule
\rowcolor{BrandPurple!7}\multicolumn{15}{@{}l@{}}{\strut\enspace\textbf{Code generation and software engineering}}\\
LLMs for Code Generation \href{https://arxiv.org/abs/2406.00515v2}{[P01]} & 2024 & \posF & \posN & \posP & \posN & \posN & \posN & \posN & \posP & \posF & \posF & \posN & \posU & \posP\\
LLMs for Software Engineering \href{https://doi.org/10.1145/3695988}{[P02]} & 2024 & \posF & \posP & \posN & \posN & \posN & \posN & \posN & \posP & \posP & \posP & \posN & \posU & \posP\\
AI Repair and Code Generation \href{https://arxiv.org/html/2411.07586v1}{[P03]} & 2024 & \posF & \posN & \posN & \posN & \posN & \posN & \posN & \posN & \posF & \posP & \posN & \posP & \posP\\
Automatic Programming \href{https://doi.org/10.1145/3708519}{[P04]} & 2025 & \posF & \posN & \posN & \posN & \posN & \posN & \posN & \posP & \posF & \posP & \posN & \posP & \posP\\
Code Generation with LLM Agents \href{https://arxiv.org/html/2508.00083v2}{[P05]} & 2025 & \posF & \posN & \posP & \posN & \posN & \posN & \posN & \posP & \posF & \posP & \posN & \posP & \posP\\
Code Intelligence Benchmarks \href{https://doi.org/10.1145/3800957}{[P06]} & 2026 & \posF & \posP & \posP & \posN & \posN & \posN & \posP & \posP & \posF & \posN & \posP & \posU & \posP\\
Neural Synthesis to Auto. Dev. \href{https://doi.org/10.1007/s10489-026-07230-0}{[P07]} & 2026 & \posF & \posP & \posP & \posN & \posN & \posN & \posP & \posP & \posF & \posU & \posP & \posP & \posP\\
\rowcolor{BrandPurple!7}\multicolumn{15}{@{}l@{}}{\strut\enspace\textbf{General agents, tools, and harnesses}}\\
If LLM Is the Wizard \href{https://arxiv.org/abs/2401.00812v2}{[P08]} & 2024 & \posF & \posP & \posP & \posP & \posU & \posF & \posP & \posF & \posF & \posF & \posP & \posU & \posP\\
LLM-Based Autonomous Agents \href{https://doi.org/10.1007/s11704-024-40231-1}{[P09]} & 2024 & \posP & \posP & \posP & \posP & \posP & \posF & \posF & \posP & \posP & \posF & \posP & \posU & \posP\\
Tools, Planning, Feedback Learning \href{https://arxiv.org/html/2406.05804v6}{[P10]} & 2024 & \posP & \posF & \posU & \posU & \posU & \posF & \posP & \posP & \posF & \posF & \posP & \posU & \posP\\
LLM Agents for Tool Learning \href{https://doi.org/10.1007/s41019-025-00296-9}{[P11]} & 2025 & \posP & \posF & \posP & \posP & \posN & \posF & \posP & \posP & \posF & \posP & \posP & \posU & \posP\\
Towards Long-Horizon Agents \href{https://doi.org/10.20944/preprints202607.1328.v1}{[P12]} & 2026 & \posF & \posF & \posP & \posP & \posN & \posP & \posP & \posP & \posF & \posF & \posF & \posP & \posF\\
\rowcolor{BrandPurple!7}\multicolumn{15}{@{}l@{}}{\strut\enspace\textbf{Web, GUI, and software operation}}\\
GUI Agents and Software Engineering~\href{https://arxiv.org/html/2608.09278v1}{[P13]} & 2026 & \posF & \posF & \posP & \posN & \posN & \posN & \posN & \posP & \posF & \posP & \posN & \posP & \posP\\
Agents for Computer Use \href{https://arxiv.org/abs/2501.16150}{[P14]} & 2025 & \posN & \posF & \posP & \posN & \posN & \posN & \posN & \posP & \posF & \posF & \posN & \posU & \posP\\
WebAgents \href{https://liangzrtvjivo.github.io/files/2025.kdd.webagentsurvey.pdf}{[P15]} & 2025 & \posN & \posF & \posN & \posN & \posN & \posN & \posN & \posP & \posP & \posF & \posN & \posU & \posP\\
\rowcolor{BrandPurple!7}\multicolumn{15}{@{}l@{}}{\strut\enspace\textbf{Documents, design, and data expression}}\\
NL Interfaces for Data Viz. \href{https://doi.org/10.1109/TVCG.2022.3148007}{[P16]} & 2023 & \posP & \posN & \posF & \posP & \posN & \posN & \posP & \posP & \posP & \posP & \posN & \posP & \posP\\
LLM-Based Data Visualization \href{https://doi.org/10.1007/s44163-026-02291-z}{[P17]} & 2026 & \posN & \posN & \posF & \posP & \posN & \posN & \posP & \posF & \posF & \posP & \posN & \posU & \posP\\
\rowcolor{BrandPurple!7}\multicolumn{15}{@{}l@{}}{\strut\enspace\textbf{Multimodal generation, audio, and video}}\\
Multimodal Generation and Editing \href{https://arxiv.org/abs/2405.19334v2}{[P18]} & 2024 & \posN & \posN & \posP & \posF & \posF & \posP & \posN & \posP & \posP & \posP & \posN & \posP & \posP\\
Video Models as Generative Renderers~\href{https://arxiv.org/html/2612.02428v1}{[P19]} & 2026 & \posN & \posN & \posN & \posF & \posP & \posF & \posN & \posF & \posF & \posF & \posP & \posF & \posF\\
NLP Methods for Symbolic Music \href{https://doi.org/10.1145/3714457}{[P20]} & 2025 & \posN & \posN & \posN & \posF & \posN & \posN & \posN & \posP & \posP & \posN & \posN & \posU & \posP\\
\rowcolor{BrandPurple!7}\multicolumn{15}{@{}l@{}}{\strut\enspace\textbf{CAD and 3D design}}\\
LLMs for Computer-Aided Design \href{https://doi.org/10.1145/3787499}{[P21]} & 2026 & \posN & \posN & \posN & \posN & \posF & \posN & \posN & \posF & \posF & \posP & \posN & \posU & \posU\\
AI-Driven 3D CAD Generation \href{https://doi.org/10.26599/CVM.2025.9450521}{[P22]} & 2026 & \posN & \posN & \posN & \posN & \posF & \posN & \posN & \posF & \posP & \posP & \posN & \posP & \posP\\
\rowcolor{BrandPurple!7}\multicolumn{15}{@{}l@{}}{\strut\enspace\textbf{Games, embodiment, and simulation}}\\
LLMs and Games \href{https://doi.org/10.1109/TG.2024.3461510}{[P23]} & 2024 & \posP & \posN & \posP & \posP & \posP & \posF & \posN & \posP & \posP & \posP & \posN & \posP & \posP\\
LLM-Based Game Agents \href{https://arxiv.org/html/2404.02039v5}{[P24]} & 2024 & \posN & \posN & \posN & \posN & \posN & \posF & \posP & \posP & \posP & \posF & \posN & \posN & \posF\\
LLMs and Intelligent Robots \href{https://doi.org/10.1007/s11370-024-00550-5}{[P25]} & 2024 & \posN & \posN & \posN & \posN & \posN & \posF & \posN & \posP & \posP & \posP & \posN & \posN & \posP\\
\rowcolor{BrandPurple!7}\multicolumn{15}{@{}l@{}}{\strut\enspace\textbf{Scientific workflows and research automation}}\\
Scientific LLMs and Discovery \href{https://aclanthology.org/2024.emnlp-main.498/}{[P26]} & 2024 & \posN & \posN & \posP & \posN & \posN & \posU & \posF & \posP & \posP & \posU & \posN & \posU & \posU\\
From Automation to Autonomy \href{https://aclanthology.org/2025.emnlp-main.895/}{[P27]} & 2025 & \posN & \posN & \posP & \posN & \posN & \posP & \posF & \posP & \posF & \posP & \posN & \posU & \posP\\
LLM-Based Data Science Agents \href{https://arxiv.org/html/2510.04023v1}{[P28]} & 2025 & \posP & \posP & \posF & \posN & \posN & \posN & \posP & \posP & \posF & \posP & \posN & \posP & \posP\\
Agents for Autonomous Science \href{https://doi.org/10.3390/superintelligence1020008}{[P29]} & 2026 & \posP & \posP & \posF & \posN & \posN & \posP & \posF & \posF & \posF & \posP & \posP & \posU & \posP\\
\rowcolor{BrandPurple!7}\multicolumn{15}{@{}l@{}}{\strut\enspace\textbf{Closest cross-domain perspectives}}\\
Code as Agent Harness \href{https://arxiv.org/html/2605.18747v1}{[P30]} & 2026 & \posF & \posF & \posP & \posN & \posP & \posF & \posF & \posF & \posF & \posF & \posF & \posP & \posF\\
Beyond NL2Code \href{https://arxiv.org/html/2606.15932v2}{[P31]} & 2026 & \posP & \posF & \posF & \posF & \posF & \posF & \posP & \posF & \posF & \posF & \posF & \posP & \posF\\
Agentic Artifact Creation \href{https://arxiv.org/html/2608.28122v1}{[P32]} & 2026 & \posF & \posF & \posF & \posF & \posF & \posF & \posF & \posP & \posF & \posP & \posF & \posF & \posF\\
\midrule
\rowcolor{BrandPurple!13}\textbf{\textcolor{BrandPurple}{Coding2Anything (this survey)}} & \textbf{2026} &
\posF & \posF & \posF & \posF & \posF & \posF & \posF &
\posF & \posF & \posF & \posF & \posF & \posF\\
\bottomrule
\end{tabularx}
\par\vspace{3pt}
\begin{minipage}{\linewidth}
\setlength{\parskip}{2pt}
\textbf{Legend.} \posF{} systematic treatment, \posP{} narrower treatment, \posN{} outside the primary review scope, \posU{} coverage unclear from the source. Survey IDs link to the sources. Years follow the linked venue or, for preprints, the first public version.\par
\textbf{Scope.} SE = software engineering, Web = web and software operation, Doc = documents, design and data, A/V = audio and video, CAD = CAD and 3D design, Emb = games, embodiment and simulation, Sci = scientific workflows.\par
\textbf{Emphasis.} Code role = code-mediated production or control, Exec. verify = execution and task verification, Exec. learn = learning from executable tasks or trajectories, Cross-domain = cross-family evaluation synthesis, Edit retain = preservation of still-valid requirements, Reuse/transfer = analysis of reuse or transfer or an explicit evaluation agenda.
\end{minipage}
\endgroup
\end{table}

\subsection{Scope and Organization}

This survey covers systems in which a model generates or revises an executable representation that specifies an artifact, defines an environment, or operates a system. The representation can be source code, a domain-specific language, a declarative specification with defined execution semantics, or an executable sequence of operations. The program can be a deliverable, an intermediate specification, or a way to coordinate other components. We include hybrid systems in which generated code controls part of the result. Direct generation, individual tool calls, and direct action prediction provide points of comparison. Symbolic scores, parameter vectors, and operation sequences illustrate the different kinds of control that interfaces can expose.

We follow these programs through seven domains: software engineering, web applications and software operation, document and data authoring, audio and video, CAD and 3D design, games and embodied simulation, and scientific workflows. In software engineering, the program often forms part of the deliverable. In other domains, an API updates records, a renderer produces images and sound, a geometry kernel constructs a part, or a controller moves a robot. Across these settings, we ask what the program specifies, what the tool executes, and how the result is checked.

Section~\ref{sec:foundation} presents the technical foundations and the review's selection methodology. Section~\ref{sec:method} examines how agents construct, execute, verify, and learn from programs. Section~\ref{sec:eval} compares benchmarks and empirical evidence. Section~\ref{sec:apps} follows the interface into seven application domains and examines how each workflow produces and validates its deliverables. Section~\ref{sec:open} develops open questions on reliability, persistent projects, transfer, and cost. Section~7 concludes.

\FloatBarrier
\section{Foundations of Coding2Anything}\label{sec:foundation}\label{sec:scope}
Why ask a model to write a program? Consider two requests about the same monthly report. The first asks for a ranking across workbooks with inconsistent formats. An analyst or an agent could work through the files one at a time. A generated procedure gives the model another route: normalize the sheets, join their records, and recalculate the ranking under explicit rules. The second request asks for the corrected workbook itself. A model that can only return text can describe the edits. A runnable script with workbook access can apply them, recalculate the formulas, and return the saved file. The difference is what the system can deliver.

\subsection{From code generation to Coding2Anything}
Coding2Anything studies the use of generated programs to solve domain tasks. Sometimes a program changes how a system reaches an existing outcome. A route-planning model can propose a tour in text, or encode the objective and constraints and delegate the search to an optimizer. A design agent can move individual curves, or change a dimension in a constrained sketch and let the solver update connected curves. These routes can be compared on solution quality, dependencies preserved, or human and computational work required.

\begin{figure}[t]\centering
\includegraphics[width=\linewidth]{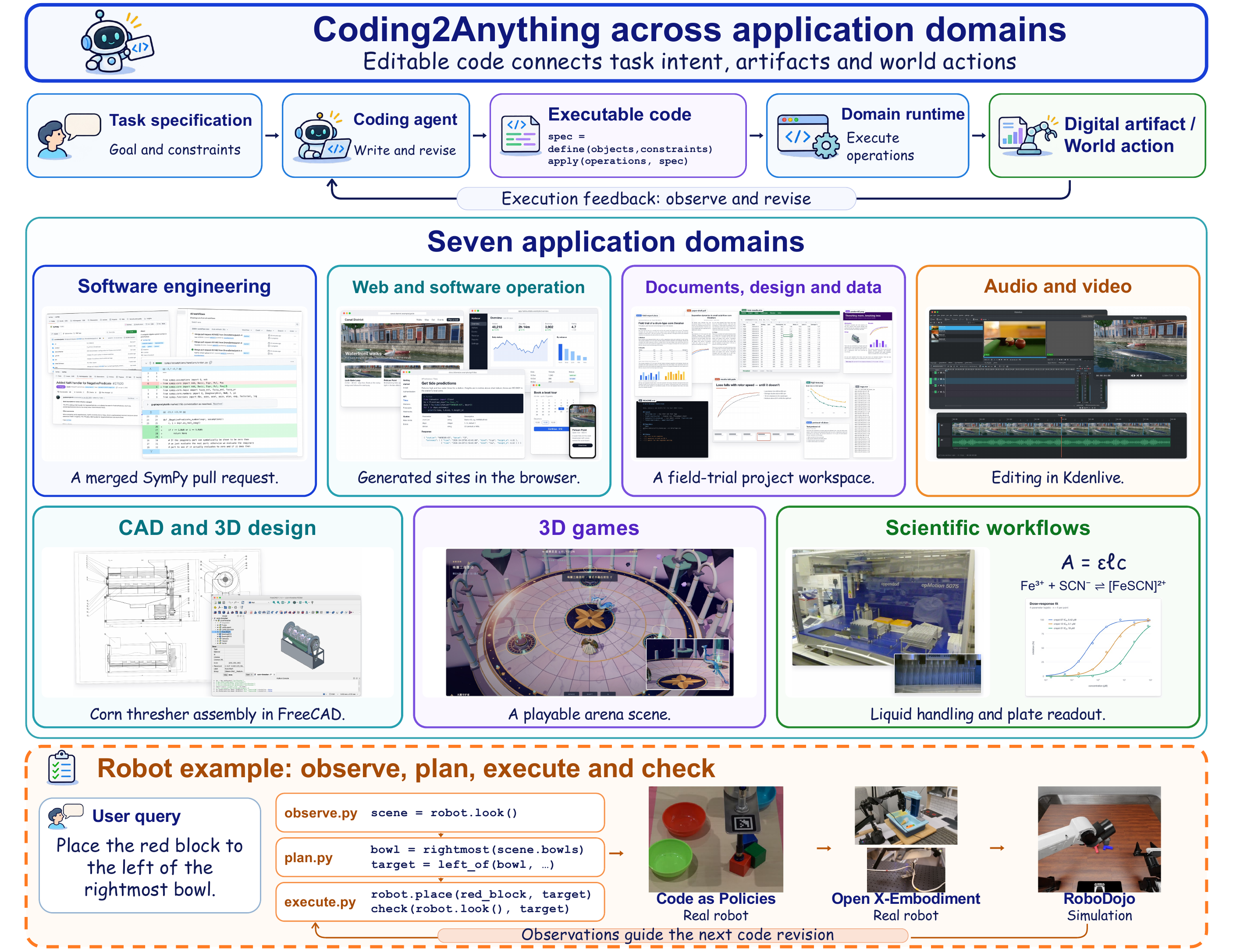}
\caption{Coding2Anything as a production interface. A coding agent translates task requirements into executable code that a domain runtime uses to produce digital artifacts or act on the world. The middle panels show examples from seven application domains. The tabletop manipulation example below traces observation, planning, execution, and checking, with observations guiding the next code revision.}\label{fig:unified}
\end{figure}

A program also gives a model a way to reach outputs outside its current interface. A point cloud records a shape. Reconstructing it as a CAD program gives the user parameters that can rebuild a modified solid \cite{r2}. In the optics study by Uddin et al., a design model provides a layout, a coding model produces a routine for the placement API, and the robot platform performs assembly and fine alignment before recording interference \cite{r148}. The layout supplies the design intent. The routine connects it to operations whose result must be observed at the instrument.

Table~\ref{tab:old1} shows what each kind of claim requires. For a new route, compare how two systems reach the same outcome. For expanded reach, state what the starting interface can produce and show the additional artifact, application state, or measurement that execution makes accessible. Some limits are practical. In ComCADBench the tested GPT-5 screen route completes none of the 100 AutoCAD sketches, while its Python route through the Component Object Model (COM) completes 33 under a different interaction protocol \cite{ai2026comact}. An application may already expose that outcome through a native workflow or a typed call. A program is especially useful when the task requires joining those operations into a procedure that the available interface does not already provide. Figure~\ref{fig:unified} shows how the program, runtime, and feedback fit together across the application domains.

\subsection{Expressiveness and compositionality of code}
The benefit of an explicit representation is that a single edit can propagate through the dependencies it names. In the report, changing a category mapping should update both the totals and the chart. A script or a native workbook formula can bind them to the same table. A flat image may contain the right numbers while leaving that relationship implicit. The same distinction applies to SVG paths that reproduce an appearance, CAD geometry with a shared dimension, and media tracks aligned to one timeline event \cite{r7,r70,r71,r127}. Table~\ref{tab:foundations} connects each property of code to the change it makes easier to carry out or check.

\phead{The choice of abstraction changes the outcome} COMICA compares coordinate edits, program edits, and a system that stores geometric relations and calls a constraint solver. With the same GPT-6 Astra and starting sketches, the third route produces the largest reduction in failures (Table~\ref{tab:old1}). Its stored relations give the solver a way to propagate a local edit through the rest of the sketch \cite{wu2026comica}. In two separate user studies, both systems ran on Claude Opus 5.5. Mean elapsed time, including agent execution, fell from 646 to 528 seconds and from 459 to 373 seconds per task. Each task allowed up to 600 seconds of participant time. With dragging enabled, participants made ten fewer drags per task on average. The solver maintains connected parts as users move them, reducing manual corrections.

\phead{Composition across operations} A domain language can make invalid operations hard to express. A general-purpose program can join the outputs of more tools and express branches that a fixed workflow lacks. The appropriate level is the one that exposes the dependencies the request actually changes. A formula and a built-in refresh may suffice inside one workbook. Selecting files by schema, recalculating several workbooks, and logging exceptions give an authored procedure more work to absorb.

\begin{table}[htbp]\centering
\caption{Technical properties and their cross-domain manifestations.}\label{tab:foundations}
\begingroup\CtwoTableSetup[4pt]
\begin{tabularx}{\linewidth}{@{}>{\raggedright\arraybackslash}p{.26\linewidth}GYY@{}}
\toprule
\CtwoTableHead{Property} & \CtwoTableHead{Change} & \CtwoTableHead{When it helps}\\
\midrule
\rowcolor{BrandPurple!11}
\multicolumn{3}{@{}l@{}}{\strut\enspace\CtwoTableHead{Coordinated edits}}\\[2pt]
\textbf{Abstraction} & One parameter $\textcolor{BrandPurple}{\to}$ many edits & CAD feature or document template\\[2pt]
\textbf{Structural constraints} & One edit $\textcolor{BrandPurple}{\to}$ linked updates & Shared geometry, formulas or data\\[2pt]
\textbf{Temporal composition} & One cue $\textcolor{BrandPurple}{\to}$ synchronized events & Tracks share timing dependencies\\[1pt]
\midrule
\rowcolor{BrandPurple!11}
\multicolumn{3}{@{}l@{}}{\strut\enspace\CtwoTableHead{Execution and reuse}}\\[2pt]
\textbf{State and control flow} & Shared state $\textcolor{BrandPurple}{\to}$ batch, branch, retry & Actions depend on state or checks\\[2pt]
\textbf{Executable semantics} & Program $\textcolor{BrandPurple}{\to}$ result + test & Runtime exposes actions and evidence\\[2pt]
\textbf{Persistence} & New inputs $\textcolor{BrandPurple}{\to}$ same procedure & Task rule holds across runs or handoffs\\
\bottomrule
\end{tabularx}\endgroup
\end{table}

\subsection{Executability and composition of external capabilities}
\begin{figure}[htbp]\centering
\includegraphics[width=\linewidth]{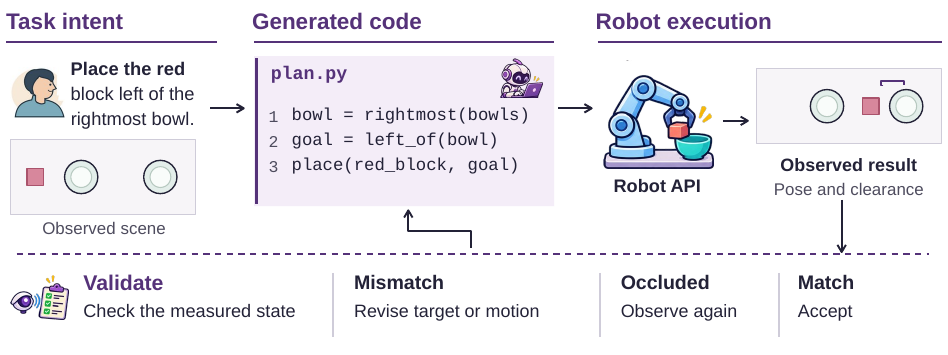}
\caption{Shared execution-and-feedback view. Generated programs are executed through domain-specific tools; observations may support optional validation and revision.}\label{fig:old2}
\end{figure}

Writing the procedure and carrying it out are different jobs. Let $x$ denote a task specification, $c$ a generated program, $s_0$ the initial state, and $E$ an executor with operations, assets, dependencies and permissions. A simplified production process is
\begin{equation}\label{eq:interface}c\sim p_\theta(\cdot\mid x,s_0),\qquad (y,s_1,o)\sim E(c,s_0),\end{equation}
where $y$ is the delivered artifact, $s_1$ the resulting state, and $o$ the available observation. A model chooses how to compute, render, or act. A numerical interpreter, renderer, or robot controller realizes that choice through its own operations \cite{r3,r6,r17}. Figure~\ref{fig:old2} traces the resulting observations back to a possible revision.

Delegating an exact operation can improve the answer with the same model. In MathCoder's controlled comparison, a single trained checkpoint generates code in both conditions. Returning actual Python outputs in place of its predicted execution results raises accuracy from $54.1\%$ to $79.9\%$ on GSM8K and from $16.9\%$ to $45.9\%$ on MATH \cite{wang2024mathcoder}. The interpreter settles what the selected computation returns. Translating the request into the right computation remains the model's job.

A program can also change the procedure itself. OPT-Engine compares text reasoning, Python for local computation, and code that formulates an optimization problem for Gurobi. On the same hard traveling-salesperson instances, adding local arithmetic improves accuracy, and solver-backed modeling improves it further \cite{chen2026optengine}. The model supplies the objective and constraints. The solver searches for a tour that satisfies constraints across the full problem. Which route works depends on whether the model expresses the intended constraints and whether the solver can run the resulting formulation.

Execution can similarly change the granularity of a tool action. In PyRUA-Lean, the model can send a cell that composes several robot primitives, checks local state, and retries or asks for new observations. The comparison holds the planner, primitives, and model-call budgets fixed across 700 simulated instances. The gains in Table~\ref{tab:old1} show what the runtime can take on when retries and observations can be handled locally \cite{si2026pyrua}. On the atomic RoboCasa365 subset, estimated inference cost over all attempts is nearly unchanged. A single native skill already handles much of the work there.

\begin{table}[t]\centering
\caption{Why use code? New solution routes and outcomes enabled by executable access.}\label{tab:old1}
\begingroup\CtwoTableSetup[4pt]
\begin{tabularx}{\linewidth}{@{}>{\raggedright\arraybackslash}p{.22\linewidth}GYYY@{}}
\toprule
\CtwoTableHead{Task} & \CtwoTableHead{Baseline} & \CtwoTableHead{Code adds} & \CtwoTableHead{Evidence}\\
\midrule
\rowcolor{BrandPurple!11}
\multicolumn{4}{@{}l@{}}{\strut\CtwoTableHead{A. New routes to the same outcome}}\\[1pt]
\textbf{Plan a constrained tour} &
Text reasoning / local Python &
Objective + constraints $\textcolor{BrandPurple}{\to}$ Gurobi &
Hard TSP accuracy: $2 \to 44 \to 80\%$ with DeepSeek-V3.2 \cite{chen2026optengine}\\[2pt]
\textbf{Revise a CAD sketch} &
Direct coordinate edits &
Stored relations $\textcolor{BrandPurple}{\to}$ solve after edits &
Round failure: $31.7 \to 29.7 \to 19.3\%$ for direct, code, and full COMICA \cite{wu2026comica}\\[2pt]
\textbf{Compose robot skills} &
One call per turn &
Python cells: branch, check, retry &
Success $63.1 \to 71.7\%$ (700 instances), calls $17.0 \to 8.7$ on shared successes \cite{si2026pyrua}\\[2pt]
\textbf{Render prescribed motion} &
Coarse simulation draft &
Richer draft, same motion &
Wan2.1-VACE: structure $+18.82$, appearance $-2.89$ points \cite{r6}\\[2pt]
\textbf{Repeat web retrieval} &
Fresh plan per instance &
Stored workflow $\textcolor{BrandPurple}{\to}$ adaptation &
Correctness $55 \to 70\%$ on 20 held-out instances \cite{wang2026skillfactory}\\
\midrule
\rowcolor{BrandPurple!11}
\multicolumn{4}{@{}l@{}}{\strut\CtwoTableHead{B. Outcomes reached through a new interface}}\\[1pt]
\textbf{Build an AutoCAD sketch} &
Screenshots + mouse/keyboard &
Python $\textcolor{BrandPurple}{\to}$ AutoCAD objects &
GPT-5 completes $0/100$ by GUI and $33/100$ via COM \cite{ai2026comact}\\[2pt]
\textbf{Deliver a revised workbook} &
Formula descriptions in chat &
Formula edits $\textcolor{BrandPurple}{\to}$ saved workbook &
Fable 5.2 passes $70.04\%$ on 247 Verified tasks \cite{spreadsheetBench2Verified2026}\\[2pt]
\textbf{Produce a checked proof} &
Argument in prose &
Lean proof $\textcolor{BrandPurple}{\to}$ checker &
AlphaProof Nexus resolves 9 of 353 formalized open Erd\H{o}s problems \cite{r152}\\[2pt]
\textbf{Start matching playback} &
Playlist recommendation &
Note + player APIs $\textcolor{BrandPurple}{\to}$ playback &
AppWorld checks playback and playlist duration in simulated state \cite{r5}\\[2pt]
\textbf{Deliver a playable prototype} &
Storyboard / video &
Inputs + rules + state $\textcolor{BrandPurple}{\to}$ engine &
Opus 5.5 prototype playability $100/100$, mechanic completeness $69.85/100$ \cite{gamefactory_bench26}\\[2pt]
\textbf{Assemble an optical experiment} &
Component layout &
Layout $\textcolor{BrandPurple}{\to}$ robot calls &
Camera records interference after assembly and fine alignment \cite{r148}\\
\bottomrule
\end{tabularx}
\CtwoTableNote{Panel A reports comparisons of the listed routes or configurations. The video comparison varies draft detail under the same motion and a neutral appearance condition. Panel B reports executed artifacts, benchmarks, or measurements. ComAct compares tested GUI and COM configurations with different action budgets. AppWorld's playback row describes the reference task and grader.}
\endgroup

\end{table}

\subsection{Execution-grounded feedback and verification}
The practical value of feedback is that it can narrow the next intervention. A workbook traceback can locate a malformed formula and a test on a second workbook can expose a hard-coded range. Those signals support different decisions. One restores execution on the current input. The other checks whether an implementation satisfies the intended rule. Let $R(x)$ denote the requirements and $V(x,c,y,o)$ a verifier that assesses the properties observable in the program, result, or runtime. A useful verifier relates each check to a requirement in $R(x)$.

SpreadsheetBench compares a single GPT-4o attempt with up to five rounds that return a traceback on execution failure, keeping the same five preview rows. On a 200-task subset averaged over four runs per setting, strict success rises from $10.63\%$ to $13.50\%$ \cite{r82}. Retrying with runtime feedback improves strict success in this setting. The strict rule still requires the submitted solution to handle every test workbook for an instruction. For the monthly report, a valid export clears the execution check. Recomputing the totals from an independent source verifies the values, and a subsequent workbook checks whether the logic survives a change in inputs.

\begin{figure}[htbp]\centering
\includegraphics[width=\linewidth]{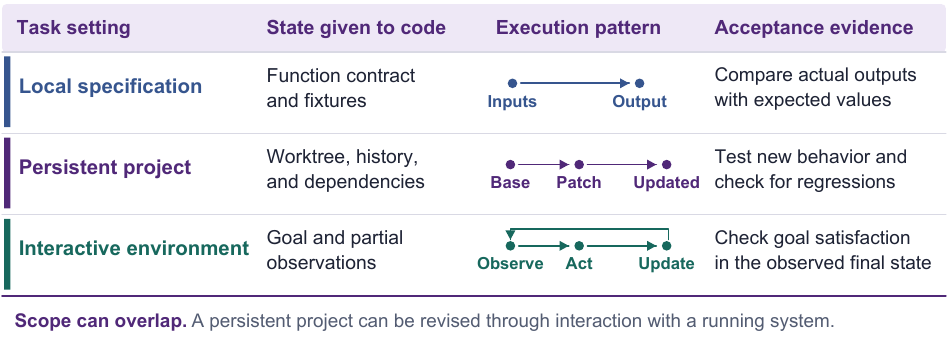}
\caption{Task settings that change context and acceptance evidence: local specification, persistent project and interactive environment. A persistent project may also be interactive.}\label{fig:old3}
\end{figure}

The value of verification compounds in a persistent project. In a one-off task, the user may inspect the final answer directly. Across revisions, explicit tests or measurements let the user recheck the affected outputs and the requirements that should survive. Interactive environments add another source of uncertainty: after execution, the system may have partial evidence of what changed. Figure~\ref{fig:old3} shows how the starting context and acceptance evidence vary across these settings. Chapter~\ref{sec:method} develops the feedback and recovery mechanisms. Chapter~\ref{sec:eval} examines how to grade the delivered result independently.

\begin{surveybox}{Trace a Requirement Through Execution}
\textbf{Program.} For the tabletop task, trace \emph{left of the bowl} to the selected bowl and the target position computed from it. Compare the selected bowl with the scene before the arm moves.
\par\smallskip
\textbf{Execution.} If the bowl is correct and the block still lands in the wrong place, inspect the commanded target, motion, and release in that order. A slip at release calls for a different intervention than a mistaken target.
\par\smallskip
\textbf{Evidence.} Check the final position and clearance in a new observation. If either is occluded, record that requirement as unresolved.
\end{surveybox}

\subsection{Capability foundations of modern coding models}
A coding model must be able to formulate an operation, decide when to delegate it, and use the result. Data, post-training, and the execution harness provide different parts of that capability. Keeping them distinct matters when an apparent coding improvement comes from a tool already trained for the domain.

\subsubsection{Code-oriented pretraining: learning the language of executable structure}
Let $d$ be a corpus containing source files and, where available, their descriptions. A causal model commonly learns its parameters by minimizing token-level negative log-likelihood:
\begin{equation}
\mathcal L_{\mathrm{PT}}(\theta)=-\mathbb E_{z\sim d}\sum_{i=1}^{|z|}\log p_\theta(z_i\mid z_{<i}).
\end{equation}
CodeBERT and CodeT5 learn joint representations of language and source code. Codex shows how models can synthesize programs from natural-language specifications, and Code Llama adds code training and, in selected variants, infilling to a general model \cite{r22,r23,r24,r173}. DeepSeek-Coder-V2 expands code coverage and context \cite{r174}. In a domain workflow, the practical benefit of these priors is knowing how to express the required operation and fit it to surrounding interfaces. A familiar Python pattern still needs the relevant library, compatible versions, and access to the artifact.

The comparison in Table~\ref{tab:code-llama-evidence} varies the code-oriented midtraining budget from the same Nemotron 3.5 Lightning-LC starting point and holds subsequent supervised fine-tuning fixed. The direction and size of the improvements vary across suites. Gains on a software suite establish a change in that measured capability. To test transfer, compare matched-budget branches of the same base model trained on general code, domain tasks, and their combination. Give each branch the same executor and judge it on held-out domain tasks. This reveals whether a gain follows from the ability to write procedures, from domain experience, or from both.

\subsubsection{Instruction following, reasoning and program context}
A request rarely names every object or dependency that its implementation needs. Instruction tuning teaches the model to map the requested outcome to an edit. Reasoning helps formulate the check or choose which information to inspect, whereas retrieval grounds the edit in the actual project. DeepSeek-R1 studies accuracy-based reinforcement learning for reasoning, and RepoCoder alternates retrieval with generation when relevant definitions live elsewhere \cite{r176,r26}. In the report example, seeing that the current workbook uses fiscal quarters changes which procedure the model should write. A longer context makes more of the workbook available, while targeted retrieval locates the existing formulas, data schema, and named ranges that govern the edit.

\subsubsection{Execution-grounded optimization and interactive experience}
Learning to use execution includes learning when to call it. Giving the original Qwen3-4B-Thinking a Python tool in Cheng et al.'s study changes BeyondAIME accuracy from $54.3\%$ to $50.3\%$, with 0.07 calls per tool-enabled rollout on average. After training for interleaved tool use, the same Trice-4B checkpoint averages $61.7\%$ without tools and $72.2\%$ with tools over five mathematics benchmarks \cite{cheng2026trice}. The latter comparison measures the result of making execution available to a model trained to use it. The untuned model seldom delegated any computation, even when the tool was available.

Executable tasks can train different decisions. CodeRL uses feedback from program tests during optimization \cite{r175}. InterCode, SWE-Gym, SWE-smith, and R2E-Gym provide traces of actions and their consequences, including failures that call for recovery \cite{r177,r45,r46,r47}. Video-Coder extends this idea to rendered outputs \cite{r103}. A model can learn to write a valid candidate from a demonstration, or learn to choose a check and act on its result from a trajectory. Section~\ref{sec:learning} develops these distinctions and how they affect subsequent behavior.

\subsubsection{From model capability to system capability}
A harness determines which objects the model can see, which actions it can carry out, and which results return for the next decision. SWE-agent and CodeAct illustrate interfaces for search, editing, and executable tool composition \cite{r1,r4}. To measure the contribution of a stronger coding model, match the harness, domain tools, and acceptance tests across checkpoints. To measure the contribution of the interface, match the checkpoint and expose the same domain operations through the available routes. Table~\ref{tab:model-foundations} identifies what each layer contributes and which comparison could establish its effect. This distinction connects the mechanisms in Chapter~\ref{sec:method} to the evaluation design in Chapter~\ref{sec:eval}.

\begin{table}[htbp]\centering
\caption{Model and system capability foundations. The final column identifies the controlled comparison for each contribution.}\label{tab:model-foundations}
\begingroup\CtwoTableSetup[4pt]
\begin{tabularx}{\linewidth}{@{}>{\raggedright\arraybackslash}p{.265\linewidth}GYY@{}}
\toprule
\CtwoTableHead{Source} & \CtwoTableHead{Enables} & \CtwoTableHead{Compare}\\
\midrule
\rowcolor{BrandPurple!11}
\multicolumn{3}{@{}l@{}}{\strut\enspace\CtwoTableHead{Formulating the program}}\\[2pt]
\textbf{Pretraining + infilling} & Local context $\textcolor{BrandPurple}{\to}$ API use and completion & Training mix, fixed downstream tuning\\[2pt]
\textbf{Instruction tuning} & Request $\textcolor{BrandPurple}{\to}$ code edit & Same model family, held-out requests\\[2pt]
\textbf{Reasoning + grounding} & Context $\textcolor{BrandPurple}{\to}$ entities and dependencies & Grounding on/off, fixed budget\\[1pt]
\midrule
\rowcolor{BrandPurple!11}
\multicolumn{3}{@{}l@{}}{\strut\enspace\CtwoTableHead{Learning from execution}}\\[2pt]
\textbf{Execution-based learning} & Select code $\textcolor{BrandPurple}{\to}$ act on results & Tool on/off, comparable training arms\\[2pt]
\textbf{Interactive experience} & Observed error $\textcolor{BrandPurple}{\to}$ recovery & Outcome vs. trajectory training\\[1pt]
\midrule
\rowcolor{BrandPurple!11}
\multicolumn{3}{@{}l@{}}{\strut\enspace\CtwoTableHead{Connecting the model to the runtime}}\\[2pt]
\textbf{Harness design} & Exposes operations + evidence & Fixed checkpoint, matched runtime capabilities\\
\bottomrule
\end{tabularx}\endgroup
\end{table}

\subsection{Code versus alternative interfaces}
Choose the interface according to what must be delivered or changed. A typed call keeps the action small when the operation is already exposed and the constraints fit its arguments. In CodeAct's single-call API-Bank setting, GPT-4-1106-preview scores $82.7\%$ with JSON and $76.7\%$ with Python under the study's restricted single-action protocol \cite{r4}. A GUI is useful when the application exposes a workflow or tells the agent what will happen through visible controls. In a study of 440 matched desktop tasks, the strongest original-skill CLI route averages 188.1 seconds per task and $48.2\%$ full passes, while the strongest screen-only route averages 455.8 seconds and $59.1\%$ full passes \cite{zhou2026guicli}. These are two end-to-end configurations with different model versions. Within the CLI configuration, expanding the skills with verifier guidance raises full passes to $69.3\%$. That diagnostic used the benchmark verifier to guide skill construction. It shows how missing operations or application semantics can limit the command interface on these tasks.

Direct generators can deliver perceptual detail quickly \cite{r16,r18,r83,r84}. Editable programs are valuable where the task requires coordinated structural changes. On VAO-Bench's shared image-and-instruction inputs, the GPT-Image-2 pixel route averages 154.2 seconds and scores 0.527 on dependent updates. The one-shot GPT-5.6-Sol code route averages 300 seconds and scores 0.664 on the same criterion \cite{r168}. The pixel route scores higher on visual quality. These are observed trade-offs between complete configurations, with failures included in scoring and timeouts included in the timing population. When the task needs both perceptual detail and explicit motion or layout, a hybrid can let code control the structure and a renderer realize the appearance. The final output must still preserve the prescribed structure \cite{r6,r17}.

Reuse changes the calculation when the user expects more runs. If authoring and validating a procedure adds $S$ minutes and each subsequent accepted run saves $d>0$ minutes at the same quality, the procedure pays off after more than $S/d$ reuses. This assumes stable inputs and runtime. Setup, review, and maintenance count toward the cost. In the CUAWright pilot (Table~\ref{tab:old1}), a stored workflow guides the model on new instances of known templates. The evaluation measures how that prior changes the model's next run \cite{wang2026skillfactory}. For a validated executable workflow, the additional question is how much effort remains when the next input fits the same template and the application still exposes the same controls.

Table~\ref{tab:alternatives} summarizes the interface choices. Chapter~\ref{sec:eval} applies these comparisons under matched starting states, budgets, and acceptance checks.

\begin{table}[htbp]\centering
\caption{Characteristic interface trade-offs.}\label{tab:alternatives}
\begingroup\CtwoTableSetup[4pt]
\begin{tabularx}{\linewidth}{@{}>{\raggedright\arraybackslash}p{.23\linewidth}GYYY@{}}
\toprule
\CtwoTableHead{Interface} & \CtwoTableHead{Best fit} & \CtwoTableHead{Gain} & \CtwoTableHead{Check}\\
\midrule
\rowcolor{BrandPurple!11}
\multicolumn{4}{@{}l@{}}{\strut\enspace\CtwoTableHead{Direct routes}}\\[2pt]
\textbf{Direct generation} & Perceptual output & Prompt $\textcolor{BrandPurple}{\to}$ appearance & Constraints + protected details\\[2pt]
\textbf{Structured call} & One operation & Typed inputs + narrow scope & Coverage of the request\\[2pt]
\textbf{GUI} & Visible workflow & Preview + native behavior & Navigation + update cost\\[1pt]
\midrule
\rowcolor{BrandPurple!11}
\multicolumn{4}{@{}l@{}}{\strut\enspace\CtwoTableHead{Program-based routes}}\\[2pt]
\CtwoRoute{Code} & Linked edits, batches, repeats & Editable procedure $\textcolor{BrandPurple}{\to}$ replay & Runtime coverage + review cost\\[2pt]
\CtwoRoute{Hybrid} & Exact structure + learned rendering & Code $\textcolor{BrandPurple}{\to}$ structure $\textcolor{BrandPurple}{\to}$ rendering & Structure in final output\\
\bottomrule
\end{tabularx}\endgroup
\end{table}

\subsection{Review scope and selection methodology}\label{sec:review}
We include studies where a generated or revised program helps construct an artifact, define an environment, or perform an operation. The executable representation may be source code, markup with defined rendering semantics, a domain-specific language, or a composed set of operations with defined execution semantics. A Blender script that constructs the scene for a video model qualifies because it specifies part of the result. Direct media generation, stepwise GUI interaction, direct action prediction, and programs used only to evaluate generated artifacts provide comparison cases.

We conducted a structured narrative review focused on work released from 2021 through 21 November 2026, with earlier foundational studies where relevant. We used domain reading lists, targeted arXiv searches, citation tracing, and primary paper and project pages to identify studies. We prioritized studies that describe the generated representation, the runtime, and the checks on the result. Methods and experiments support the protocol comparisons, and abstracts and project pages provide information on the tasks and methods they describe. Tables~\ref{tab:old6} and~\ref{tab:old10} use benchmark release information checked against official sources on 3 December 2026. For each reported score, we retain the study's model, tools, budget, and task subset.

A targeted update on 5 December 2026 added recent CAD and game benchmarks, including the December release of 3AGameFactory-GameBench, and broadened the evidence on procedural execution and interface choice.

For the interface comparisons in this chapter, we give priority to studies that share a task, initial state, and acceptance rule across routes. If a study also changes the model, harness, or available operations, we use it to compare system configurations. Controlled ablations help locate the contribution of execution, structure, or feedback within a configuration. We use all-attempt success to describe coverage, time and steps to describe their stated populations, and user-study time to describe user workflow.

\FloatBarrier
\section{Methodologies of Coding2Anything}\label{sec:method}
\begin{figure}[htbp]\centering
\includegraphics[width=\linewidth]{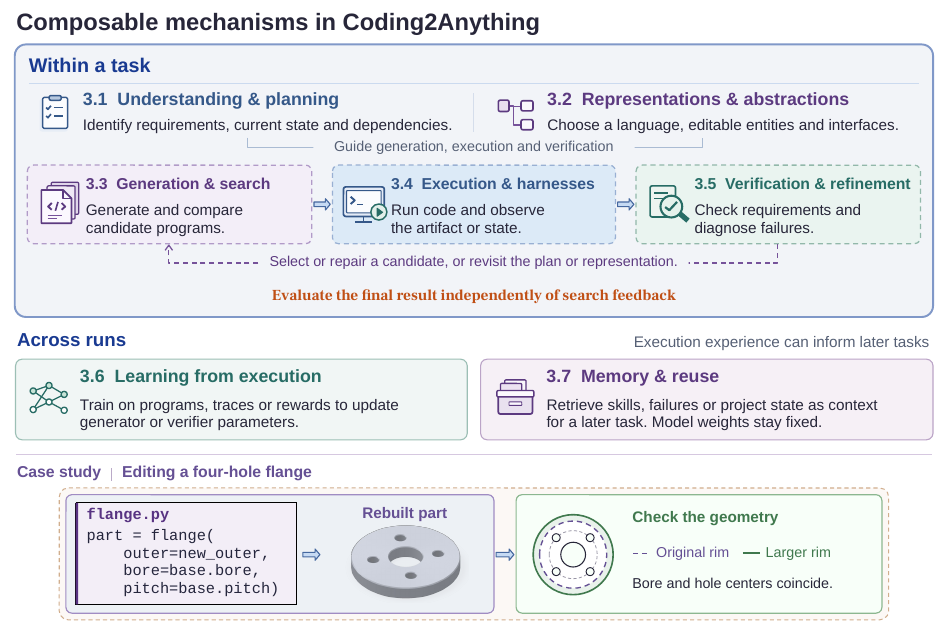}
\caption{Composable mechanisms in Coding2Anything, aligned with Sections~3.1--3.7. Within a task, planning and representation guide program generation, execution, and verification; the dashed return path denotes optional candidate selection or repair. Feedback may also revise the plan or representation. Across runs, learning updates model or verifier parameters, whereas memory retains information for retrieval. Systems may combine or omit mechanisms. Execution alone does not establish task success, and feedback used during search does not replace independent final evaluation.}\label{fig:methods}
\end{figure}

A Coding2Anything system must determine what the task requires, how to express it as code, and how to judge the executed result. Figure~\ref{fig:methods} organizes the mechanisms discussed in this section: task understanding and representation guide generation, execution, and verification, while learning and memory can improve subsequent work. These mechanisms can be combined in fixed pipelines, adaptive loops, or coordinated systems; they do not define a mandatory seven-stage workflow.

\subsection{Task understanding and planning}
Planning assigns task requirements to components that can be implemented and verified. A program-generating system may use a specification, an existing artifact, reference media, current environmental observations, or some combination. The planner must determine the intended deliverable, the state that should change, constraints that should persist, and operations available from the executor. Decomposition may be organized by dependency, time, spatial entity, or functional module. Stable interfaces and independent checks make subtasks easier to assign. Shared dependencies belong in the plan so that a change to one component triggers the checks its neighbors depend on.

\phead{Fixed and adaptive decomposition} Agentless \cite{r31} uses a predetermined localization--repair--validation decomposition. SWE-agent \cite{r1} permits further decisions after examining repository evidence. ChatDev and MetaGPT \cite{r38,r39} divide development responsibilities among roles, while MASAI \cite{r44} assigns module-specific objectives. In audiovisual authoring, Code2Video builds a storyboard before writing the animation code \cite{r92}. OmniManim addresses layout before rendering and targets interpolation-related defects \cite{r110}. These methods expose different decisions before or during execution. A useful comparison concerns whether the intermediate representation preserves cross-component requirements, how uncertainty changes later decisions, and whether feedback identifies the component responsible for a failure.

\phead{Grounding in current state} An edit starts with the current state of the artifact. Repository search, browser observations and geometric entity identifiers expose the components and dependencies the plan must account for. If two subtasks share a mutable component, a plan that treats them as independent can invalidate already accepted work. State-aware planning should retain the requirement, observed dependency, proposed intervention and evidence of change. The value of an explicit plan can be assessed through controlled comparisons with direct synthesis under matched execution budgets.

\phead{Plans as dependency structures} A useful abstraction is a directed graph $G=(N,A)$, where a node specifies a subtask, its inputs and expected output, and an edge records a dependency. For example, a data transform precedes chart construction, and narration duration constrains the animation that follows. Fixed pipelines can process nodes in dependency order; adaptive planners can add or revise nodes when observations invalidate assumptions. A subtask is complete when its output satisfies the requirements of downstream components. Recording component interfaces and shared state lets an adaptive planner revise the affected nodes and rerun their downstream checks when execution reveals a dependency.

\subsection{Code representations and abstractions}
Consider an existing four-hole flange. Increase its outer diameter while keeping the bore and bolt circle fixed. A native feature edit and a generated script can use the same CAD kernel. If the hole coordinates depend on the outer diameter, changing that one value may shift the bolt circle. An explicit relation can instead anchor the pattern to the mating part. Chapter~\ref{sec:eval} uses this case to compare the two routes under the same acceptance checks.

\phead{Language and interface} General-purpose code, domain languages and artifact-specific operations can work together. A Python program can construct a scene graph, maintain a timeline, and invoke a control API. Code as Policies, for example, generates Python functions that combine numerical computation with perception and action primitives; the available APIs delimit what the generated policy can observe and do \cite{r3}. PPTAgent instead exposes slide content through an HTML representation and generates calls to editing APIs \cite{r76}. The relevant comparison is the intervention each interface permits: arbitrary computation, domain construction, or modification of selected entities. \par\phead{Exposed structure} Entity identifiers, component hierarchies, parameters, relations, and time indices give different handles for modification and inspection. Their practical value depends on the model's ability to use them correctly. Intent2CAD makes selected CAD features and parameter relations explicit while retaining low-level constructions when a reliable transformation is unavailable \cite{r127}. The layered representation combines semantic parameters with low-level code. Its useful control surface is the information it exposes and the operations it supports; editing tasks and outcome checks establish how well that structure serves the user. \par\phead{Generation timing} A complete program may be generated before execution, revised between runs, or assembled through successive operations during interaction. This distinction is separate from both language and structure. SEAR distinguishes executable code policies from policies in which a language model chooses commands from live observations \cite{r143}. A fixed program can respond conditionally to observations, whereas interactive generation must explicitly retain relevant state and constraints across model calls. Timing determines which decisions remain inside the executable artifact and which require another inference step.

Table~\ref{tab:old20} links the information a system exposes to the edits and checks it supports.

\begin{table}[htbp]\centering
\caption{Program edits for a second diameter of the same flange.}\label{tab:old20}
\begingroup\CtwoTableSetup
\begin{tabularx}{\linewidth}{@{}>{\raggedright\arraybackslash}p{.20\linewidth}GYYY@{}}\toprule
\CtwoTableHead{Representation} & \CtwoTableHead{Update} & \CtwoTableHead{Retained} & \CtwoTableHead{Check}\\\midrule
\CtwoStage{1}{Literals} & Diameter $+$ offsets & First-size replay & Constants $+$ bore\\
\CtwoStage{2}{Named inputs} & Outer diameter & Fixed bore, implicit bolt circle & Recomputed clearance\\
\CtwoStage{3}{Relations} & Outer diameter & Fixed bore $+$ anchored bolt circle & Clearance $+$ mating fit\\
\bottomrule
\end{tabularx}
\endgroup

\end{table}

\begin{figure}[htbp]\centering
\includegraphics[width=\linewidth,height=0.70\textheight,keepaspectratio]{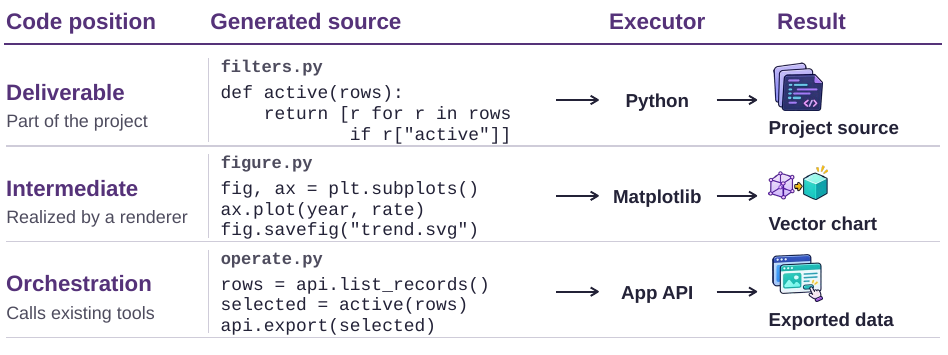}
\caption{Three positions of generated code within a production system. These describe system organization, while artifact, environment, and operation describe what execution produces or changes.}\label{fig:old12}
\end{figure}

Figure~\ref{fig:old12} addresses where a generated program sits in a system. These positions are independent of whether execution produces an artifact, constructs an environment, or performs an operation (Section~\ref{sec:foundation}).

Table~\ref{tab:old20} changes how the same second diameter is expressed, from coordinate literals to a named input and a retained mating relation. A named input reduces repeated edits. Preserving the bolt circle also requires a correct dependency or a check that catches accidental movement.

The representation determines what the system can inspect and edit after execution. A domain language constrains valid operations, while a general-purpose language can compose functions and tools. Intent2CAD \cite{r127} compares semantic-parametric supervision with lower-level construction; ALGOGEN \cite{r95} separates algorithmic traces from rendering style; SceneCraft \cite{r125} organizes spatial relationships before producing scene code. Both the initial output and the behavior under edits show what a representation supports.

\phead{Choosing the abstraction level} A representation can be evaluated along three orthogonal axes: the valid program space, the semantics accessible to the executor, and the mapping between user-visible entities and editable source. A restricted DSL may permit validation before execution; a general language can express computations and branching but requires stronger runtime checks. A parameterized scene graph exposes object identity and geometric relationships while leaving materialization to the rendering engine. An intermediate representation can therefore reduce repeated reasoning and permit localized edits, but can also omit controls exposed by the native tool. The relevant empirical comparison fixes the target tasks and checks both initial quality and response to an edit. Program compactness, initial accuracy and reliability during subsequent edits are distinct design objectives.

\subsection{Program generation and search}
Given task specification $x$, environment information $s$, and optional plan $z$, program generation samples a candidate $c\sim p_\theta(c\mid x,s,z)$. A one-pass generator delivers this candidate if it satisfies the specified execution protocol. Search methods allocate additional computation to alternative candidates, partial-program exploration, or correction. With a fixed set of sampled candidates $C$, a selector may choose $c^*=\arg\max_{c\in C}V(x,c,E(c))$. Selection quality depends on alignment between the verifier and user intent.

Codex and AlphaCode distinguish candidate generation and test-based filtering \cite{r24,r35}. DeTikZify explores partial TikZ programs with Monte Carlo tree search and execution-derived evidence \cite{r70}; StarVector ranks completed SVG candidates by rendered similarity in its image-conditioned setting \cite{r71}. Selection ranks available candidates. Repair uses an observation to propose a new candidate. A larger candidate set can improve the chance of containing a valid program. The verifier determines how often the system picks one.
DeTikZify spends its inference budget exploring a tree of partial TikZ programs \cite{r70}. A repair loop spends its budget on successive revisions of a complete candidate after observing errors. Count candidates and rollout cost for tree search, and record the evidence and number of revisions for repair.

A learned verifier can also be deployed at test time. R2E-Gym compares execution-based candidate checks with a trained trajectory scorer \cite{r46}. The scorer may have been trained beforehand even when the generator remains fixed during selection. Compare selectors on the same candidate pool and budget. To measure candidate quality, keep the selector fixed and vary the generator.

\phead{Candidate coverage versus selection} If $N$ independent candidates each satisfy the same binary requirement with probability $p$, an ideal oracle sees at least one success with probability $1-(1-p)^N$. This formula assumes independent samples and oracle selection; candidate dependence and verifier errors determine attainable gains in practice. Best-of-$N$ policies should report actual selected success separately from oracle coverage, total generation and verification cost, and whether candidates share a state. In a repair trajectory, earlier failures inform later proposals. Compare tree search, complete-program sampling and iterative repair using the computation each spends and the feedback each receives.

\subsection{Execution environments and agent harnesses}\label{sec:harness}
A harness exposes actions and observations, maintains execution context, and determines what a model can modify. In an interactive setting, a program $c_t$ can produce the transition $(s_{t+1},o_t)\sim E(c_t,s_t)$; the next model decision conditions on the observed history. A frozen executable policy can react through its own control flow. With live inference, the model chooses each successive action. Batching a program into one action can reduce round trips, and instrumentation determines which intermediate events the system can inspect.
Execution can complete the task in one run or supply feedback for revision (Figure~\ref{fig:old2}). The harness sets the scope of each action and exposes the observations that guide decomposition and revision. \par\phead{Where to place decomposition} A task can be decomposed before synthesis, during tool interaction, or after a failure identifies a problematic part. The contrast between Agentless and SWE-agent in Section~\ref{sec:swe} illustrates this allocation of control \cite{r1,r31}. Anticipated dependencies can be encoded in a fixed workflow; uncertain dependencies may require new decisions after observations arrive. The placement of decomposition determines when intermediate evidence can change the plan. \par\phead{Action granularity} Action granularity controls both the number of model decisions and the feedback available after each decision. SWE-agent’s interface ablations examine search summaries, editing support, visible file context, and history processing under a common software task setting \cite{r1}. Such comparisons show why an interface belongs in a method description alongside its model. HERMES uses dependencies to scope a repair and directs runtime failures back to the affected components \cite{jin2026hermes}. HerAgent groups setup commands into blocks that can be validated and rolled back together \cite{li2026heragent}. A batch operation can reduce interaction overhead while making failures harder to localize; a finer operation can expose intermediate state while increasing inference and execution costs. Report the operation unit and the observation it returns to show where an interface spends compute and where it exposes failures.

\phead{Whether feedback repairs or selects} Execution feedback can guide a revision or rank candidates generated independently. PPTAgent returns execution errors when an editing action fails and permits retries \cite{r76}; Agentless uses reproduction and regression tests in patch selection \cite{r31}. A method can also combine selection with later repair. Match the attempt budget and stopping rule when testing whether an observation improves the next revision. \par\phead{Permitted interventions} Revision may target code, an intermediate plan, a source asset, or an executor configuration. Separate reporting of these interventions supports attribution. Replacing a dependency can make a program run without repairing its logic; altering a plan can change what the program is expected to satisfy. A method should identify the components held fixed and the permissible adaptations. When a reference artifact supplies layout, as in PPTAgent \cite{r76}, evaluation should distinguish adapting its content from creating a new layout. This clarifies which capabilities a system delegates to its inputs and which are attributable to its generator.

A generated program is interpreted within a runtime containing dependencies, assets, initial state, and permissions. These conditions are part of the executable specification. The same source can encounter a different font, API version, data file, random seed, or physical state. Reproducibility therefore requires identifying the relevant conditions and, for stochastic execution, reporting variation across runs. Deterministic execution simplifies replay; stochastic execution can be evaluated through repeated trials and statistical estimates. \par\phead{What feedback exposes} Feedback may describe execution status, internal structure, behavior under a test, perceived output, or downstream task outcomes. Cost and reliability depend on the observation mechanism and runtime. A structural measurement may require an expensive simulation; a fast learned score may inspect only a selected image. DeTikZify illustrates the distinction between compiler diagnostics and rendered-image similarity: the former helps identify executable outputs, while the latter guides its search toward a visual target \cite{r70}. Each observation supports a particular claim. Exit status and similarity scores assess specific properties; task acceptance requires tests of the remaining requirements. \par\phead{Where responsibility changes} Programs may delegate perception, physical control, or appearance generation to other components. In WorldDraft, an executable world produces a visual draft that conditions a separate video generator; the study consequently evaluates preservation of world properties separately from realization of the requested appearance \cite{r6}. For robot programs, the perception and control primitives similarly define an interface boundary \cite{r3}. Describing that boundary makes clear which properties belong to the program, which depend on its tools, and which must be checked on the delivered result. Section~\ref{sec:eval} uses these distinctions to compare evaluation protocols.

Table~\ref{tab:old3} fixes the flange task and its permitted operations, then interrupts rebuilding after the diameter write. The same diagnosis can reach the model after a stepwise call or through a batch result. A checkpoint changes the restart state. In repository work, RepoCoder retrieves project context, Live-SWE-agent generates task-specific tools, and OpenHands supplies configurable runtimes and tool events \cite{r26,xia2025livesweagent,wang2026openhandsSDK}. Inspect the state actually committed before deciding whether to retry.

\begin{table}[htbp]\centering
\caption{Recovery from the same flange rebuild failure.}\label{tab:old3}
\begingroup\CtwoTableSetup
\setlength{\fboxsep}{1.1pt}
\newcommand{\FlangeCall}[1]{\fcolorbox{BrandPurple!45}{BrandPurple!6}{\strut#1}}
\newcommand{\FlangeFailure}{\textcolor{BrandPurple}{\textbf{Rebuild}}}
\newcommand{\FlangePending}{\textcolor{black!55}{Measure}}
\begin{tabularx}{\linewidth}{@{}>{\raggedright\arraybackslash}p{.16\linewidth}G>{\raggedright\arraybackslash}p{.39\linewidth}YY@{}}\toprule
\CtwoTableHead{Interface} & \CtwoTableHead{Call path} & \CtwoTableHead{Failure state} & \CtwoTableHead{Recovery}\\\midrule
\textbf{Stepwise} & \FlangeCall{Inspect}$\to$\FlangeCall{Set}$\to$\FlangeCall{\FlangeFailure}$\to$\FlangeCall{\FlangePending} & Last write $+$ error & Inspect $\to$ repair or replay\\
\textbf{Batch} & \FlangeCall{Inspect $\to$ Set $\to$ \FlangeFailure{} $\to$ \FlangePending} & Last completed operation & Read state $\to$ retry\\
\textbf{Checkpoint} & \FlangeCall{Inspect $\to$ Set $\to$ \FlangeFailure{} $\to$ \FlangePending} & Saved state & Restore within scope\\
\bottomrule
\end{tabularx}
\endgroup

\CtwoTableNote{Box = model call. Purple = failed step. Grey = unreached step.}
\end{table}

\phead{Hybrid realization} A program can organize geometry, timing or other structural controls for a separate generator. Code World Model, Video-Coder and WorldDraft \cite{r102,r103,r6} illustrate different ways of handing off an executable scene to a learned renderer. The handoff turns structured state into conditioning. Verify the program's structure and the rendered output separately to see which requirements survive that handoff.

\phead{Action granularity and state isolation} The action interface may expose an entire executable program, a restricted operation with typed arguments, or a sequence of GUI events. InterCode makes execution feedback part of the action-observation loop \cite{r177}; CodeAct uses Python to combine tool calls and computation \cite{r4}. A program can reduce repeated model decisions by encoding loops and conditions, but a failed compound action may leave partial state changes. In an editing workflow, a transaction-like implementation can isolate candidate changes in a copy, record the diff, run checks and commit only the accepted state. Sandboxing, dependency pinning, bounded execution, permission checks and state reset are consequently components of an experimental protocol as well as engineering safeguards. Physical and external operations may not support rollback; the harness must distinguish reversible construction from side effects that require confirmation or monitoring.

\begin{surveybox}{Recover After a Partial Execution}
\textbf{Before execution.} Record the state needed to detect persistent effects, such as the record identifier or project version.
\par\smallskip
\textbf{After an interruption.} Inspect what completed and what persisted. If a script timed out while creating a record, check whether that record already exists before issuing another create request.
\par\smallskip
\textbf{Before resuming.} Resume at the first unfinished step if completed changes can be retained. Restore the previous state when a completed step left an invalid change and a rollback is available. Check the requested update and the requirements that should survive it on the resulting state.
\end{surveybox}

\subsection{Verification and iterative refinement}\label{sec:verify}

On the flange edit, a rebuild confirms that the feature history still executes. Geometry checks establish that the requested diameter changed, that the bore and bolt circle stayed fixed, and that the part still fits. A visible load case can guide repair. An independently reserved load case tests the final part under a condition the agent did not use to revise it. Table~\ref{tab:verifiers} follows that sequence of evidence. Chapter~\ref{sec:eval} uses the same checks on matched native and code-based edits.
Let $v_t=V(x,c_t,s_{t+1},o_t)$ denote feedback for a program execution. A repair policy proposes $c_{t+1}\sim p_\theta(\cdot\mid x,c_t,o_t,v_t)$, or chooses to stop if the available evidence supports acceptance. A verifier may provide a scalar score, a failing assertion, a localized observation, or a textual critique. The harness determines which edits the repair policy can make in response.

\begin{table}[htbp]\centering\CtwoTableSetup
\caption{Successive checks on the same flange candidate.}\label{tab:verifiers}
\begin{tabularx}{\linewidth}{@{}>{\raggedright\arraybackslash}p{.20\linewidth}GYYY@{}}\toprule
\CtwoTableHead{Check} & \CtwoTableHead{Evidence} & \CtwoTableHead{Failure} & \CtwoTableHead{Use}\\\midrule
\CtwoStage{1}{Rebuild} & Status $+$ optional feature ID & Invalid construction & Localize error\\
\CtwoStage{2}{Geometry} & Outer diameter $+$ fixed bore/bolt circle $+$ clearance & Wrong or regressed geometry & Check edit\\
\CtwoStage{3}{Reference load} & Visible response & Response above limit & Screen candidate\\
\CtwoStage{4}{Reserved load} & Held-out response & Response above limit & Accept if all pass\\
\bottomrule
\end{tabularx}
\end{table}

\phead{Detection, localization, repair and regression} An overlap test detects a visual symptom. Locating its cause requires inspecting the interpolation or layout rule responsible. A failing software test similarly identifies behavior that can be traced back to a shared dependency. CADSmith combines errors, rendered views and kernel measurements to guide edits \cite{r20}. CADAgentBench reserves some loads for final acceptance, so a design that passes its in-loop checks can still fail an unseen condition \cite{liu2026cadagentbench}. MixAgent learns corrective adjustments from perceived defects, and ReDeck uses DOM diagnostics to guide slide revisions \cite{r99,r78}. Repair should identify the affected entity, apply a bounded change, and check both the requested property and protected requirements. Independent acceptance evidence is particularly important when the same verifier guides optimization and selects the final output.

\phead{Acceptance as a requirement-indexed process} A vector of outcomes records which new and retained requirements pass for $R=R_{\mathrm{new}}\cup R_{\mathrm{keep}}$. For each requirement $j$, a check returns pass, fail or unresolved, together with the observation and source entity where available. A valid repair satisfies the new requirement while retaining protected checks. Acceptance requires satisfying mandatory requirements alongside any aggregate perceptual score. This process also helps diagnose failures: program-level tests can detect invalid instructions, state-level probes can locate an incorrect transformation, and artifact-level inspection can detect effects introduced by a downstream tool. The verifier used for search should be distinguished from the independent evaluation of the delivered result.

\subsection{Learning from executable environments}\label{sec:learning}

\textbf{Accepted programs teach implementation.} An accepted flange script gives a target for supervised learning of how to express the geometry and preserve a relation.

\textbf{Execution trajectories teach diagnosis and recovery.} A trace connects an observation, such as a constraint failure, to the next tool call, correction or decision to stop.

\textbf{Executable checks supervise outcomes.} Tests or measurements on training outputs provide rewards or ranking labels for candidate programs. That signal depends on the behavior the checks cover. Checks reserved for final evaluation stay separate from training and candidate selection.

\begin{figure}[t]\centering
\includegraphics[width=\linewidth]{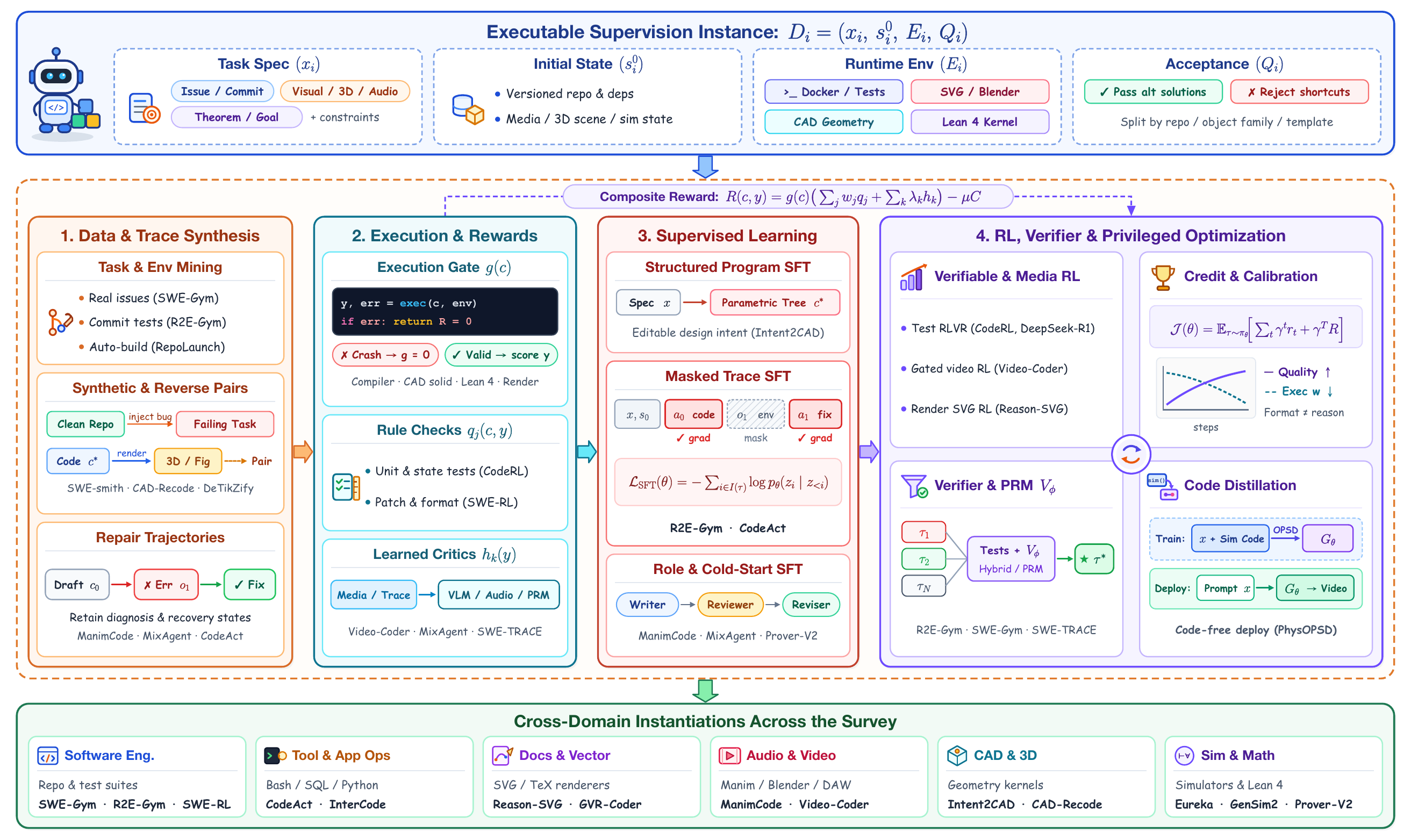}
\caption{Learning from executable environments. A training instance pairs a task specification and initial state with a runtime and an acceptance protocol. The middle panels follow task and trace construction, execution checks and rewards, supervised learning, and the use of these signals in reinforcement learning, verifier training, and privileged distillation. The bottom row shows examples across application domains.}\label{fig:training-loop}
\begin{minipage}{\linewidth}\raggedright\footnotesize
\textit{Note.} SFT means supervised fine-tuning, RLVR means reinforcement learning with verifiable rewards, PRM means process reward model, and OPSD means on-policy self-distillation. The execution gate suppresses the outcome score on failure. Any cost penalty applies separately. The reward curves are schematic.
\end{minipage}
\end{figure}

The same executable environment can furnish all three signals. Given a distribution of tasks $D$, a trajectory $\tau$ can contain observations, actions and resulting state. Supervised training uses code or trajectory targets; reward-based optimization may maximize an expected reward $\mathbb{E}_{x\sim D,\tau\sim\pi_\theta}[R(x,\tau)]$. The reward approximates the specified requirements through measurable criteria. Evaluation should separate generator training, verifier training, search resources and the evidence reserved for final assessment. Figure~\ref{fig:training-loop} connects the executable task, its training signals, and the objectives that use them.

\subsubsection{Task and trajectory construction in software engineering}
\phead{The unit of training experience} An executable task couples a requirement with an initial repository, runtime, and acceptance checks. Its trajectories record how observations lead to localization, edits, tests, and termination. Static code supplies examples of the final implementation. Trajectories give training examples of how to reach it. A rewarded patch represents the requested change when the task specification and verifier accurately capture the intended behavior.

\phead{Task and environment construction} SWE-Gym reconstructs executable repository tasks, and SWE-smith injects defects that break existing tests \cite{r45,r47}. SWE-rebench V2 and SWE-Stream extend history-based construction across languages \cite{badertdinov2026swerebenchv2,liu2026swestream}. SWE-Stream validates 80,874 tasks from 10,728 repositories by reusing existing artifacts and repairing missing setup or test components where needed. The studies use different units: SWE-Gym reports 2,438 reconstructed tasks, SWE-smith reports roughly 50K synthetic task instances, and SWE-rebench V2 reports 32,079 issues across 20 languages. Table~\ref{tab:old4} compares construction routes on one shared failure, an exporter that omits legitimate zero-balance records. Such a comparison controls the requested behavior and checks whether either route creates a shortcut. Commit-derived tasks require a specification and tests that capture the intended change. Injected defects make failure conditions easier to control.

RepoLaunch addresses build and test environment construction across languages and platforms \cite{r50}. Validate an executable task by checking that the reference repair and legitimate alternatives pass and the unchanged program fails. Repository diversity and realistic defects describe the coverage of a collection alongside its task count.

\phead{Trajectory synthesis and curation} A successful patch can follow redundant searches or unsupported intermediate edits, while a failed trajectory can contain a useful diagnosis. Curation should retain the evidence that motivated a change and the tests that confirmed or rejected it. This permits learning from recovery states as well as successful endpoints. Selecting only short successful traces risks removing the exploration needed when a repository’s affected interfaces are initially unknown.

\phead{Supervised learning and reinforcement learning} SWE-Gym and SWE-smith use executable tasks and collected trajectories to train agents \cite{r45,r47}. SWE-RL instead derives a lightweight reference-solution similarity reward from historical software evolution \cite{r51}. This distinction changes what success supervises: similarity rewards agreement with a recorded implementation, whereas test-based rewards assess selected behavior after execution. A valid alternative may differ from the reference, and an incorrect patch may satisfy incomplete tests. SWE-TRACE adds rubric-based process feedback and test-time search \cite{r52}; process rewards likewise need to distinguish evidence-grounded progress from a persuasive but unsupported diagnosis.

\phead{Verifier-guided inference and learning} R2E-Gym combines execution-based tests with execution-free semantic verification \cite{r46}. Tests check the behavior they cover. The learned verifier compares the patch with the requirement and can make errors of judgment. The R2E-Gym example in Section~\ref{sec:empirical} shows how these signals can complement each other. Table~\ref{tab:old5} also compares selectors that rank the same set of candidate patches. For a repair that preserves existing behavior, rank candidates using checks for both the new requirement and affected prior behavior. A larger candidate pool helps to the extent that these checks identify better repairs.

\begin{table}[htbp]\centering
\caption{History and injection for the same export-repair task.}\label{tab:old4}
\begingroup\CtwoTableSetup
\begin{tabularx}{\linewidth}{@{}>{\raggedright\arraybackslash}p{.20\linewidth}GYYY@{}}\toprule
\CtwoTableHead{Stage} & \CtwoTableHead{History} & \CtwoTableHead{Injection} & \CtwoTableHead{Shared check}\\\midrule
\CtwoStage{1}{Split} & Reserve repositories & Use same split & Held-out export tasks\\
\CtwoStage{2}{Specify} & Issue $\to$ task & Rule $\to$ omission & Include zero balances\\
\CtwoStage{3}{Reproduce} & Pinned faulty revision & Clean revision $+$ defect & Reproduce omission\\
\CtwoStage{4}{Test repairs} & Historical fix $+$ alternative & Revert defect $+$ alternative & Export $+$ filter tests\\
\bottomrule
\end{tabularx}
\endgroup

\par\vspace{3pt}
\begin{minipage}{\linewidth}\raggedright\footnotesize
\textit{Note.} Scale is the number of task instances reported by each paper or release. The SWE-rebench V2 count refers to tasks with prebuilt execution environments.
\end{minipage}
\end{table}

\subsubsection{Training targets, rewards and cross-domain learning}
Fine-tuning changes the model's weights, search spends more computation on the current task, and a skill library carries information into later tasks. An evaluation can isolate each contribution by varying training, search budget, or access to retained experience in turn.

Program targets and interaction trajectories supervise different behaviors. A target program teaches a mapping from an input to an executable representation. A trajectory can additionally condition later actions on previous observations. R2E-Gym collects successful interactions in executable software environments and fine-tunes agents on their thoughts and actions \cite{r46}. Thus, supervised learning is compatible with feedback-conditioned behavior when the training examples expose that behavior. Final-program supervision targets code synthesis; interaction trajectories can additionally teach decisions made after an execution failure. The structure of the target is also a learning choice. Intent2CAD compares aligned supervision forms while holding the instructions, data split, model, training strategy, and inference setting fixed \cite{r127}. This design helps distinguish representation effects from changes to the generator. The resulting lesson is methodological: two datasets can describe similar outputs while teaching different ways to organize editable code. A comparison of training data should identify whether it preserves entities, parameters, dependencies, and intermediate decisions, rather than reporting only the number of examples.

Rendering gives a program and its output under a particular runtime. Matching descriptions, representative tasks and adequate test coverage depend on how that data is curated. R2E-Gym’s task construction, for example, uses test outcomes when deriving problem statements from commits and separates repositories used for training from its evaluation repositories \cite{r46}. Such construction and separation choices determine what a downstream result can establish about generalization.

The intended generalization also determines the appropriate data partition: a new repository, object family, reference document, or task template poses a different test. Dataset splits should account for shared assets and templates as well as program strings. Reporting the partitioning unit helps readers distinguish learning a task format from handling new content, and both from adapting to a new execution environment.

Reinforcement learning changes the generator through rewards associated with sampled programs or interactions. The reward can combine execution validity, output similarity, requirement checks, and preference estimates, but these components need to be interpreted individually. RULER derives six semantic, visual, and stylistic criteria from each instruction and scores them on rendered SVGs \cite{ran2026ruler}. A blinded preference study on 150 prompts complements the learned judge. The separate evaluation tests whether a higher rubric reward also improves what viewers see.

A gain on the training metric shows that optimization improved the target score. An independent check tests whether the resulting artifact also improves on the task property of interest. Reward ablations help identify which component affects which metric; held-out tasks and separately validated judgments address different questions. Trajectory-level rewards measure the completed run; assigning credit to individual decisions remains a separate learning problem. Method comparisons should state whether rewards supervise a final artifact, an intermediate state, or a revision decision, and whether independent evidence supports the claimed improvement.

\phead{Data and model optimization} Programmatic environments provide opportunities to record task descriptions, intermediate code, state trajectories, render outputs, and repair decisions. ManimCode \cite{r115} constructs 24,034 filtered, render-verified records containing intermediate programs and corrective feedback. Its role-conditioned training and reinforcement learning for revision target visual self-correction. Video-Coder \cite{r103} constructs 6K supervised and 2K reinforcement-learning examples, then trains a Blender-based draft-generation agent in an interactive harness. Its training uses execution and video rewards, with execution reward influence decreasing as training proceeds. MixAgent \cite{r99} similarly combines supervised and preference-based training for audio corrections. These approaches use different tasks, feedback modalities, and training protocols, but share the objective of internalizing competence previously supplied by expensive inference-time critique.

Training records should retain the observation, proposed edit, and resulting media to connect feedback to the operation it supervises.

\phead{Code as privileged supervision} PhysOPSD uses simulation programs as privileged physical context during on-policy self-distillation of video generators \cite{r116}. The simulation supplies dynamics supervision during training, and the resulting video generator runs directly at deployment. A coding agent that emits the scene program at inference instead delivers an editable structure that can be inspected and rerun.

\subsubsection{Executable supervision: what is the training example?}
An executable training task pairs a requirement $x_i$ with an initial state $s_i^0$, a versioned execution environment $E_i$, and an acceptance protocol $Q_i$. Together they form $\mathcal D_i=(x_i,s_i^0,E_i,Q_i)$. The task may include one or more reference programs or demonstrations. In software, $s_i^0$ includes a repository and dependency versions; in media, it includes source assets, timeline and renderer; in robotics, it includes a simulator or controller and observation channels. The data generator constructs plausible inputs and answers, an executable task and a meaningful success criterion. Acceptance checks should pass reference and alternative valid solutions and reject representative incorrect ones. This last condition is important for tasks with many equivalent programs.

The construction pipeline has distinct stages: sample or recover a task; instantiate a runtime and assets; produce candidate programs or trajectories; execute them; filter or label their outcomes; and split the collection by the intended generalization unit. For a repository-repair dataset, generating a defect from existing tests offers an executable failure but may bias training toward mutation patterns. Deriving requirements from real commits offers historical context but introduces ambiguity about intent and test coverage. For graphics, rendering a reference program supplies an exact program–image pair; accompanying text descriptions require separate semantic validation. A simulated robot task permits repeated trials, but may not capture physical sensing and actuation. These trade-offs explain why task count is insufficient to compare training corpora across domains. DataFlow-Agent composes reusable operators into executable data-preparation workflows from natural-language requirements~\cite{liang2025dataflow}. MathQ-Verify checks the task specification by decomposing math questions into assumptions and testing for contradictions or missing conditions~\cite{shen2026mathqverify}.

\begin{table}[htbp]\centering\CtwoTableSetup
\caption{Training targets supported by evidence from one flange task.}\label{tab:training-comparison}
\begin{tabularx}{\linewidth}{@{}>{\raggedright\arraybackslash}p{.20\linewidth}GYYY@{}}\toprule
\CtwoTableHead{Signal} & \CtwoTableHead{Record} & \CtwoTableHead{Decision} & \CtwoTableHead{Transfer}\\\midrule
\CtwoStage{1}{Program} & Script $+$ accepted part & Write geometry & New diameter\\
\CtwoStage{2}{$+$ Trace} & Query $\to$ edit $\to$ check & Inspect $+$ stop & New feature tree\\
\CtwoStage{3}{$+$ Diagnosis} & Error $+$ feature $\to$ repair & Choose relation & New collision $+$ bore retained\\
\textbf{Rank labels} & Candidates $+$ check results & Select repair & Fixed pool, independent checks\\
\bottomrule
\end{tabularx}
\end{table}

\subsubsection{Supervised learning of programs and interaction policies}
Let $\tau=(x,s_0,a_0,o_1,\ldots,a_{T-1},o_T)$ be a trajectory where $a_t$ is a model-generated action, possibly a program, and $o_{t+1}$ is an observation returned by execution. For demonstrations with model-generated target tokens indexed by $I(\tau)$, a generic masked supervised objective is
\begin{equation}
\mathcal L_{\mathrm{SFT}}(\theta)=-\mathbb E_{\tau\sim D}\sum_{i\in I(\tau)}\log p_\theta(z_i\mid z_{<i}).
\end{equation}
The token sequence $z$ serializes instructions, actions and observations. The mask distinguishes learning to generate actions from reconstructing environment outputs; implementations may choose different target fields. A final-program dataset supervises the delivered code without teaching which intermediate observations justify an edit. Successful agent trajectories can instead demonstrate localization, execution, verification and stopping. They can still contain unnecessary actions or fortuitous repairs. Record the error, its observable symptom, the intervention, and the resulting state so the model can learn when to apply a correction.

ManimCode illustrates this distinction through writer, reviewer and reviser training, with 305,452 role-conditioned examples derived from the filtered records \cite{r115}. Its revision examples link an observed render failure to a correction. Intent2CAD exposes features and parameter relations in the target code while holding the instruction and geometry fixed \cite{r127}. SWE-Stream compares sources of repair trajectories at similar training-token budgets (Table~\ref{tab:r2e-sft}). These studies vary different parts of a training example: what to generate, what to observe, and which action follows the observation.

\subsubsection{Reinforcement learning and verifier design}
For an interactive policy $\pi_\theta$, a general objective is
\begin{equation}
J(\theta)=\mathbb E_{\tau\sim\pi_\theta,E}\left[\sum_{t=0}^{T-1}\gamma^t r_t+\gamma^T R(x,s_T,y)\right],
\end{equation}
where the intermediate terms may encode costs or validated progress, and $R$ measures the delivered outcome. For one-shot program synthesis, $T$ can be one and the reward can be evaluated by executing the candidate. For an agent, rewards depend on a sequence of environment transitions. Practical optimizers estimate advantages from sampled candidates or trajectories, with some regularizing policy updates against a reference policy.

Computable rewards vary in how faithfully they measure task requirements. For software, a test suite can be executed deterministically but still admit an incorrect patch. For video, render success is usually an objective gate, whereas aesthetic or semantic alignment scores may be learned and noisy. A composite reward can distinguish an execution gate $g(c)$ from requirement tests $q_j(c,y)$ and perceptual judgments $h_k(y)$:
\begin{equation}
R(c,y)=g(c)\left(\sum_j w_j q_j(c,y)+\sum_k \lambda_k h_k(y)\right)-\mu C(c,y).
\end{equation}
An execution gate can prevent a visually plausible but non-runnable artifact from being rewarded. However, hard gating can make exploration difficult; a high learned-score weight can reward appearance while sacrificing content; and aggregate reward can hide a failure of a mandatory requirement. Video-Coder changes the influence of execution reward as training proceeds \cite{r103}. ManimCode uses multiple sampled revisions and a leave-one-out relative baseline, combining executability and learned quality feedback \cite{r115}. Both designs combine execution-derived and learned perceptual feedback.

The extracted quantities describe their own training signals. SWE-Stream reports 118,688 successful repair trajectories, Intent2CAD uses 100K paired text--code examples, and PhysOPSD reports 3K instances with simulated variants. ManimCode filters 24,034 source records and Video-Coder reports 6K supervised and 2K reinforcement-learning examples. RULER supplies 30,737 prompt--rubric pairs for scoring six rendered SVG criteria \cite{liu2026swestream,r127,r116,r115,r103,ran2026ruler}. Compare datasets within the kind of record that will supervise the target decision. SWE-RL's similarity reward instead compares changes against recorded solutions \cite{r51}; its alignment with the requested behavior requires separate evaluation.

Credit assignment is especially difficult in long trajectories. A final test failure can arise from an incorrect plan, outdated observation, bad edit, missing asset or faulty verifier. Dense shaping can improve exploration but may reward intermediate actions with no end-to-end benefit. Process feedback must therefore be calibrated against final acceptance and paired with controlled failure examples. Training a separate verifier also introduces a distribution question: the candidate population at deployment may contain failures not seen in the verifier's training set. R2E-Gym illustrates complementary execution-based and execution-free selection \cite{r46}, which must be assessed separately from generator improvement.

\subsubsection{Comparing learning with additional inference computation}
Model adaptation changes $\theta$ or learned auxiliary components; search at inference changes the candidates, observations and computation for a fixed model; memory changes the retrieved information across tasks. These effects can interact. A training comparison keeps the harness and inference policy fixed. A search comparison uses the same model and records candidate count, tool calls, time and cost. A memory comparison changes access to the retained component while keeping other tools and information fixed. Section~\ref{sec:empirical} examines these distinctions using within-study results.

\subsection{Memory, reuse and continual improvement}\label{sec:memory}
A skill library carries reusable code, API conventions, failed attempts, validated skills or project state into a new task. A retrieved program is useful when its preconditions and dependencies match the new setting. Its validation record helps the agent check that match.
SEAR resets the workspace between tasks and retains versioned code and written memories \cite{r143}. Matching the attempt budget across runs with and without the library measures the contribution of that retained material.

A whole solution, a control routine, an editing operation and a runtime convention each carry assumptions into the new task. Record what the agent retrieves, whether it executes it, and whether the preconditions hold. Attaching the originating task, runtime version and validation record lets a reader see where a retrieved routine transfers.

Voyager maintains accepted Minecraft skills \cite{r135}; SEAR distinguishes code-as-policy and live-agent settings and evaluates retained experience under budget-matched conditions \cite{r143}. Tracking skill use, preconditions, outcome and effort shows what the retained program contributes under comparable budgets (Section~\ref{sec:eval}).

\FloatBarrier
\Needspace{.20\textheight}
\section{Benchmarks and Empirical Performance}\label{sec:eval}
What changes when an agent solves with a program? For a choice between complete routes, Table~\ref{tab:vao-evidence} shows the observed quality and cost trade-offs in visual editing. For a change within a route, Section~\ref{sec:empirical} follows what happens when the candidate pool stays fixed and the selector changes. For a change to acceptance, Table~\ref{tab:comparative-evidence} shows how additional loads reject designs that passed visible checks. The task design comes first, followed by what each grader can establish and which comparisons support a decision.

\subsection{Evaluation design}\label{sec:evaluation-design}
Define the comparison at the level of a task instance. For the flange in Chapter~\ref{sec:method}, give both routes the same editable assembly, request and kernel capabilities. Compare native feature editing with an agent-written parameter edit. Grade the outer diameter, unchanged bore and bolt circle, clearance and a withheld load case for both routes. The next outer-diameter request starts from the part each system actually delivered. A separate repeated-variant comparison can test whether writing and validating the script recoups its cost against a native configuration table.

Run both routes on separate copies of each starting state. Match the request, model and accessible CAD operations. In one arm the agent calls fixed editing and measurement tools. In the other it may combine those operations in an authored program. Hold the acceptance grader and retry budget fixed. If the program arm alone can call a load solver or read a diagnostic, report the result as a comparison of complete configurations. Report how often only the program route passes and how often only the fixed-tool route passes. The difference of these two counts divided by all paired tasks gives the net gain. For cost, count failed attempts and needed human correction along with successful runs. One-Eval converts natural-language evaluation requests into executable workflows and retains sample-level evidence so that individual outcomes can be audited~\cite{shen2026oneeval}.

Keep the unit at the task. For $N$ attempts at distinct task instances, let $d_i$ indicate delivery and $q_i$ strict acceptance, with $q_i=0$ if no usable artifact is delivered. Overall acceptance is $N^{-1}\sum_i d_iq_i$. The conditional acceptance denominator is $\sum_i d_i$ when positive. For multiple attempts per task, declare the stop rule and report the accepted result per task subject to that cap. Repeated runs of one task do not supply independent tasks for estimating uncertainty.

\begin{surveybox}{Which Results Are Being Compared?}
Run both routes on the same ten tasks, with a quality score of at least 4 out of 5 required for acceptance. Route A delivers six results, all scoring 5. Route B gives the same scores on those six tasks and delivers four more, scored 4, 4, 2 and 2. Overall acceptance rises from 6/10 to 8/10, while the mean among deliveries falls from 5.0 to 4.2. On the six tasks both routes deliver, quality is unchanged. B expands coverage by two accepted tasks. The comparison on shared deliveries answers a narrower question and says nothing about the four A did not deliver.
\end{surveybox}

\subsection{Evaluation targets}\label{sec:targets}
\begin{figure}[htbp]\centering
\includegraphics[width=\linewidth]{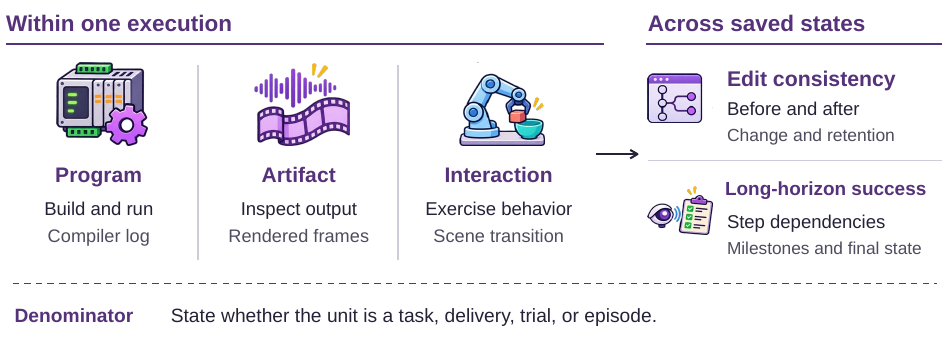}
\caption{A domain-independent view of evaluation targets: program correctness, artifact quality, interaction success, edit consistency and long-horizon completion.}\label{fig:old14}
\end{figure}

Figure~\ref{fig:old14} identifies five targets. A single workflow can need several: in an editable report, the script should compute the correct values, the chart should communicate them, and a later request should preserve the calculations it leaves in force. Each target requires its own evidence.

Within a run, a build log establishes whether the program executes, a rendered artifact exposes its presentation, and a state transition reveals what an interaction accomplished. Across states, compare the requested edit and retained properties, or track dependent steps through the final episode state. Keep the unit with the metric when reporting results: tasks for end-to-end acceptance, deliveries for conditional quality, trials for repeated control, and episodes for a chain of dependent requests.

\subsubsection{Program correctness}
Use a fixed execution environment and run inputs that distinguish competing implementations. A repository patch can build while still failing the issue-reproducing tests or a test of a previous caller. A symbolic equation can reproduce the supplied observations while predicting poorly on held-out inputs \cite{r29,r154}. A successful run clears the environment and execution gate. Behavioral correctness depends on whether the tests exercise the required behavior, including edge cases and inputs the solver did not use to revise its program.

\subsubsection{Artifact quality}
Inspect the delivered artifact against its intended use. A reconstructed chart can closely match a reference image while computing the wrong aggregation, which a second dataset can expose. An exported lesson can render cleanly while revealing a label before the concept it names, so timing and explanation need checks of their own \cite{r80,zhang2026plotcraft,r115}. A quality comparison between routes should give both visual and semantic criteria a clear unit of assessment. If the intervention also changes which outputs reach evaluation, compare delivered quality alongside end-to-end acceptance and inspect quality on the tasks both routes complete.

\subsubsection{Interaction success}
Check the transition and its resulting state. A demonstration match can show which control an agent selected. An export test should open the delivered file and verify the requested date range. A database task can inspect the intended writes and protected records, while a tabletop task can measure the red block's final position after the gripper releases it \cite{r67,r5,r141}. A system worth deploying should also complete the operation correctly from a partially changed state: interrupted application writes can be missing or duplicated on retry, and a physical action may need a fresh observation before it can safely be repeated.

\begin{figure}[t]\centering
\includegraphics[width=\linewidth]{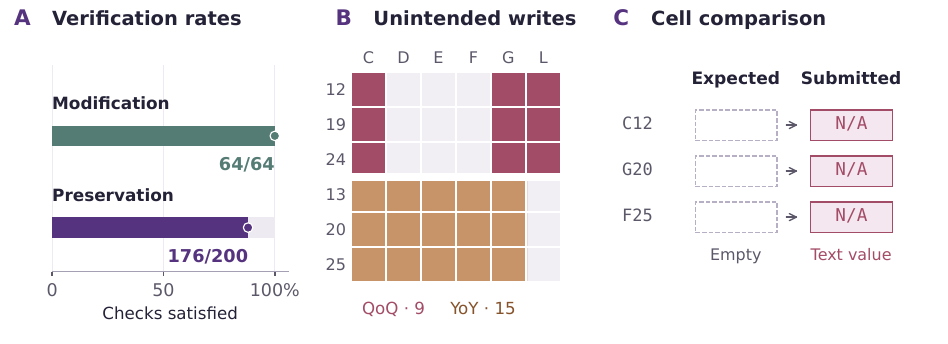}
\caption{Edit verification on SpreadsheetBench 2 Verified, task \texttt{Template\_06\_14}, reported Sonnet 5.5 run \cite{spreadsheetBench2Verified2026}. \textbf{(A)} All 64 modification checks passed, while 24 of 200 regression checks failed. \textbf{(B)} Locations of unintended writes on the \texttt{SegmentRevenue} sheet. \textbf{(C)} Three examples show how the submission replaced required blanks with \texttt{N/A}. The self-check reused the agent's own fill plan.}\label{fig:old13}
\end{figure}

\subsubsection{Edit consistency}
Check both the requested change and the obligations that survive it. Figure~\ref{fig:old13} shows how a workbook can pass every requested modification and still fail its regression checks. In a parametric CAD part, changing a bolt-circle diameter should move all dependent holes while preserving constraints on their count and spacing \cite{r122}. The grader can evaluate the protected cells, geometric predicates or previous tests directly. A new-feature score alone will give these failures credit.

SpreadsheetBench 2 Verified gives a concrete preservation failure. On \texttt{Template\_06\_14}, the reported Sonnet 5.5 submission passed all 64 modification checks on the \texttt{SegmentRevenue} worksheet and only 176 of 200 regression checks. It inserted \texttt{N/A} in 24 cells that should have stayed empty, nine quarter-on-quarter and 15 year-on-year. The agent used its own fill plan as the expected state and restricted its preservation check to cells outside that plan \cite{spreadsheetBench2Verified2026}. Compare the written cells against an independently specified set of permitted changes. This catches edits that are consistent with the plan and inconsistent with the workbook contract.

\begin{table}[t]\centering\small
\caption{Which evaluation targets gain evidence as the grading protocol goes beyond a single delivery.}\label{tab:landscape}
\begingroup
\CtwoTableSetup
\newcommand{\targetdirect}{\cellcolor{BrandPurple!11}\textcolor{BrandPurple}{$\bullet$}}
\newcommand{\targetproxy}{\textcolor{BrandPurple}{$\circ$}}
\begin{tabularx}{\linewidth}{@{}>{\raggedright\arraybackslash}p{.13\linewidth}Y>{\raggedright\arraybackslash}p{.22\linewidth}G>{\centering\arraybackslash}p{.068\linewidth}>{\centering\arraybackslash}p{.081\linewidth}*{2}{>{\centering\arraybackslash}p{.068\linewidth}}>{\centering\arraybackslash}p{.081\linewidth}@{}}\toprule
\CtwoTableHead{Stage} & \CtwoTableHead{Benchmark} & \CtwoTableHead{Check} &
\CtwoTableHead{Code} & \CtwoTableHead{Artifact} & \CtwoTableHead{State} & \CtwoTableHead{Edit} & \CtwoTableHead{Run}\\\midrule
\CtwoStage{1}{Delivery} & VibeVideoBench \cite{r21} & Playback + rubric && \targetdirect &&&\\
 & GameCraft-Bench \cite{r19} & Launch $\to$ playtest & \targetproxy & \targetdirect & \targetdirect &&\\
 & CodeActionBench \cite{r141} & Final scene & \targetproxy && \targetdirect &&\\\midrule
\CtwoStage{2}{Added checks} & DeepSWE \cite{datacurve2026deepswe} & Issue + regression tests & \targetdirect &&& \targetdirect &\\
 & SpreadsheetBench 2 Verified \cite{spreadsheetBench2Verified2026} & Recalculate $\to$ protected cells & \targetproxy &&& \targetdirect &\\
 & CADAgentBench \cite{liu2026cadagentbench} & Held-out loads & \targetproxy & \targetdirect &&&\\
 & Science Prediction Universe \cite{tu2026spu} & Hidden observations && \targetdirect &&&\\\midrule
\CtwoStage{3}{Series} & PaperBenchX \cite{wu2026paperbenchx} & Replay $\to$ evidence & \targetdirect & \targetdirect &&& \targetproxy\\
 & DECKBench \cite{r81} & Sequential deck edits & \targetproxy & \targetdirect && \targetproxy & \targetdirect\\
 & EvoWeb \cite{r65} & Carry app state $\to$ cumulative tests & \targetproxy && \targetproxy & \targetdirect & \targetdirect\\\bottomrule
\end{tabularx}
\CtwoTableNote{\textcolor{BrandPurple}{$\bullet$} dedicated check. \targetproxy\ partial/proxy check. Blank = no dedicated check. Run = dependent episode. See Section~\ref{sec:targets}.}
\endgroup

\end{table}

Checking preservation separately can change which system a practitioner would choose. ChartRevise reports that fine-tuning improves request recall in 19 of 20 model--benchmark combinations but reduces gratuitous changes in only 10. Its source-level judgments complement a separate execution and rendering check \cite{tang2026chartrevise}. In Code4Scene's public editing evaluation, 64 of 187 submissions that recover every target still change unrelated scene content. On the public indoor cases, two configurations recover all targets in 20 and 17 scenes, respectively. Requiring preservation changes those counts to 15 and 16 and reverses their ordering \cite{ye2026code4scene}. For a maintained artifact, report both changes satisfied and protected properties violated. A single edit score can obscure which system will create the next round of repair work.

For sequential edits, let $x_k$ be the next request and $s_k$ the submitted state. The retention score $M_k$ measures obligations that were already satisfied and still apply:
\begin{equation}
 s_k=F_\theta(s_{k-1},x_k),\qquad M_k=\frac{\sum_{j\in I_k}w_j V_j(s_k)}{\sum_{j\in I_k}w_j}.
\end{equation}
Here $I_k$ is the set of those obligations, $V_j$ evaluates obligation $j$, and $w_j$ is a nonnegative weight. Report $M_k$ when the denominator is positive and score success on $x_k$ separately. Give the next request the actual submitted state $s_k$ so that a regression can affect downstream work.

\subsubsection{Long-horizon completion}
The unit is an episode with dependent steps or requests. In cumulative web development, a later feature must integrate with the application the agent built in previous rounds \cite{r65}. In paper reproduction, an early implementation choice affects whether later experiments run and regenerate the figure or table claimed by the paper \cite{wu2026paperbenchx}. Record which milestones pass and whether the entire chain reaches acceptance. Independent requests against clean snapshots can help diagnose individual skills. Running them as one episode reveals whether dependencies survive. Reusing the resulting program or skill on a fresh project or scene requires a further test with that new starting state.

\subsection{Benchmark coverage}\label{sec:landscape}
The five targets recur across fields, while the grader's access to the submitted result changes the claim it can support. Read Table~\ref{tab:landscape} from inspection of the delivered result to checks of additional obligations and then to dependent work. DeepSWE can check preservation on one patch. SpreadsheetBench 2 Verified checks protected cells after a specified edit and recalculation. EvoWeb carries the actual app forward so a defect can affect the next request. CADAgentBench uses a different extension: it holds the submitted design fixed and changes the load used to judge it. The choice is between expanding the acceptance check on the current result and testing what happens when that result becomes the starting point for more work.

Choose checks that match the intended use. VISTA probes controls during use, and AppWorld judges which records were changed or protected \cite{r62,r5}. ChartMimic checks the visual result. A spreadsheet regression check can detect a write that the view does not reveal \cite{r80,spreadsheetBench2Verified2026}. VibePrevisBench compares authored Blender scenes and visual proxies, while VibeVideoBench also checks export and audiovisual requirements \cite{r114,r21}. A follow-up FreeCAD edit establishes whether the design history remains useful, whereas a held-out CADAgentBench load tests the same design under a new condition \cite{r122,liu2026cadagentbench}. GameCraft-Bench replays gameplay interactions and RoboDojo evaluates manipulation in simulation and on hardware \cite{r19,r166}. SciWorkBench grades delivered scientific artifacts; PaperBenchX assesses which findings a fresh replay recovers \cite{zhang2026sciworkbench,wu2026paperbenchx}.

OmniaBench evaluates general agents on single-turn and multi-turn tasks across executable environments with explicit state spaces~\cite{shen2026omniabench}. EngiWorld focuses on professional engineering workflows, using domain-specific verifiers to check intermediate and final artifacts for geometric validity, physical feasibility, and compliance with design rules~\cite{gao2026engiworld}.

For the flange, every check in Table~\ref{tab:old21} starts where an earlier check can leave a failure unresolved. Correct feature code permits geometry inspection, and static geometry inspection leaves the assembly path to be tested. Once the initial design passes, preservation during a specified revision and completion of a dependent series require different tests. Use the domain protocols below to select the check that reaches the actual delivery obligation.

\begin{table}[!htbp]\centering\small
\caption{Five claims about the same flange workflow and the additional check each requires.}\label{tab:old21}
\begingroup\CtwoTableSetup
\begin{tabularx}{\linewidth}{@{}>{\raggedright\arraybackslash}p{.21\linewidth}GYYY@{}}\toprule
\CtwoTableHead{Stage} & \CtwoTableHead{Pass} & \CtwoTableHead{Gap} & \CtwoTableHead{Check}\\\midrule
\CtwoStage{1}{Code} & Script builds & Wrong feature / dimension & Edit $\to$ parameter assertions\\
\CtwoStage{2}{Artifact} & Edit passes & Clearance / tolerance violation & Solid $\to$ drawing + mating checks\\
\CtwoStage{3}{State} & Static fit passes & Collision during insertion & Insertion replay $\to$ final state\\
\CtwoStage{4}{Edit} & First variant passes & New outer diameter shifts bolt circle & Outer diameter $+$ fixed bore/bolt circle\\
\CtwoStage{5}{Run} & One revision passes & Cross-release regression & Carry state $\to$ variant series + handoff\\\bottomrule
\end{tabularx}
\endgroup

\end{table}

\subsubsection{Software engineering}\label{sec:swe-eval}
Table~\ref{tab:old5} separates three mechanisms. CI examples change the evidence, training changes the candidate pool, and reranking can recover a passing patch in that pool. Table~\ref{tab:old6} follows acceptance from a single function to a release. Report partial test credit and full-task acceptance separately, and replay regressions at the scope of the intended deliverable.

\begingroup\CtwoTableSetup
\setlength{\LTpost}{1.5pt}
\begin{longtable}{@{}>{\raggedright\arraybackslash}p{.16\linewidth}G>{\raggedright\arraybackslash}p{.25\linewidth}>{\raggedright\arraybackslash}p{.26\linewidth}>{\raggedright\arraybackslash}p{.275\linewidth}@{}}
\caption{Where software gains occur, from guidance to candidate selection. The final row compares grading scopes.}\label{tab:old5}\\
\toprule
\CtwoTableHead{Contrast} & \CtwoTableHead{Setup} & \CtwoTableHead{Result} & \CtwoTableHead{Meaning}\\\midrule
\endfirsthead
\toprule
\CtwoTableHead{Contrast} & \CtwoTableHead{Setup} & \CtwoTableHead{Result} & \CtwoTableHead{Meaning}\\\midrule
\endhead\bottomrule\endfoot
\textbf{Prior guidance} & RETRACE: earlier CI cases, same solver \cite{muna2026retrace} & Pass@1\newline \CtwoShift{19.6\%}{31.9\%} & Better repairs from prior cases\\[2pt]
\textbf{Training} & Kimi K2.7 Code: before/after RL, same harness \cite{mehta2026codingrl} & Pass@1\newline \CtwoShift{26.5\%}{43.4\%} & More tasks solved with the same tools\\[2pt]
\textbf{Selection} & Same pairwise ranker and 8 patches/issue, with a gate added \cite{sunkaraneni2026boosting} & Resolved\newline \CtwoShift{75.8\%}{76.4\%} & Gate adds 0.6 pp on this pool\\[2pt]
\midrule
\textbf{Scoring scope} & NL2Repo-Bench vs. E2E-SWE \cite{r32,r33} & NL2Repo: \textbf{$\sim$40\%} tests\newline E2E-SWE: \textbf{11.7--67.7\%} pass@1 & Test credit vs. finished projects\\[2pt]
\end{longtable}
\CtwoTableNote{RETRACE: 408 held-out CI tasks, full replay, mini-SWE-agent/MiniMax-M2.5. Kimi: 113 DeepSWE tasks. Critic: SWE-bench Verified, GPT-5.4 nano candidates. The gate removes patches with no critic support before ranking. The last row gives separate studies. E2E-SWE spans 13 models on 186 tasks.}
\endgroup
\vspace{1em}

Maintainer review adds a different acceptance test. In a METR study of 95 issues across three SWE-bench Verified repositories, maintainers reviewing historical AI patches gave merge approval at a rate about 24 points below the automated score after calibration on previously merged human patches \cite{whitfill2026merge}. For a change meant to land, record review time and reasons for rejection as well as test outcomes. The study grades first submissions under retrospective review, so the operational comparison should also give each route a chance to respond to review.

\begingroup\CtwoTableSetup
\begin{longtable}{@{}>{\raggedright\arraybackslash}p{.16\linewidth}G>{\raggedright\arraybackslash}p{.245\linewidth}>{\raggedright\arraybackslash}p{.285\linewidth}>{\raggedright\arraybackslash}p{.255\linewidth}@{}}
\caption{Software checks by execution scope, from one function to the full workflow.}\label{tab:old6}\\
\toprule
\CtwoTableHead{Stage} & \CtwoTableHead{Check} & \CtwoTableHead{Benchmarks} & \CtwoTableHead{Gap}\\\midrule
\endfirsthead
\toprule
\CtwoTableHead{Stage} & \CtwoTableHead{Check} & \CtwoTableHead{Benchmarks} & \CtwoTableHead{Gap}\\\midrule
\endhead\bottomrule\endfoot
\textbf{Reference match} & Text $+$ identifiers & RepoBench v1.1, CrossCodeEval \cite{r27,repobenchRelease,r28} & Same text, wrong behavior\\[2pt]
\midrule
\CtwoStage{1}{Function} & Run $+$ test edge cases & HumanEval, MBPP, EvalPlus, LiveCodeBench v6 \cite{r24,r25,mbppProtocol,r36,evalplusRelease,r37,lcbRelease} & Breaks on an unseen input\\[2pt]
\CtwoStage{2}{Repair} & Issue test $+$ regression tests & SWE-bench (Verified, Live, Pro V2), DeepSWE \cite{r29,r53,r59,sweLiveRelease,r50,r56,dan2026sweprov2,datacurve2026deepswe} & Fix breaks an existing caller\\[2pt]
\CtwoStage{3}{Project} & Install $\to$ end-to-end tests & NL2Repo-Bench, E2E-SWE, ProgramBench \cite{r32,nl2repoRelease,r33,yang2026programbench} & Working parts fail together\\[2pt]
\CtwoStage{4}{Workflow} & CI or runtime checks after a release change & SWE-EVO, CI-Repair-Bench, Terminal-Bench 4.1, METR TH1.1 \cite{r34,muna2026retrace,r57,terminalbench41release,r58,metrTH11} & Fix leaves a downstream job broken\\[2pt]
\end{longtable}
\endgroup

\FloatBarrier
\subsubsection{Web applications and software operation}\label{sec:web-eval}
The evidence in Table~\ref{tab:old8} follows an operation from control choice to persistent state. A localized export button can fail to fire, a working operation can export the wrong records, and a correct export on a clean workspace can fail after an earlier request changed the app. VISTA's gap between localization and behavior shows where the first transition loses cases (Table~\ref{tab:comparative-evidence}). For a repeated or interrupted workflow, the final check should reopen the file and rerun the operation from the partially updated state. Count missing and duplicate writes alongside successful delivery.

\begin{table}[htbp]\centering
\caption{Web and software-operation protocols from action choice to persistent state.}\label{tab:old8}
\begingroup\CtwoTableSetup
\begin{tabularx}{\linewidth}{@{}>{\raggedright\arraybackslash}p{.16\linewidth}GYYY@{}}
\toprule
\CtwoTableHead{Stage} & \CtwoTableHead{Check} & \CtwoTableHead{Benchmarks} & \CtwoTableHead{Gap}\\\midrule
\CtwoStage{1}{Select} & Element $+$ command match & Mind2Web \cite{r67} & Right control, no effect\\[2pt]
\CtwoStage{2}{Trigger} & Click control $\to$ observe event & VISTA v4 \cite{r62} & Export button does nothing\\[2pt]
\CtwoStage{3}{Verify} & Goal state $+$ protected records & WebArena-Verified, OSWorld, AppWorld \cite{elhattami2025webarena,r69,r5} & Wrong filters or extra writes\\[2pt]
\CtwoStage{4}{Carry over} & Next request $+$ prior checks & EvoWeb \cite{r65} & Earlier edit breaks new feature\\[2pt]
\bottomrule\end{tabularx}
\endgroup

\end{table}

\FloatBarrier
\subsubsection{Documents, design and data}\label{sec:docs-eval}
Table~\ref{tab:old10} connects checks that each expose a different failure behind a plausible rendering. A chart from the wrong aggregation may match one image but fail when its data change. A chart with the right data can still break on a filter event. A deck can remain visually intact and lose a link or element needed in its next revision. Use a controlled input change or edit to test those dependencies. DeckQuiz tests whether a model reading the rendered slides can recover paper-grounded facts \cite{r78}. A claim about a human audience requires a corresponding reader or learning study.

\begingroup\CtwoTableSetup
\begin{longtable}{@{}>{\raggedright\arraybackslash}p{.16\linewidth}G>{\raggedright\arraybackslash}p{.245\linewidth}>{\raggedright\arraybackslash}p{.285\linewidth}>{\raggedright\arraybackslash}p{.255\linewidth}@{}}
\caption{Document and visualization checks for appearance, behavior and reader use.}\label{tab:old10}\\
\toprule
\CtwoTableHead{Target} & \CtwoTableHead{Check} & \CtwoTableHead{Benchmarks} & \CtwoTableHead{Gap}\\\midrule
\endfirsthead
\toprule
\CtwoTableHead{Target} & \CtwoTableHead{Check} & \CtwoTableHead{Benchmarks} & \CtwoTableHead{Gap}\\\midrule
\endhead\bottomrule\endfoot
\textbf{Appearance} & Render $\to$ match reference & DeTikZify, SVG-Bench, ChartMimic, SlidesBench, PPTEval \cite{r70,r71,r80,r77,r76} & Matching pixels, hard-coded chart\\[2pt]
\textbf{Data fidelity} & Source values $+$ brief & PlotCraft, DeepPresenter \cite{zhang2026plotcraft,deepPresenter2026} & Wrong aggregation\\[2pt]
\textbf{Interaction} & Trigger event $\to$ inspect state & IChart2Code, ChartInt \cite{r75,bian2026chartint} & Broken filter or hover\\[2pt]
\textbf{Preservation} & Edit and recalculate $+$ check retained ranges & SpreadsheetBench, SpreadsheetBench 2 Verified, DECKBench \cite{r82,spreadsheetBench2Verified2026,r81} & Change corrupts a protected range\\[2pt]
\textbf{Model-reader QA} & Rendered slides $\to$ fact questions & DeckQuiz \cite{r78} & Source facts hard to recover\\[2pt]
\end{longtable}
\endgroup

\FloatBarrier
\subsubsection{Audio and video}\label{sec:media-eval}
A playable export, a high visual score and synchronization are distinct outcomes. VibeVideoBench reports high agreement on system ranks, yet in its stress test one judge failed to name either an induced 0.5 s or 1.5 s audio delay in any of 15 reports per condition. Those files passed the program checks \cite{r21}. If a brief requires synchronization, specify the same event on the video and audio tracks and measure the offset in the final export. Use perceptual review for what is not expressed by a timestamp, such as pacing or explanation. Tables~\ref{tab:old12} and~\ref{tab:old13} locate those checks at different stages of the same delivery.

\begin{table}[h]\centering
\caption{Media results by the acceptance claim their measurements support.}\label{tab:old12}
\begingroup\CtwoTableSetup
\begin{tabularx}{\linewidth}{@{}>{\raggedright\arraybackslash}p{.16\linewidth}GYYY@{}}
\toprule
\CtwoTableHead{Contrast} & \CtwoTableHead{Setup} & \CtwoTableHead{Result} & \CtwoTableHead{Meaning}\\\midrule
\textbf{Trace vs. render} & ALGOGEN and Manim-Direct \cite{r95} & Valid traces \textbf{599/600} (99.8\%)\newline Finished renders \textbf{165/200} (82.5\%) & Different outputs and denominators\\[2pt]
\textbf{Mix correction} & MixAgent: initial vs. corrected mix \cite{r99} & Reference error \textbf{$\Delta=-19\%$} & Better reference alignment\\[2pt]
\textbf{Feedback trade-off} & VibeVideoAgent: rendered feedback, same Claude Opus 5.5 \cite{zheng2026vibevideoagent} & Perception (/5) \CtwoShift{4.03}{4.43}\newline Compliance \CtwoShift{99.92\%}{98.59\%} & Quality rises, compliance drops\\[2pt]
\textbf{Color leakage} & WorldDraft: draft/target color conflict \cite{r6} & Wan 3.0: \textbf{27.39\%}\newline Wan2.1-VACE: \textbf{64.17\%} & Motion draft also transfers color\\[2pt]
\textbf{Cut quality} & Timeline-Bench \cite{gupta2026timelinebench} & \textbf{562/771} failures: quality only & Screen playable cuts for craft\\[2pt]
\textbf{Judge agreement} & VibeVideoBench: 3 panels \cite{r21} & System ranks (Spearman) \textbf{.95--.98}\newline Video scores (Pearson) \textbf{.44--.50} & Rankings leave per-video defects open\\[2pt]
\bottomrule\end{tabularx}
\CtwoTableNote{Trace totals pool three models on 200 tasks each. MixAgent reports relative error change on MedleyDB. VibeVideoAgent uses 239 tasks. Leakage counts audited timestamps. Timeline-Bench pools 16 setups on 56 jobs. Per-video correlations use 1,927 delivered videos; ranks use nine systems.}
\endgroup

\end{table}

Timeline-Bench starts from raw footage and a brief. Across 896 runs on 56 jobs, 562 of the 771 unresolved runs passed every check except the quality test, which was calibrated with blind judgments by professional editors \cite{gupta2026timelinebench}. A format or synchronization check would miss this failure class. Grade editorial choices on the delivered cut and exercise subsequent edits separately if a reusable timeline is part of the brief.

\FloatBarrier
\subsubsection{CAD and 3D design}\label{sec:cad-eval}
Table~\ref{tab:old15} follows a model into successively more demanding uses. Matching base geometry is enough for some reconstruction tasks. Reuse demands the right response to a parameter change. Assembly and physical deployment add joint motion, fit or feasibility. BenchCAD~2.1 and CADEngBench supply checks at those downstream stages. CADAgentBench adds withheld loads after design submission, showing why passing the visible simulation does not establish deployment feasibility (Table~\ref{tab:comparative-evidence}). Choose the acceptance level from how the delivered model will be used.

\begin{table}[htbp]\centering
\caption{Audio and video protocols from executable representation to audience benefit.}\label{tab:old13}
\begingroup\CtwoTableSetup
\begin{tabularx}{\linewidth}{@{}>{\raggedright\arraybackslash}p{.16\linewidth}GYYY@{}}
\toprule
\CtwoTableHead{Stage} & \CtwoTableHead{Check} & \CtwoTableHead{Benchmarks} & \CtwoTableHead{Gap}\\\midrule
\CtwoStage{1}{Executable} & Valid trace $+$ executable scene & ABC-Eval, ALGOGEN, PRISM, Animation2Code \cite{r106,r95,r117,r111} & Valid trace, wrong timing\\[2pt]
\CtwoStage{2}{Rendered} & Effect order $+$ timing $+$ visibility & LP-Fx, RIME, Code2Video-Compass, VibePrevisBench \cite{r97,r112,r118,r114} & Wrong effect order or hidden object\\[2pt]
\midrule
\textbf{Source edit} & Playable export $+$ requested change $+$ preserved source & AVCodeEdit, VibeVideoBench \cite{chen2026avcodeedit,r21} & Unintended source change\\[2pt]
\textbf{Teaching} & Playback $\to$ comprehension & TheoremExplainBench, MMMC/TeachQuiz \cite{r91,r92,r115} & Clean render, weak explanation\\[2pt]
\bottomrule\end{tabularx}
\endgroup

\end{table}

BenchCAD 2.1 retains the 100 Core cases in six task families and uses deterministic geometry, placement or schematic scoring, depending on the task. It changes the harness to at most 60 rounds with a 500,000-output-token budget and updates the board-to-schematic scorer. The earlier 2.0 setup allowed 30 rounds and used a different scorer on that track \cite{benchcad21}. A comparison of model scores should use the same release, harness limits and track.

PySWBench evaluates text- and drawing-based generation on 150 parts and 40 separate within-family modifications in SolidWorks. It records modeling execution and construction errors alongside requirement satisfaction. Parametric CAD Bench v3 instead uses a pinned FreeCAD runtime and scores the submitted native document on 30 text creations, 40 drawing reconstructions and 30 create-and-edit tasks. CADTestBench pairs separate executable geometric and topological requirement checks for two prompts per part across 200 parts, separating abstract and dimensioned instructions \cite{deng2026pyswbench,r122,r129}. A part can agree with the reference shape while its edit later breaks a constraint, so keep the initial agreement and follow-up edit scores distinct.

CADEngBench-P uses the same 300 parts for creation and functional editing, yielding 600 tasks. It checks boundary-representation validity and engineering behavior, including matched linear-static finite-element analysis on 164 eligible parts. The assembly track selects 150 body pairs and reserves 30 for development, leaving 120 for reported model comparisons. Its joint and motion tests measure what two already valid bodies do together. BlenderGym starts from a scene and a target change on 245 pairs across five edit types. Each task fixes rendered-view metrics, such as photometric loss and CLIP similarity, or geometric distances for applicable 3D edits \cite{cadengbench26,r128}.

\begin{table}[htbp]\centering
\caption{CAD and 3D protocols from geometric agreement to downstream use.}\label{tab:old15}
\begingroup\CtwoTableSetup
\begin{tabularx}{\linewidth}{@{}>{\raggedright\arraybackslash}p{.16\linewidth}GYYY@{}}
\toprule
\CtwoTableHead{Target} & \CtwoTableHead{Check} & \CtwoTableHead{Benchmarks} & \CtwoTableHead{Gap}\\\midrule
\textbf{Geometry} & Rebuild $+$ check dimensions or distances & PySWBench, CADTestBench, BlenderGym \cite{deng2026pyswbench,r129,r128} & Plausible view, wrong shape\\[2pt]
\textbf{Parametric edit} & Change parameter $\to$ check dependent features & Parametric CAD Bench v3 \cite{r122} & Holes lose alignment after edit\\[2pt]
\textbf{Integration} & Assembly fit, schematic connectivity or joint motion & BenchCAD 2.1, CADEngBench \cite{benchcad21,cadengbench26} & Valid part, failed assembly\\[2pt]
\textbf{Load cases} & Visible $\to$ visible $+$ held-out loads & CADAgentBench \cite{liu2026cadagentbench} & Fails under new loads\\[2pt]
\bottomrule\end{tabularx}
\endgroup

\end{table}

\FloatBarrier
\subsubsection{Games, embodiment and simulation}\label{sec:games-eval}
Table~\ref{tab:old17} moves the acceptance check from a runnable world to the behavior it makes possible under different states. A playthrough verifies a reachable path, while a targeted state probe can exercise a rule that the trajectory never encounters. Benchmarks such as GameEngineBench, 3D GameDev Arena and 3AGameFactory-GameBench test different points in that progression, including engine integration, actual play and missing-evidence coverage. Huang et al.\ use one GUI agent to find behaviors during game development and a separate rubric-bearing agent to assess the submission \cite{huang2026guigames}. Their separation suggests a practical test design: let the developer see ordinary playthroughs and hold back checks for specific state transitions, such as returning through the door after a key has been consumed. When the deliverable becomes a robot policy, the same logic calls for assessing new scenes and reporting both per-attempt success and best-of-retry coverage.

The program starts from different assets in different game studies. GameDevBench measures pass@1 on 333 Godot edits (154 base tasks and 179 variants) and describes an eight-person task and test review. GameEngineBench tests 110 Unreal Engine 5 C++ changes across nine existing projects, including interactions between clients. Code2Games starts from a generated base world. Its study uses ten briefs, two approximately 50-second replays per game and 15 human raters. All projects reached executable status within five repairs in the reported runs \cite{r133,gameenginebench26,r132}. GameCraft-Bench requires a launch before applying its rubric on 140 tasks and sets separate solve and grading budgets of 7,200 and 1,800 seconds. Twelve authors contributed specifications or rubrics. 3D GameDev Arena starts from briefs and reference images for 108 browser-game tasks across 14 genres, then separates functional tests, agent playtesting and blind human preference \cite{r19,gamedev_arena26}.

3AGameFactory-GameBench follows the handoffs between stages by evaluating runnable white-box builds, standalone assets, and playtesting with refinement. It has 60 game briefs on Unity, Godot, Three.js and Unreal Engine 5, and 1,741 asset-generation tasks assessed with modality-specific criteria. The main refinement experiment uses 13 large Unity or Unreal tasks with shared starting projects and supplied 3D assets. Report stage dimensions and check coverage when comparing those revisions \cite{gamefactory_bench26}. VeriGame measures the evaluator itself. Its validation uses 100 specifications, five repeats and a majority reference from three experts, with unverified labels from its Agent-as-a-Verifier baseline counted as disagreements \cite{r134}.

Exploration asks what a program can do; world modeling asks what its predictions preserve. Voyager runs three exploration seeds and measures item discovery, then reports four transfer tasks with three attempts per task through Mineflayer. It budgets 160 prompting iterations for exploration and 50 for transfer. Djaffal et al.\ test 44 scenarios for validity, structural fidelity and semantic coverage, with scenario conditions tied to their Python or JSON representations \cite{r135,djaffal2026worldmodels}. Compare predictions under the stated input and reference condition.

Generated environments and reward programs are judged by downstream learners. SimScale uses one simulated demonstration per task and assesses transfer on three tasks with five held-out physical object sets per task and 20 rollouts per set. GARDEN freezes its reward code and trains fresh learners on four held-out scenarios, measuring Overcooked returns or SMAX win rates \cite{dai2026simscale,urgun2026garden}. A simulation-score gain and a physical transfer gain apply to different test populations.

\begingroup\CtwoTableSetup
\begin{longtable}{@{}>{\raggedright\arraybackslash}p{.16\linewidth}G>{\raggedright\arraybackslash}p{.245\linewidth}>{\raggedright\arraybackslash}p{.285\linewidth}>{\raggedright\arraybackslash}p{.255\linewidth}@{}}
\caption{Game build and play checks, followed by separate dynamics and deployment protocols.}\label{tab:old17}\\
\toprule
\CtwoTableHead{Target} & \CtwoTableHead{Check} & \CtwoTableHead{Benchmarks} & \CtwoTableHead{Gap}\\\midrule
\endfirsthead
\toprule
\CtwoTableHead{Target} & \CtwoTableHead{Check} & \CtwoTableHead{Benchmarks} & \CtwoTableHead{Gap}\\\midrule
\endhead\bottomrule\endfoot
\CtwoStage{1}{Build} & Build $+$ verify requested behavior & GameDevBench, GameEngineBench, Code2Games \cite{r133,gameenginebench26,r132} & Working build, broken rule\\[2pt]
\CtwoStage{2}{Play} & Playthrough $+$ probe rare states & GameCraft-Bench, VeriGame, 3D GameDev Arena, 3AGameFactory-GameBench \cite{r19,r134,gamedev_arena26,gamefactory_bench26} & Untested rare rule violation\\[2pt]
\midrule
\textbf{Dynamics} & Check transitions or test learned policy on held-out scenarios & Executable world models, SimScale, GARDEN \cite{djaffal2026worldmodels,dai2026simscale,urgun2026garden} & Policy fails in a changed world\\[2pt]
\textbf{Deployment} & Per-attempt success $+$ scene coverage; transfer tests & CodeActionBench, Voyager, ACE-CaP-0, SEAR \cite{r141,r135,r142,r143} & High retry coverage, low reliability\\[2pt]
\end{longtable}
\endgroup

CodeActionBench runs three attempts on each of 25 task--scene pairs, using task-specific tool and simulated-time limits. Report success over all 75 trials and coverage over the 25 fixed scenes separately. ACE-CaP-0 evaluates a frozen program over eight physical tasks with 30 trials each. Its development permits at most ten assisted resets per task apart from demonstration resets. SEAR studies retained skills across five physical tasks. Operators stage ten scenes per task for code-as-policy and five for agent-as-policy and confirm outcomes. Practice lasts up to 12 hours per task. Most tasks use a mean outcome with partial credit, while stacking uses tower height divided by ten \cite{r141,r142,r143}. These studies measure retry coverage, stability under a frozen policy, and reuse after practice. Keep the deployment interface and the practice or assistance budget alongside each result.

\FloatBarrier
\subsubsection{Scientific workflows and formal reasoning}\label{sec:science-eval}
Table~\ref{tab:sciencebench} links the acceptance rule to the intended claim. Reproduction requires a clean replay and enough of the original evidence to establish the result. Prediction requires new observations that the procedure could not already fit. Formal reasoning requires a kernel-accepted derivation of a statement that faithfully represents the intended claim. The PaperBenchX result in Table~\ref{tab:comparative-evidence} shows how average rubric credit can conceal few nearly complete reproductions. Choose the test that would expose the strongest alternative explanation for the reported success.

SciWorkBench applies expert-authored rubrics through a separate judging agent to the workflow and outputs of 98 analysis tasks. PaperBenchX starts in a clean environment, reruns the submission and grades the evidence recovered for specific findings across 93 tasks in 12 fields \cite{zhang2026sciworkbench,wu2026paperbenchx}. These protocols distinguish reviewing a delivered analysis from checking the claims its execution can regenerate.

Scientific software repair asks whether a patch implements the scientific rule as well as passing its engineering checks. SWE-bench Science pairs variants of repository tasks with and without explicit scientific guidance while retaining the executable engineering context \cite{xu2026swescience}. For a repair that depends on physical units or a numerical convention, run both conditions and inspect failures under a withheld scientific check. An improvement with accurate guidance points to missing domain information. A failed patch despite being given the correct convention calls for checking where and how it was applied.

\begin{table}[htbp]\centering
\caption{Scientific checks by claim: analysis, reproduction, prediction and proof.}\label{tab:sciencebench}
\begingroup\CtwoTableSetup
\begin{tabularx}{\linewidth}{@{}>{\raggedright\arraybackslash}p{.16\linewidth}GYYY@{}}
\toprule
\CtwoTableHead{Target} & \CtwoTableHead{Check} & \CtwoTableHead{Benchmarks} & \CtwoTableHead{Gap}\\\midrule
\textbf{Analysis} & Run $+$ assess physical fidelity or artifact quality & ChatCFD, SciWorkBench \cite{r146,zhang2026sciworkbench} & Executable workflow, wrong result\\[2pt]
\textbf{Repair} & Issue + scientific behavior & SWE-bench Science \cite{xu2026swescience} & Green tests, wrong rule\\[2pt]
\textbf{Reproduction} & Clean replay $+$ score recovered evidence & PaperBench, PaperBenchX, CORE-Bench \cite{r155,wu2026paperbenchx,r156} & Partial replay misses a key claim\\[2pt]
\textbf{Prediction} & Fit $\to$ test hidden outcomes & LLM-SRBench, Science Prediction Universe \cite{r154,tu2026spu} & Fit fails on new inputs\\[2pt]
\textbf{Proof} & Kernel check $+$ statement review & PutnamBench (Lean 4) \cite{tsoukalas2024putnambench,r163} & Valid proof of the wrong claim\\[2pt]
\bottomrule\end{tabularx}
\endgroup
\end{table}

\FloatBarrier

\subsection{Controlled comparisons}\label{sec:empirical}
Table~\ref{tab:comparative-evidence} locates gaps in the evidence within each study. It includes an intervention that changes a scene generator, a change in how rubric scores are summarized, and a change in the loads used to grade fixed designs. On CADAgentBench the 98-to-70 drop measures what the extra load cases reject. A comparison of native and generated flange edits would apply those load cases to both routes. The within-study comparisons that follow identify separately which solver components or routes changed.

\begin{table}[htbp]\centering\CtwoTableSetup
\caption{Where early signals and final acceptance diverge within a study.}\label{tab:comparative-evidence}
\begin{tabularx}{\linewidth}{@{}>{\raggedright\arraybackslash}p{.19\linewidth}GYYY@{}}\toprule
\CtwoTableHead{Contrast} & \CtwoTableHead{Setup} & \CtwoTableHead{Result} & \CtwoTableHead{Action}\\\midrule
\textbf{Control $\to$ behavior}\par VISTA \cite{r62} & Locate $\to$ exercise & \textbf{13/14} Web-track systems score lower on behavior & Test actual response\\
\textbf{Scene $\to$ export}\par ManimCode \cite{r115} & Swap scene generator & \CtwoShift{19}{107} of 117 exports & Check absent plans and scenes\\
\textbf{Mean / threshold}\par PaperBenchX \cite{wu2026paperbenchx} & One replay rubric & \textbf{59.08\%} mean. \textbf{13/93} exceed 90\% & Report both summaries\\
\textbf{Motion $+$ appearance}\par WorldDraft \cite{r6} & Draft / target color conflict & Source color persists (Table~\ref{tab:old12}) & Check both on same frames\\
\textbf{Visible $+$ held-out}\par CADAgentBench \cite{liu2026cadagentbench} & Same designs + hidden loads & \CtwoShift{98\%}{70\%} pass ($n=100$) & Hold out load cases\\\bottomrule
\end{tabularx}
\CtwoTableNote{ManimCode fixes plan and render budget. Ten of the 117 topics lack a valid plan. PaperBenchX uses GPT-6 Astra with Codex. CADAgentBench uses GPT-6.1 Sol with Codex.}
\end{table}
\FloatBarrier

\subsubsection{Training the model for code}
Singhal et al.~\cite{singhal2026agenticmidtraining} vary code-oriented midtraining tokens from one checkpoint and apply identical full supervised fine-tuning. In this sweep, SWE-bench Verified and Multilingual score highest at 500B tokens. SWE-bench Pro and Terminal-Bench 2.0 score highest at 300B (Table~\ref{tab:code-llama-evidence}). On the terminal suite, the 300B score exceeds the 500B score by 1.3 percentage points, and the authors report greater variation on that suite. To select a checkpoint for current terminal workloads, repeat the comparison on Terminal-Bench 4.1 (Table~\ref{tab:old6}), holding the harness, per-task budget, and grading rules fixed across checkpoints \cite{terminalbench41release}. That would test whether the 2.0 ordering carries over to the current suite.

\begin{table}[htbp]\centering\CtwoTableSetup
\caption{Pass@1 across code midtraining budgets. \cite{singhal2026agenticmidtraining}}\label{tab:code-llama-evidence}
\begin{tabularx}{\linewidth}{@{}>{\raggedright\arraybackslash}p{.31\linewidth}G*{5}{>{\raggedleft\arraybackslash}X}@{}}\toprule
 & \textbf{Baseline} & \multicolumn{4}{c}{\textbf{$\Delta$ Pass@1 (pp) $\uparrow$}}\\
\cmidrule(l){3-6}
\CtwoTableHead{Suite} & \CtwoTableHead{0B (\%)} & \CtwoTableHead{100B} & \CtwoTableHead{200B} & \CtwoTableHead{300B} & \CtwoTableHead{500B}\\\midrule
SWE-bench Verified & 60.7 & \CtwoDelta{+3.4}{7}{$+3.4$} & \cellcolor{BrandPurple!8}\CtwoDelta{+3.6}{7}{\underline{$+3.6$}} & \CtwoDelta{+2.8}{7}{$+2.8$} & \CtwoBest{\CtwoDelta{+3.8}{7}{$+3.8$}}\\
SWE-bench Multilingual & 55.8 & \CtwoDelta{+1.6}{7}{$+1.6$} & \CtwoDelta{+3.9}{7}{$+3.9$} & \cellcolor{BrandPurple!8}\CtwoDelta{+6.2}{7}{\underline{$+6.2$}} & \CtwoBest{\CtwoDelta{+7.0}{7}{$+7.0$}}\\
SWE-bench Pro & 32.0 & \CtwoDelta{+2.9}{7}{$+2.9$} & \cellcolor{BrandPurple!8}\CtwoDelta{+3.8}{7}{\underline{$+3.8$}} & \CtwoBest{\CtwoDelta{+4.3}{7}{$+4.3$}} & \CtwoDelta{+3.5}{7}{$+3.5$}\\
Terminal-Bench 2.0 & 22.6 & \CtwoDelta{-0.1}{7}{$-0.1$} & \CtwoDelta{-1.2}{7}{$-1.2$} & \CtwoBest{\CtwoDelta{+2.3}{7}{$+2.3$}} & \cellcolor{BrandPurple!8}\CtwoDelta{+1.0}{7}{\underline{$+1.0$}}\\\bottomrule
\end{tabularx}
\CtwoTableNote{Singhal et al., Table 3. Same base + full SFT. TB 2.0: Terminus-2, 8 runs per task. Bars: $\pm7$ pp vs. 0B. Dark / light: best / second.}
\end{table}

\subsubsection{Changing the harness and interaction budget}
In Fan et al.~\cite{fan2026harnessdesign}, a richer action interface helps the 30B Nemotron and the Mistral model, whereas Bash performs better and costs less for 550B Nemotron (Table~\ref{tab:aci-evidence}). The paired issue set, planning condition and context management stay fixed. The package being tested includes the structured file, search and web tools alongside differences in prompts, file tracking and diagnostics. Bash retains planning and context recall. The reversal matters when choosing a harness: select it jointly with the model and run the same acceptance checks on each pair before decomposing the tools into individual features.

\begin{table}[htbp]\centering\CtwoTableSetup
\caption{Bash $\to$ full tools on 500 paired SWE-bench Verified issues. \cite{fan2026harnessdesign}}\label{tab:aci-evidence}
\begin{tabularx}{\linewidth}{@{}>{\raggedright\arraybackslash}p{.31\linewidth}G>{\centering\arraybackslash}XcG>{\centering\arraybackslash}Xc@{}}\toprule
 & \multicolumn{2}{c}{\textbf{Resolved $\uparrow$}} & \multicolumn{2}{c}{\textbf{USD/task $\downarrow$}}\\
\cmidrule(lr){2-3}\cmidrule(l){4-5}
\CtwoTableHead{Model} & \CtwoTableHead{Rate (\%)} & \CtwoTableHead{$\Delta$ (pp)} & \CtwoTableHead{Cost} & \CtwoTableHead{$\Delta$}\\\midrule
Nemotron-3 30B & $10.20\to25.20$ & \CtwoSpot{\CtwoDelta{+15.00}{25}{$+15.00^{*}$}} & $0.03\to0.09$ & \CtwoDelta{+0.06}{1.5}{$+0.06$}\\
Nemotron-3 120B & $42.40\to44.00$ & \CtwoDelta{+1.60}{25}{$+1.60$} & $0.35\to0.34$ & \CtwoDelta{-0.01}{1.5}{$-0.01$}\\
Nemotron-3 550B & $69.40\to65.80$ & \CtwoSpot{\CtwoDelta{-3.60}{25}{$-3.60^{*}$}} & $1.11\to2.33$ & \CtwoDelta{+1.22}{1.5}{$+1.22$}\\\addlinespace[3pt]
Mistral-Medium-3.5-128B & $45.40\to68.60$ & \CtwoSpot{\CtwoDelta{+23.20}{25}{$+23.20^{*}$}} & $1.72\to3.14$ & \CtwoDelta{+1.42}{1.5}{$+1.42$}\\\bottomrule
\end{tabularx}
\CtwoTableNote{Same planning and T4 (128K). $\Delta =$ full $-$ Bash. Scales: $\pm25$ pp and $\pm1.50$ USD. $^{*}$ adjusted $q<.05$. Costs use August 2026 rates.}
\end{table}
\FloatBarrier

A harness also controls how much of an observation the model reads. Pan et al.~\cite{pan2026harnesstax} truncate each tool result at 2,000 tokens on 30 Terminal-Bench 2.0 tasks with three runs per condition. Mean model-token spend falls by 25.8\% for GPT-5.6 Luna and 14.3\% for Sol. The study tests similarity within a predeclared $\pm10$ percentage-point margin. Luna's 90\% interval, $[-6.7,4.4]$, stays inside it. Sol's interval, $[-13.3,1.1]$, leaves a larger loss plausible. Cap long logs only when the application tolerates that loss and an on-demand read can recover the diagnostic lines the cap removed.

Changing whether the agent chooses a tool addresses a different bottleneck. In Fan et al.'s GUI--MCP study, a bonus for using a tool raised spreadsheet tool adoption from 0.03 to 0.33 on a 24-task training subset. Accuracy on seven held-out spreadsheet tool tasks stayed at the starting level \cite{fan2026screenshots}. In the inspected failures, the API could return success even when an operation had no effect on the document. Before rewarding more calls, verify the intended state change. If acceptance depends on the resulting document, a verified write gives a more useful signal than a server acknowledgment.

On ShellOrScreen, Zhao et al.\ changed channel instructions for seven models on the same 61 live-desktop tasks, with both tool sets available in every run. A tool-first policy raised average success from 37.5\% to 39.1\%, and the screen-oriented policy reached 34.0\%. In a separate prompt comparison, supplying the relevant situation facts with a reminder raised the mean to 67.9\% \cite{zhao2026shellorscreen}. The supplied facts are privileged diagnostic information. The gap identifies a reason to test observation and state discovery before attributing failures to the choice of channel.

\subsubsection{Changing where the solver learns from evidence}
At a fixed student, teacher, collection harness and supervised recipe, SWE-Stream approximately matches training exposure by tokens and changes the source of trajectories \cite{liu2026swestream}. Resolution peaks at the third of four points ordered by repository count, and the winning source has the fewest trajectories (Table~\ref{tab:r2e-sft}). Maximizing unique repositories or trajectory count would select a different source. Token matching supports a comparison of the assembled sources. To learn whether the gain comes from the variety of repositories or the kinds of behavior that appear in long traces, match repository composition and stratify by trace length in a separate ablation.

\begin{table}[htbp]\centering\CtwoTableSetup
\caption{Trajectory-source comparison at matched training budgets. \cite{liu2026swestream}}\label{tab:r2e-sft}
\begin{tabularx}{\linewidth}{@{}>{\raggedright\arraybackslash}p{.20\linewidth}G*{3}{>{\raggedleft\arraybackslash}X}r>{\raggedleft\arraybackslash}X@{}}\toprule
\CtwoTableHead{Source} & \CtwoTableHead{Repos} & \CtwoTableHead{Traces} & \CtwoTableHead{Tokens ($2^{20}$)} & \CtwoTableHead{Resolved (\%) $\uparrow$} & \CtwoTableHead{$\Delta$ (pp)}\\\midrule
R2E-Gym & 10 & 4,963 & 160.72 & 43.0 & \CtwoDelta{0.0}{2.6}{$0.0$}\\
SWE-smith & 123 & 5,923 & 160.76 & 42.8 & \CtwoDelta{-0.2}{2.6}{$-0.2$}\\
SWE-Stream & 1,245 & 3,616 & 160.76 & \CtwoBest{45.6} & \CtwoDelta{+2.6}{2.6}{$+2.6$}\\
Scale-SWE & 3,753 & 4,224 & 160.76 & \CtwoSecond{43.6} & \CtwoDelta{+0.6}{2.6}{$+0.6$}\\\bottomrule
\end{tabularx}
\CtwoTableNote{SWE-bench Verified mean of 3 runs (1 attempt/issue/run). Bars show $\Delta$ vs. R2E-Gym ($\pm2.6$ pp). Dark / light cells mark the top two rates.}
\end{table}
\FloatBarrier

\phead{Candidate selection} R2E-Gym exposes two separate limits using the same 26 candidates. At least one candidate passes in 64.4\% of cases. The hybrid verifier selects a passing patch in 51.0\% of cases, leaving a 13.4-point selection gap \cite{r46}. With the same pool, an execution-free trajectory verifier reaches 42.8\% and a patch-only verifier reaches 37.6\%. A better selector can close part of the gap on solvable pools. Tasks with no passing candidate require new search, better observations or a different generator. A larger pool by itself changes candidate supply, so compare selectors on identical pools.

\phead{Execution feedback} ManimCode varies training and a test-time retrieval-and-revision loop in a common animation pipeline \cite{r115}. Table~\ref{tab:manim-evidence} pairs each intervention with the condition held fixed. Adding the loop to the base model raises ManimBench render success by 51 points. Under the same loop, adding reinforcement learning to the supervised checkpoint raises render success by five points and leaves mean visual quality among renders nearly unchanged. The larger delivery gains and the small conditional-quality changes address different failure stages. The delivery gain matters when users need a playable lesson. Choosing feedback for teaching quality requires grading the same scenes for explanatory and timing defects after the render succeeds.

\begin{table}[htbp]\centering\CtwoTableSetup
\caption{Paired changes in the ManimCode pipeline (Qwen3.5-4B). \cite{r115}}\label{tab:manim-evidence}
\begin{tabularx}{\linewidth}{@{}YYGccGcc@{}}\toprule
 & & \multicolumn{2}{c}{\textbf{ManimData-test (500)}} & \multicolumn{2}{c}{\textbf{ManimBench (100)}}\\
\cmidrule(lr){3-4}\cmidrule(l){5-6}
\CtwoTableHead{Fixed} & \CtwoTableHead{Change} & \CtwoTableHead{Render $\uparrow$} & \CtwoTableHead{VQ $\uparrow$} & \CtwoTableHead{Render $\uparrow$} & \CtwoTableHead{VQ $\uparrow$}\\\midrule
Base checkpoint & $+$ feedback loop & \CtwoRate{7.0}{52.6} & \CtwoShift{2.34}{2.48} & \CtwoRate{31}{82} & \CtwoShift{3.01}{3.00}\\
SFT checkpoint & $+$ feedback loop & \CtwoRate{64.4}{88.6} & \CtwoShift{2.82}{2.89} & \CtwoRate{81}{92} & \CtwoShift{3.29}{3.45}\\
Feedback loop & $+$ SFT & \CtwoRate{52.6}{88.6} & \CtwoShift{2.48}{2.89} & \CtwoRate{82}{92} & \CtwoShift{3.00}{3.45}\\
Feedback loop & SFT $\to$ SFT+RL & \CtwoRate{88.6}{96.6} & \CtwoShift{2.89}{2.94} & \CtwoRate{92}{97} & \CtwoShift{3.45}{3.44}\\\bottomrule
\end{tabularx}
\CtwoTableNote{Loop = retrieval + refinement. Render tracks span 0--100\% of tasks. $\circ$ before, $\bullet$ after. VQ (1--5) uses successful renders.}
\end{table}
\FloatBarrier

\subsubsection{Changing the solving route}
The VAO-Bench main comparison starts from a source image and an edit instruction. Code routes reconstruct the source instead of receiving the original editable artifact \cite{r168}. Table~\ref{tab:vao-evidence} shows a trade-off across complete configurations. GPT-Image-2 uses less time and achieves the highest visual score in the table. Both Sol configurations satisfy more implied requirements. Even the same-backbone comparison changes several things together: the native configuration uses xhigh reasoning, while Codex uses medium reasoning with a local render and revision loop. The measured gap belongs to those configurations.

VAO-Bench isolates a different question on 316 matched tasks. The authors derive more explicit instructions from reference artifacts and supply them to GPT-Image-2. The derived-requirement score rises from 0.551 to 0.868, with the visual score at 4.45 in both settings \cite{r168}. A reader choosing a route should separate the cost of inferring which elements move together from that of making the edits. When the relationship is already known, specifying it may let direct editing satisfy it. When the user also needs the relationship to survive future changes, evaluate the editable artifact on a second request.

COMICA compares two ways to preserve relations in repeated 2D drawing edits. On 1,190 refinement rounds with hints, generating coordinates from relationship descriptions violated constraints in 8.2\% of rounds. A system that maintained and solved explicit constraints violated them in 5.6\% \cite{wu2026comica}. In a separate 2D user study in the same paper, mean active editing time fell from 520 to 425 seconds per task under the text-and-sketch condition. Time waiting for the agent was logged separately. This gives the evaluator two distinct costs to measure. In the flange workflow, test the existing native feature constraints as well: when they already hold the mating geometry fixed across edits, the deciding cost may be how long each route takes to specify and validate the change.

\begin{table}[htbp]\centering\CtwoTableSetup
\caption{Visual editing trade-offs on 1,573 paired VAO-Bench tasks. \cite{r168}}\label{tab:vao-evidence}
\begin{tabularx}{\linewidth}{@{}>{\raggedright\arraybackslash}p{.29\linewidth}G*{3}{>{\raggedleft\arraybackslash}X}G>{\raggedleft\arraybackslash}X@{}}\toprule
 & \textbf{Direct image} & \multicolumn{2}{c}{\textbf{Code (GPT-5.6-Sol)}} & \textbf{Same backbone}\\
\cmidrule(lr){3-4}
\CtwoTableHead{Metric} & \CtwoTableHead{GPT-Image-2} & \CtwoTableHead{Native} & \CtwoTableHead{With Codex} & \CtwoTableHead{$\Delta$}\\\midrule
Requested $\uparrow$ & .730 & \CtwoSecond{.806} & \CtwoBest{.825} & +.019\\
Implied $\uparrow$ & .527 & \CtwoSecond{.664} & \CtwoBest{.698} & +.034\\
Retained $\uparrow$ & .916 & \CtwoSecond{.925} & \CtwoBest{.957} & +.032\\\addlinespace[3pt]
Visual score $\uparrow$ & \CtwoBest{4.47} & 4.06 & \CtwoSecond{4.43} & +.37\\
Domain score $\uparrow$ & 3.79 & \CtwoSecond{4.10} & \CtwoBest{4.28} & +.18\\\addlinespace[3pt]
Time (s) $\downarrow$ & \CtwoBest{154.2} & \CtwoSecond{300.0} & 810.0 & +510.0\\
On budget (\%) $\uparrow$ & \CtwoBest{100.0} & \CtwoSecond{97.2} & 96.9 & $-0.3$ pp\\\bottomrule
\end{tabularx}
\CtwoTableNote{$\Delta =$ Codex $-$ native. Bold / underline = best / second displayed value. Requirement rates micro-average applicable predicates. Visual and domain scores average tasks. Unjudgeable outputs score 0. Judgeable timeouts retain scores and recorded runtimes.}
\end{table}
\FloatBarrier

\FloatBarrier

\begin{surveybox}{Attribute a Reported Gain}
\textbf{Model.} Compare models on paired tasks with the same executor, observations, stopping rule and budget.
\par\smallskip
\textbf{Selection.} Give both selectors the same candidate pool, then grade their choices with the same final tests.
\par\smallskip
\textbf{Feedback.} Vary the feedback available during solving and keep the final acceptance rule fixed. When the model, harness or budget also changes, report which components differ and interpret the gain at the system level.
\end{surveybox}

\subsection{Robustness, transfer and remaining gaps}\label{sec:evaluation-gaps}

\subsubsection{Acceptance under hidden checks}
An additional check is informative if it exercises an original acceptance requirement. CADAgentBench holds out load cases for the same submitted designs. A software grader can instead reject a correct alternative by demanding an implementation detail the issue never specified. For example, a SWE-bench Verified test imported a particular helper even though other implementations could satisfy the stated behavior \cite{r60}. Try a valid alternative and an intentionally incomplete solution to check both false rejections and false credit. Keep a fresh set of held-out inputs for any solution revised in response to the first set.

In a deliberately difficult subset of SWE-bench Verified, OpenAI found material test or problem-description defects in 59.4\% of the 138 audited tasks, drawn from 500 because o3 did not consistently solve them. The later audit of 731 public SWE-bench Pro tasks identified 200 and 249 broken tasks through two adjudication paths \cite{r60,r61}. SWE-Bench Pro V2 revised the public split with blind reimplementation of new instructions and clean-container grading \cite{dan2026sweprov2}.

Prior exposure requires a different check. The Verified audit elicited task details or original patches on some problems, providing evidence of exposure without measuring its prevalence across the benchmark \cite{r60}. Record the benchmark version and what resources the solver can access. Use newly authored tasks with known provenance to reduce exposure, and independently test that the grader still accepts valid alternatives.

\subsubsection{Delivery and quality on the same tasks}
The denominator determines how to read ManimCode's two improvements. Table~\ref{tab:manim-evidence} compares rendering over all tasks and visual quality over successful renders. On longer Code2Video lessons, 107 of 117 topics produce a video after the scene generator is replaced. The other ten topics have no valid plan under either configuration \cite{r115}. The renderer can also omit a failed scene and still assemble an export. Count exports across the full set, check coverage of planned scenes over the exports, and compare quality on shared deliveries. The missing plan calls for a planning intervention, while a missing scene calls for a scene-level check.

\phead{Reliability across independent runs} Restarting the same task from a clean state measures a different risk from accumulating edits. Rabanser et al.\ repeated tasks across GAIA and a vetted airline subset of $\tau$-bench and tested semantically equivalent prompt variants \cite{rabanser2026reliability}. For a search that can be retried, measure whether an accepted result is found before the allowed budget. For a daily state-changing operation, measure how often all repetitions succeed and inspect the resulting state on failures. A single successful trial supports neither claim.

\subsubsection{Persistence within an episode and transfer to new tasks}
Measure whether changes survive within one project separately from whether a learned procedure works on a new one. EvoWeb carries the submitted app into the next request, so an early defect can break a later feature \cite{r65}. On a new project, the stored procedure may need adaptation. In SEAR's robosuite-to-LIBERO comparison, Claude Opus~5's frozen policy averages 26.9\% success across three lineages. Allowing the agent to rewrite the policy after seeing the target instruction raises the mean to 41.7\% \cite{r143}. Both start with practiced experience, so the difference measures the value of target-specific rewriting in that setup. To isolate the library's contribution, compare access to it against no access while allowing the same adaptation on the same target tasks.

Comparison therefore depends on the job. Use the program route where executing structured operations improves acceptance on the intended constraints, where replay exposes failures worth recovering, or where later requests benefit from preserved dependencies. Test direct generation or a fixed tool when the desired outcome is already available through that route and the main acceptance checks do not use the extra structure. Chapter~\ref{sec:apps} applies these criteria across domains and examines how the operative condition changes with the deliverable.

\FloatBarrier
\section{Applications Across Domains}\label{sec:apps}
Nearly every application in this chapter already has tools for producing its outputs. What changes with a coding agent is who can compose those tools into a procedure. A scientist can ask for a sampling workflow that can be rerun on revised inputs. A designer can ask for a part whose hole pattern follows a named dimension. A web operator can ask for a recurring export that checks each batch. In each case the program gives the request a form the existing runtime can execute, inspect and revise. The value of that interface depends on what the program can control, what users can verify, and what a later run will change.

\subsection{Software engineering and coding agents}\label{sec:swe}
\subsubsection{Turning domain tools into workflows}

Software engineering supplies the machinery that connects a request to a domain executor. Consider the optical assembly in Section~\ref{sec:science}. A design names the components and their intended layout. The generated Python routine turns that layout into calls to the laboratory platform. The platform supplies object detection and motion control, and the optical response provides evidence for alignment \cite{r148}. In CAD and publishing workflows, an agent likewise reads inputs, calls an existing API, handles return values and exposes intermediate state so a user can identify the stage that failed. The lab procedure becomes executable because a coding agent can connect those pieces within the available runtime.

The interface pays off when the work needs to survive another run. A routine can expose a new input as a parameter, save the outputs of each stage, and provide checks another person can run. The first successful execution establishes that the pieces can work together on that input. Versioning, dependency setup and regression checks determine whether the routine can be handed over or adapted. Table~\ref{tab:old2} illustrates the effect of scale with the same quoted-delimiter repair. As the change reaches more callers and release branches, it needs broader regression tests and review. Figure~\ref{fig:old3} summarizes the corresponding task settings.

\begin{table}[htbp]\centering
\caption{One parser repair as the affected callers and release branches expand. Each case preserves the quoted-delimiter requirement and existing behavior.}\label{tab:old2}
\begingroup\CtwoTableSetup
\begin{tabularx}{\linewidth}{@{}>{\raggedright\arraybackslash\hsize=1.15\hsize\linewidth=\hsize}XG>{\raggedright\arraybackslash\hsize=0.88\hsize\linewidth=\hsize}X>{\raggedright\arraybackslash\hsize=1.15\hsize\linewidth=\hsize}XG>{\raggedright\arraybackslash\hsize=0.72\hsize\linewidth=\hsize}X>{\raggedright\arraybackslash\hsize=1.10\hsize\linewidth=\hsize}X@{}}
\toprule
\CtwoTableHead{Stage} & \CtwoTableHead{Baseline} & \CtwoTableHead{Code} & \CtwoTableHead{Use} & \CtwoTableHead{Check} \\
\midrule
\CtwoStage{1}{One caller} & IDE edit & Reproduce $\to$ patch & \CtwoRoute{Direct} & Quoted input + regression \\[3pt]
\CtwoStage{2}{More callers} & Manual trace & Scan $\to$ tests & \CtwoRoute{Hybrid} & Pass per API + review \\[3pt]
\CtwoStage{3}{Release branches} & Manual port & Port $\to$ rerun & \CtwoRoute{Hybrid} & Branch diffs + conflicts \\
\bottomrule
\end{tabularx}
\endgroup

\end{table}

\subsubsection{From a passing patch to a maintained project}

A locally specified function and a change to a repository draw on different information. HumanEval and MBPP execute short implementations against tests; EvalPlus can overturn an initial pass by running additional inputs, and LiveCodeBench extends evaluation to more recently collected problems \cite{r24,r25,r36,r37}. AlphaCode uses a large proposal pool and selection for competition problems \cite{r35}. In a repository, a plausible completion can still call an obsolete API or miss an invariant defined in another file. RepoCoder interleaves retrieval with generation, RepoBench measures retrieval and completion separately, and CrossCodeEval examines cases that depend on cross-file context \cite{r26,r27,r28}. When a patch fails, finding the right definition and using it correctly are two different repairs.

In an existing project, callers reveal the current interface, logs help reproduce failures, and tests can exercise proposed changes. SWE-agent shows how an agent can follow these signals while editing an existing repository \cite{r1}. In a bounded repair, the practical output is a patch with a reproduction of the original failure and tests that cover both the repair and affected behavior \cite{r29}. The same pattern can update a sensor adapter or a rendering script when the expected behavior and the surrounding interface are available.

AutoCodeRover narrows the search with classes, methods and optional test-based localization. Agentless stages localization, patch generation and validation, and MASAI delegates repair objectives to specialized modules \cite{r30,r31,r44}. These are alternatives to leaving the entire sequence of tool calls to the interactive agent. For a misparsed quoted field, compare whether the routes find the affected call sites and catch regressions before the patch reaches a reviewer. A narrowly scoped test makes fixed stages inexpensive; an unexpected failure in a different subsystem gives an interactive agent a reason to reopen the diagnosis.

Building a project adds installation and integration to the deliverable. A generated plotting function may work on its own while the report still depends on files or software that a user cannot reproduce. NL2Repo-Bench and E2E-SWE examine library or repository construction \cite{r32,r33}. Their results in Table~\ref{tab:old5} distinguish partial functional success from a complete project that passes its acceptance rule. Continued maintenance tests what happens when the next change starts from the repository left by the previous one. A workaround for a single request can make the next feature expensive even if both patches pass the available tests. Release-level changes in SWE-EVO illustrate this wider unit of work \cite{r34}.

ChatDev assigns design, implementation and testing to separate roles, while MetaGPT specifies the artifacts passed between roles through standard operating procedures \cite{r38,r39}. Those handoffs matter when a downstream component has to implement an upstream interface. SWE-Bench-CL orders issues chronologically to study whether solving earlier issues helps on later ones, while SWE Atlas separates codebase understanding, test writing and refactoring \cite{r42,r41}. A team that wants to delegate maintenance should evaluate those activities on the retained project state and include the time needed to review the result. In a randomized study of 246 tasks by 16 experienced developers in familiar repositories, permitting early-2025 AI tools increased completion time by 19\%. The study gives a human baseline for that tooling and task mix, where verification and revision count as part of the job \cite{becker2025developer}.

\subsubsection{Where human judgment enters}

An agent can traverse a large dependency graph, repeat tests, and apply a checked change across many files. A maintainer is better placed to decide whether a new request supersedes an existing behavior or whether a new dependency is acceptable. Agent-generated tests can accelerate review. For example, CoverUp uses coverage feedback to find unexercised Python code \cite{r40}. A reviewer still has to ask what the assertions establish. If a patch relaxes its own test, a green run may simply reflect the changed acceptance condition. Keeping the governing specification and some regression checks independent of the patch makes the handoff more informative.

For a persistent project, the handoff therefore includes the changed files, the reason for the change, execution instructions and the evidence for acceptance. Where a deployment affects external state, a maintainer can approve the operation after examining that record. At each scope in Table~\ref{tab:old2}, give the maintainer the original failure, the test evidence, and a diff they can inspect.

Chapter~4 compares software-engineering benchmarks at three scales: function tests, repository regression checks, and end-to-end workflow tests (Section~\ref{sec:swe-eval}).

\FloatBarrier

\subsection{Web applications and software operation}\label{sec:web}
A user can export this month's approved expenses through the application, or ask an agent to turn the same procedure into a recurring job. The application already defines what counts as approved, who can see a claim, and which fields can be exported. Application construction defines those rules and their storage. Application operation invokes them on existing records. The distinction determines where a generated program adds control and where it depends on the host application.

\subsubsection{Constructing behavior from a design}

A screenshot can specify where to place the submission button. Design2Code tests whether generated markup and styling can reproduce a target page, while Interaction2Code includes evidence of how the page should respond to an action \cite{r63,r64}. A working application also needs to validate the claim, write the record, and show an error if the write fails. Code makes these relationships explicit in event handlers, data dependencies and tests. VISTA separates locating a control from checking its behavior and finds the behavior score lower on 13 of 14 evaluated Web systems \cite{r62}. For development across requests, EvoWeb extends the check to the application left by previous edits \cite{r65}. If a team adds an approval dashboard after building submission, a new dashboard can render correctly while counting claims that never passed the approval flow. A browser test can exercise the controls, and a check on stored records can verify the data behind the dashboard.

\subsubsection{Choosing between direct GUI action and a program}

\begin{figure}[htbp]\centering
\includegraphics[width=\linewidth,height=0.76\textheight,keepaspectratio]{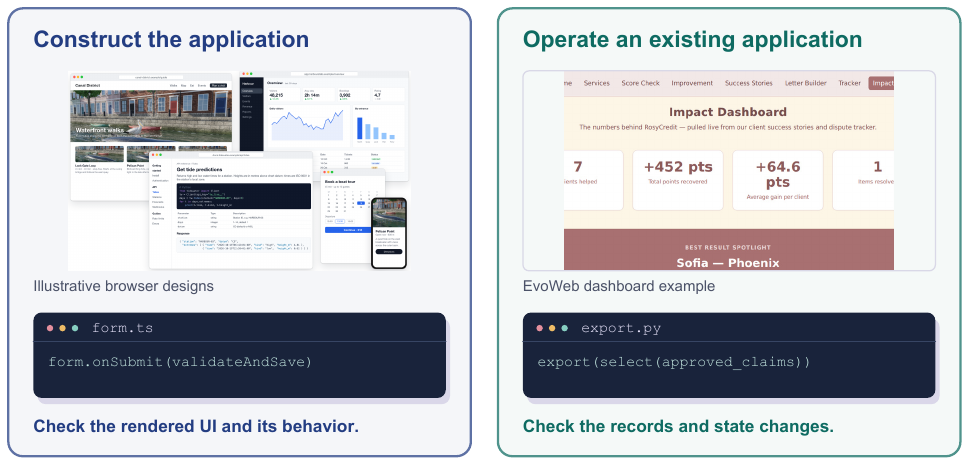}
\caption{Research landscape of web applications and software operation. Representative work is organized by application construction and program-mediated operation.}\label{fig:old5}
\end{figure}

For a one-time export, the GUI already exposes the necessary filters and confirmation. An operator or GUI agent can use the visible controls and inspect an unfamiliar screen on the way. When the export repeats across business units and months, a script can take the month and unit as parameters, apply the approval filter on each page, and record the file and row count it produced. The next operator can rerun the procedure with new inputs, inspect the rule, or modify it. AppWorld checks how composed API calls change application state \cite{r5}. Webwright uses browser scripts when the interaction is available through a page \cite{r66}. Table~\ref{tab:old7} follows the same export as its frequency and effect on application state grow. Figure~\ref{fig:old5} places operation alongside the construction of an application.

A script inherits the permissions and failure modes of the application. An expiry prompt or a changed field can interrupt an export. A partial batch may already have written records or produced files when the agent retries. Reading the application state and recording which units succeeded gives the next run a recovery point. When tools expose stable identifiers, the script can check for earlier writes. A GUI step remains useful when the application asks a person to resolve an ambiguous record or authorize a consequential action.

Benchmarks expose different parts of that contract. Mind2Web provides demonstrated actions, WebArena runs tasks on live test sites, and OSWorld checks outcomes across desktop applications and files \cite{r67,r68,r69}. ShellOrScreen adds a computer in active use, where an unsaved draft or another running activity can change how the request should be carried out \cite{zhao2026shellorscreen}. For a recurring export, first identify the app state the user means, then open the delivered file and verify its record identifiers and scope. A correct click or API acknowledgment is evidence about the operation, while the file supplies evidence about its effect.

\begin{table}[htbp]\centering
\caption{One approved-claims export as its frequency, side effects, and write acknowledgments change. Every case uses the same selection rule and file check.}\label{tab:old7}
\begingroup\CtwoTableSetup
\begin{tabularx}{\linewidth}{@{}>{\raggedright\arraybackslash\hsize=1.12\hsize\linewidth=\hsize}XG>{\raggedright\arraybackslash\hsize=0.83\hsize\linewidth=\hsize}X>{\raggedright\arraybackslash\hsize=1.01\hsize\linewidth=\hsize}XG>{\raggedright\arraybackslash\hsize=1.02\hsize\linewidth=\hsize}X>{\raggedright\arraybackslash\hsize=1.02\hsize\linewidth=\hsize}X@{}}
\toprule
\CtwoTableHead{Stage} & \CtwoTableHead{Baseline} & \CtwoTableHead{Code} & \CtwoTableHead{Use} & \CtwoTableHead{Check} \\
\midrule
\CtwoStage{1}{One export} & GUI export & Select $\to$ retrieve & \CtwoRoute{Direct} & Period + record IDs \\[3pt]
\CtwoStage{2}{Recurring export} & Native schedule & Export $\to$ reconcile & \CtwoRoute{Direct}\newline if schedule matches & Period IDs + total \\[3pt]
\CtwoStage{3}{$+$ Write} & Bulk edit & Preview $\to$ write $\to$ read back & \CtwoRoute{Code}\newline verified commit & Scope + receipt \\[3pt]
\CtwoStage{4}{No receipt} & Inspect records & Stop $\to$ report & \CtwoRoute{Review} & Committed records \\
\bottomrule
\end{tabularx}
\endgroup

\end{table}

The practical choice follows the lifetime of the task. A one-time decision benefits from the GUI's visible context. Repeated execution benefits from a program with explicit inputs and checks, and a mixed workflow can reserve the ambiguous step for a person. Section~\ref{sec:web-eval} compares benchmarks for the constructed application and for operations on existing software.

\FloatBarrier

\subsection{Documents, design, and data expression}\label{sec:docs}
Three requests for a scientific figure require different deliverables. Reconstructing a reference gives the author an editable drawing. Expressing a new dataset gives them a transformation and a visual encoding that can be rerun. Revising an accepted figure changes a specified part while retaining the claims it already conveys. Table~\ref{tab:old9} follows a corrected report total as it propagates from the chart to a caption and a colleague's editable file.

\subsubsection{Reconstructing editable structure}

DeTikZify and StarVector reconstruct visual targets as TikZ or SVG. GVR-Coder instead starts from a textual description and uses rendered feedback to refine a structured SVG diagram \cite{r70,r71,r72}. A screenshot match establishes that the elements occupy the right locations. For a downstream edit, the figure also needs addressable entities. A diagram in which the label, arrow and box are separate objects lets the author change a label and preserve its connection. A collection of ungrouped paths can match the target equally well while forcing the next editor to recover those objects manually. Render comparison therefore works best alongside a targeted edit that exercises the recovered structure.

\subsubsection{Expressing data and content}

A data-to-chart program records which source records were joined, how the measure was aggregated, and which field controls the mark or scale. MatPlotAgent generates and debugs plotting code, then critiques the rendered chart. CoDA starts earlier, by inspecting file metadata and planning how to combine data across files \cite{r73,chen2026coda}. Data Formulator makes derived values visible before they are bound to visual encodings. Data Formulator 2 lets analysts return to an earlier transformation and branch into a new design \cite{r74,wang2025dataformulator2}. For an exploratory chart, check which data branch a draft inherited before attributing discrepancies to the renderer. A chart that looks plausible can still group by the wrong field. The executable transformation provides a place to check that choice, and the render shows whether it was encoded legibly. IChart2Code adds interaction, where clicking a legend or selecting a range changes the view. In that setting the output also includes behavior that can be exercised on the delivered page \cite{r75}.

Document generation likewise benefits from explicit links between content and placement. AutoPresent generates executable presentation code, and PosterAgent assembles paper assets into rendered layouts \cite{r77,r79}. A program can update a repeated data field across many slides. The author decides which results belong in the narrative and which figure makes the comparison clear. Those choices determine what the program should express.

\subsubsection{Revising an accepted artifact}

A client may ask for a bigger figure, with the same labels and data, after approving a slide. An object- or template-level edit can target the figure and recalculate the layout. PPTAgent uses reference decks to guide executable editing, and ReDeck uses rendered feedback to refine an existing presentation \cite{r76,r78}. Increasing a diagram's size may push its caption off the slide or change its alignment with a neighboring panel. The check therefore spans both the requested change and the relationships that depended on the original layout. Repeated edits need the accepted version and a record of the constraints still in force.

Three benchmark designs make the next use concrete. ChartMimic checks whether a reconstructed chart can express new data, SpreadsheetBench checks the same manipulation on alternative workbooks, and DECKBench tests a deck across successive requests \cite{r80,r82,r81}. For a project built from shared values, those cases expose a frozen input, a spreadsheet rule that only works on its sample, and a slide edit that breaks a previously accepted design. A rendering of the first delivery cannot distinguish those failure modes.

\begin{table}[htbp]\centering
\caption{One corrected total in an editable report as it gains downstream uses and a native-editor handoff requirement.}\label{tab:old9}
\begingroup\CtwoTableSetup
\begin{tabularx}{\linewidth}{@{}>{\raggedright\arraybackslash\hsize=1.15\hsize\linewidth=\hsize}XG>{\raggedright\arraybackslash\hsize=0.88\hsize\linewidth=\hsize}X>{\raggedright\arraybackslash\hsize=1.15\hsize\linewidth=\hsize}XG>{\raggedright\arraybackslash\hsize=0.72\hsize\linewidth=\hsize}X>{\raggedright\arraybackslash\hsize=1.10\hsize\linewidth=\hsize}X@{}}
\toprule
\CtwoTableHead{Stage} & \CtwoTableHead{Baseline} & \CtwoTableHead{Code} & \CtwoTableHead{Use} & \CtwoTableHead{Check} \\
\midrule
\CtwoStage{1}{Linked chart} & Spreadsheet & Data binding & \CtwoRoute{Direct} & Updated mark \\[3pt]
\CtwoStage{2}{Unlinked caption} & Native bindings if available & One total $\to$ all outputs & \CtwoRoute{Hybrid} & Reopen $+$ refresh \\[3pt]
\CtwoStage{3}{Native handoff} & Native edits & Build $\to$ editable files & \CtwoRoute{Hybrid} & Trial native edit \\
\bottomrule
\end{tabularx}
\endgroup

\end{table}

The useful handoff depends on the job. A reconstruction needs editable elements and a render, data-driven authoring needs the transformation and input data, and a revision needs the changed artifact and evidence for preservation. Section~\ref{sec:docs-eval} relates these deliverables to the corresponding benchmark checks.

\FloatBarrier

\subsection{Audio and video}\label{sec:media}
Code gives a media project a place to record decisions that need to survive a revision. Consider a narrated animation whose explanation takes two seconds longer after an edit. Linking the formula, captions and narration to the same timeline lets the program update their timing together. A reviewer can then focus on whether the revised sequence is understandable and synchronized in the export.

\subsubsection{Where programs add control}
In synthesis, a program fixes the events or operations the creator wants to control. In editing, it records how existing material should change. In hybrid generation, it passes a specified structure to a learned generator. One production can use all three: animate a chart from source data, place its narration on a shared timeline, and render a scene from an authored camera path. Table~\ref{tab:old11} follows one change to the narration as it affects more cues and language versions.

\subsubsection{Programmatic synthesis}
\phead{Symbolic structure and sound} A part written in MIDI, ABC, or MusicXML can be transposed or re-timed by editing its musical events. ChatMusician and NotaGen use ABC for composition, while MuPT and Text2midi expose choices about voice alignment and onset timing \cite{r87,r93,r104,r105}. The same score can be rendered with different instruments. Symbolic checks can catch an inconsistent measure, and listening reveals how the resulting phrasing and balance work. In sound design, CTAG exposes parameters of a fixed modular synthesizer, while audio dataflow programming can change the connections between operators \cite{r88,r94}. A fixed set of controls supports targeted adjustments. Changing the graph also changes how later effects interact, so the author must hear the result of the new routing.

Music Transformer and MuseCoco illustrate two ways to specify symbolic music: modeling long-range relations between events, or translating a description into attributes and conditioning composition on those attributes \cite{r85,r86}. ABC-Eval checks how a program-like score follows symbolic requirements, while SuperCollider and Faust expose the operators and routing that realize sound \cite{r106,r107,r108}. Changing an onset or chord can be assessed on the score. Changing an envelope or signal path needs an audio check after the sound is rendered.

\phead{Programmatic animation} In Code2Video, a storyboard supplies the sequence and Manim code supplies the editable scenes \cite{r92}. This is useful when a formula or data series can change after the first draft. The author can replace the shared value and rerender the affected scene. Layout may still break even when the changed value is correct. ManimCode illustrates this with a revision that moves a list away from a progress bar but pushes it beyond the viewport \cite{r115}. A draft-render review can locate that defect, then a local source edit can repair it. VibeVideoAgent applies the same pattern to audiovisual drafts and feeds compact findings back to the coder \cite{zheng2026vibevideoagent}. The value of feedback here is that it points to where a revision belongs in the project.

Educational work shows why the distinction matters. TheoremExplainAgent and PhysicsSolutionAgent ask a generated animation to communicate a theorem or worked solution \cite{r91,r109}. ALGOGEN records algorithm states before applying a rendering style, while OmniManim plans visual layout and uses rendered feedback to revise the scene \cite{r95,r110}. Animation2Code inverts this problem by reconstructing an executable animation from a video \cite{r111}. Check the sequence of algorithmic states before examining overlap, visibility or pacing. A visually clean transition can still depict the wrong state.

\subsubsection{Programmatic composition and editing}
\phead{Audio effects and mixing} Mixing transforms existing recordings through equalization, compression, reverberation, gain, and routing. Processing order is consequential because many operations are non-commutative: in general, applying $f_2$ after $f_1$ does not yield the same signal as applying $f_1$ after $f_2$. Text2FX \cite{r96} optimizes parameters of differentiable effects against a shared text–audio embedding, providing a continuous control route without requiring free-form program generation. LLM2Fx-Tools \cite{r97} additionally predicts effect selection and ordering, and introduces LP-Fx supervision for executable effect chains. The two methods distinguish parameter estimation within a known computation from selecting the computation itself.

RIME creates paired editing instructions and outcomes using production-informed rules and the POEMS toolkit, supplying supervision for operations on existing recordings \cite{r112}. MixAgent decomposes reference-guided mixing into grouping, planning, defect detection, and numerical correction \cite{r99}. Its repair critiques train a mapping from a perceived defect to an executable adjustment; the authors also observe that generic listen-and-revise prompting can worsen mixes. The reported refinement result in Table~\ref{tab:old12} concerns this reference-guided setting. The methodological issue is whether the feedback identifies an operation that fixes the defect while retaining the other tracks’ intended relationships.

\phead{Editing an existing project} A digital audio workstation stores track identities, routing, effects, and automation. DAWZY uses executable edits and project-state tools in REAPER \cite{r98}. For a dialogue revision, a user may want to shorten a clip and update its fades while keeping a side-chain relationship intact. A script can refer to these objects explicitly and be rerun on another version of the project when the track identities still match. An editor adjusting a single fade by ear can act directly in the workstation. Scripted editing pays off when the author must apply the same decision to many clips or preserve a dependency across several revisions. The editable project makes those dependencies inspectable, and the export makes their audible effect available for review.

WavCraft delegates audio operations to processing modules, LAVE gives a person a language-assisted editing interface, and VideoAgent coordinates specialized support for video planning and editing \cite{r89,r90,r113}. Timeline-Bench assesses delivery from a brief and source footage through a final cut, including an editorial test calibrated against professional judgments. AVCodeEdit starts from supplied media and evaluates requested edits \cite{gupta2026timelinebench,chen2026avcodeedit}. If the request is to replace one take in an existing project, score the requested edit and preservation of neighboring material. When the brief asks for a finished cut, the initial choice of takes and pacing also enters acceptance.

Video composition similarly combines assets and operations on a shared timeline. Remotion \cite{r15} expresses video through React components and frame-dependent logic; HyperFrames \cite{r100} exposes programmable web-based authoring. Both provide rendering and authoring infrastructure for coding agents. Their abstractions allow a coding agent to combine generated images, captions, recorded footage, neural speech, and procedural graphics into one editable project. The quality of the program structure determines whether individual components can be replaced without broad rework. A single monolithic script may be executable but substantially less useful than modular code with clearly defined temporal and asset dependencies.

\phead{Audiovisual coordination} A shared timeline can link a formula, its narration, and an emphasis sound through one event identifier. Changing the duration of the explanation then changes the dependencies that must be recomputed: the narration endpoint, the next visual transition, subtitles, and any synchronized effects. A timestamp in source code captures the intended schedule, while the exported tracks establish realized alignment. Variable speech duration, animation easing, processing delays, and export offsets make both observations necessary. This is a common problem for audio and video: a correct local operation can violate a relationship between events or tracks.

\subsubsection{Hybrid code--neural generation}
\phead{Structured conditioning for audio} MusiConGen conditions learned audio generation on rhythmic and harmonic structure beyond text \cite{r101}. Upstream programs can specify rhythmic and harmonic controls that MusiConGen realizes acoustically. Timing and harmonic controls give the generator a structure to follow, while its output determines the resulting timbre and phrasing. Scene trajectories play a similar role in video generation.

\phead{Executable dynamic scenes} Code World Model separates persistent world state evolution from observation generation \cite{r102}; VibePrevisBench studies agent-created executable 4D Blender scenes and proxy videos \cite{r114}. In such a workflow, scene programs can control object identity, motion, camera paths and physical relationships before rendering. The delivered artifacts may include a scene project, a proxy and a final generated video. They support different forms of inspection: the scene can expose trajectories, while the rendered video reveals framing and visibility. A production pipeline should retain both when structural control is important.

VideoCoCo builds a Blender program for a described process, while Video-Coder trains an agent to produce scene drafts that condition a video generator \cite{r17,r103}. The division matters when the user changes the motion but wants to keep the visual treatment. Rerender the draft to check the new path and inspect the final frames to see which aspects the learned renderer preserved.

\phead{Structure-preserving generative rendering} WorldDraft studies whether a learned video model can realize a requested appearance while preserving a programmatic proxy's dynamics \cite{r6}. Its controlled experiments are analyzed in Section~\ref{sec:empirical}. In practice this interface allows a creator to allocate geometry and event structure to scene code while delegating textures, lighting or other appearance to a neural model. The result may still require visual correction if the renderer alters an identity, obscures an event or retains an unwanted source appearance. Inspect the scene for the intended dynamics and the rendered video for recognizable objects, visible events, and the requested appearance.

A score or trajectory specifies selected relationships, while a richer reference can carry timbre, texture, or appearance into the result. That detail helps when the creator wants to preserve it and can impede a requested change. Evaluation checks both the structure carried through the pipeline and the perceptual qualities of its output.

\begingroup\CtwoTableSetup
\begin{longtable}{@{}>{\raggedright\arraybackslash}p{\dimexpr 0.204\linewidth-1.6\tabcolsep\relax}G>{\raggedright\arraybackslash}p{\dimexpr 0.176\linewidth-1.6\tabcolsep\relax}>{\raggedright\arraybackslash}p{\dimexpr 0.230\linewidth-1.6\tabcolsep\relax}G>{\raggedright\arraybackslash}p{\dimexpr 0.170\linewidth-1.6\tabcolsep\relax}>{\raggedright\arraybackslash}p{\dimexpr 0.220\linewidth-1.6\tabcolsep-.7pt\relax}@{}}
\caption{One narration change as timing dependencies and the number of language versions grow. Every accepted export must remain synchronized.}\label{tab:old11}\\
\toprule
\CtwoTableHead{Stage} & \CtwoTableHead{Baseline} & \CtwoTableHead{Code} & \CtwoTableHead{Use} & \CtwoTableHead{Check} \\
\midrule\endfirsthead
\toprule
\CtwoTableHead{Stage} & \CtwoTableHead{Baseline} & \CtwoTableHead{Code} & \CtwoTableHead{Use} & \CtwoTableHead{Check} \\
\midrule\endhead
\bottomrule\endfoot
\CtwoStage{1}{One retime} & Clip + subtitle edit & Schedule update & \CtwoRoute{Direct} & Changed interval \\*[3pt]
\CtwoStage{2}{Later cues shift} & Move linked tracks & Anchor $\to$ picture + sound & \CtwoRoute{Code}\newline link unavailable & Adjacent cues + sync \\*[3pt]
\CtwoStage{3}{More languages} & Duplicate timeline & Reuse cues $\to$ render & \CtwoRoute{Hybrid} & Sync + pacing per cut \\
\end{longtable}
\endgroup

\subsubsection{Production constraints}
\phead{Production-aware orchestration} The cost of observing a program’s consequences may exceed the cost of authoring it. Preview resolution, selective time intervals, asset caching, dependency-aware rendering, and early constraint checks can reduce rework. A production harness needs time to render the final output and verify it. VibeVideoBench \cite{r21} explicitly requires delivery under a time limit and identifies final-render management as a major source of missing outputs. The agent must decide when to stop refining the project and start the final render.

Section~\ref{sec:method} covers learning and perceptual repair, and Section~\ref{sec:media-eval} presents the evaluation of source programs and rendered media.
\phead{Where automation pays off} Programmatic production is strongest when a late change must propagate through many related outputs. It leaves the creator with a timeline and assets that can be revised after delivery. Reviewing the storyboard and a low-resolution export gives the creator a chance to catch problems before a full render. Timing, visibility and perceived quality still need checks on the delivered media. Which checks matter follows from the intended change, such as whether the narration and its visual explanation still finish together.
\FloatBarrier

\subsection{CAD and 3D design}\label{sec:cad}
\begin{figure}[htbp]\centering
\includegraphics[width=\linewidth,height=0.76\textheight,keepaspectratio]{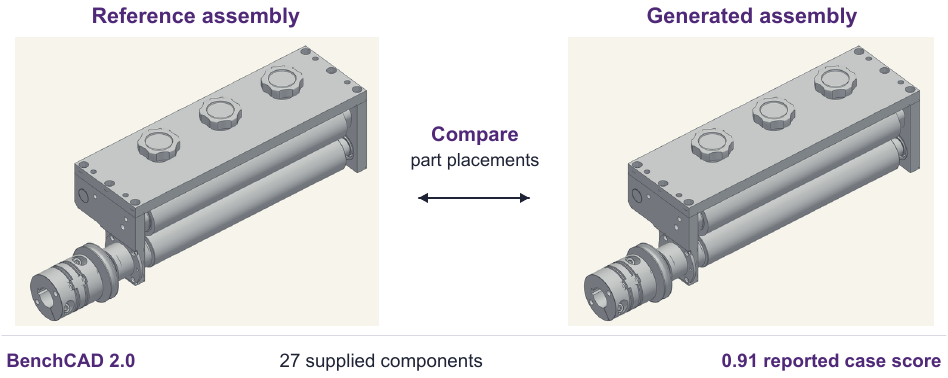}
\caption{Assembly reconstruction on BenchCAD 2.0. The inputs are individual part geometries and a dimensioned assembly drawing. The published reconstruction of this 27-part roller module receives a case score of 0.91 (\href{https://benchcad.com/blog/benchcad-2}{BenchCAD 2.0 release}).}\label{fig:old8}
\end{figure}

A four-hole flange can derive every hole center from a shared bolt-circle diameter. When that diameter changes, the geometry kernel reevaluates the construction history and keeps the holes symmetric. The benefit of code is the ability to regenerate a family of related parts from a design decision. It is most visible when a second request changes a parameter or a constraint. Figure~\ref{fig:old8} illustrates a related task: reconstructing an assembly from a drawing using supplied part geometry.

\subsubsection{Reconstruction, editing and scene construction}
\phead{What a reconstruction leaves editable} A point cloud samples a surface, while a drawing can supply dimensions and a text request can specify relations such as coaxiality. CAD-Recode recovers CadQuery programs with sketch and extrusion operations \cite{r2}. Two histories can produce the same initial solid and respond differently to the next edit. A useful handoff exposes the constraints and named features that drive the revisions the designer expects. Intent2CAD brings these choices into the target representation explicitly \cite{r127}. A designer can then change one specified feature without rebuilding related details by hand.

\phead{What geometry can verify} Kernel diagnostics and measurements locate different errors. CADSmith uses failed operations, rendered views, and solid measurements to guide repairs, while CIT-CAD checks the relationships recorded as constraints \cite{r20,r121}. For a flange, a valid solid can still have the wrong hole spacing. A geometric predicate catches that error when the intended spacing has been specified. A render helps judge the visible shape and leaves hidden clearances to dimensions or interference checks.

CADCodeVerify uses questions about rendered geometry to guide revisions, whereas CADTests expresses geometric and topological requirements as executable predicates \cite{r120,r129}. These cover different errors. A view can reveal an unexpected protrusion, while a predicate can establish whether the bore is centered. When an edit request includes speech, gestures and a mark on the model, neuralCAD-Edit tests a prior decision: which feature did the designer intend to change? The strongest tested agent returned valid geometry on 99\% of requests but reached 25\% expert acceptance, compared with 78\% for the independent expert editor \cite{perrett2026neuralcadedit}. The native editing baseline and generated-model route were different systems, so the comparison supports assessing feature selection and edit quality alongside geometric validity.

\phead{What must survive a new setting} Parametric CAD Bench v3 supplies follow-up modifications, such as adding a flange while preserving a passage and envelope \cite{r122}. Assembly can also require an interference-free insertion path, as in the Anthropic--Diode case \cite{r123}. In both settings the useful evidence comes from exercising the next operation. A related split appears in 3D scenes: WorldSmith compares edits with the original Blender asset to inspect unrelated geometry, while SceneCode exports articulated assets to test them in simulation \cite{gui2026worldsmith,r126}. The rendered view and the simulator answer different questions about the same authored scene.

The BenchCAD 2.0 roller-module example illustrates assembly from a drawing and a supplied set of 27 STEP components. The published case scores 0.91 and measures placement under the 2.0 protocol \cite{benchcad20showcase}. BenchCAD 2.1 revises the harness and the PCB scorer, so Section~\ref{sec:cad-eval} treats its evaluation separately.

For procedural scenes, 3D-GPT maps a description to modeling operations, SceneCraft uses a scene graph to drive Blender layout, and BlenderGym starts with an existing scene and checks a requested revision \cite{r124,r125,r128}. A room can look right from one camera while a named object occupies the wrong position or an articulated door fails to open. A maintained scene needs both a view that makes the edit legible and a direct check of the underlying object relation or joint. Code4Scene makes this distinction operational by measuring recovery of requested changes alongside changes to unrelated content \cite{ye2026code4scene}.

Table~\ref{tab:old14} applies these checks to the flange. The first edit can use the native feature tree. Repeated sizes and external load checks add obligations that can justify a reusable program.

DeepCAD and Text2CAD \cite{r130,r131} represent complementary sequential CAD-modeling approaches. These sequential representations expose construction histories through a restricted vocabulary of modeling operations. That restricted vocabulary makes construction history explicit for subsequent edits.

\begin{table}[htbp]\centering
\caption{One flange revision from a native size table to validation with an external solver. The outer diameter changes while the bore and bolt circle stay fixed.}\label{tab:old14}
\begingroup\CtwoTableSetup
\begin{tabularx}{\linewidth}{@{}>{\raggedright\arraybackslash\hsize=1.15\hsize\linewidth=\hsize}XG>{\raggedright\arraybackslash\hsize=0.88\hsize\linewidth=\hsize}X>{\raggedright\arraybackslash\hsize=1.15\hsize\linewidth=\hsize}XG>{\raggedright\arraybackslash\hsize=0.72\hsize\linewidth=\hsize}X>{\raggedright\arraybackslash\hsize=1.10\hsize\linewidth=\hsize}X@{}}
\toprule
\CtwoTableHead{Stage} & \CtwoTableHead{Baseline} & \CtwoTableHead{Code} & \CtwoTableHead{Use} & \CtwoTableHead{Check} \\
\midrule
\CtwoStage{1}{One diameter} & Native edit & Set parameter & \CtwoRoute{Direct} & Fixed bore/bolt circle \\[3pt]
\CtwoStage{2}{More diameters} & Configuration table & Sweep $\to$ measure & \CtwoRoute{Direct} & Size range + failures \\[3pt]
\CtwoStage{3}{$+$ External checks} & Export to solver & Sweep $\to$ solver replay & \CtwoRoute{Hybrid} & Each size + case \\
\bottomrule
\end{tabularx}
\endgroup

\end{table}
Section~\ref{sec:cad-eval} describes checks for valid geometry, adherence to design constraints, and behavior under edits.
\phead{From editable geometry to a usable part} Code reduces rework when a design will be resized, regenerated, or checked over several configurations. For a one-off shape with little stated design intent, an existing native editor can make a local correction with less setup. Before fabrication, an engineer still chooses the material, tolerances, loads and assembly conditions against which the generated part is judged. Section~\ref{sec:cad-eval} explains why a geometry match and an independent load check are useful at different stages.
\FloatBarrier

\subsection{Games, embodiment, and simulation}\label{sec:games}
A game author can build a door whose behavior lives in the engine. A robot programmer can write a skill whose behavior depends on a camera and a gripper. Both are executable, but they make different commitments. The game program defines the rule the engine should enforce. The robot program selects actions and observes whether the environment responds as expected. Generated programs can also predict transitions or define the tasks and rewards used to train a separate policy. These roles determine what can be reused, which outcomes can be replayed, and what still requires fresh observation.

Table~\ref{tab:old16} holds a single placement goal fixed and varies repetition, pose and observability to compare direct action, reusable code and operator review.
\subsubsection{Constructing worlds and testing rules}
A runnable game is useful when its rules can be tested along more than the route used to build it. Code2Games represents objects, spatial relations and interactions before adapting the project to Unreal Engine \cite{r132}. GameDevBench starts from an existing Godot project, while GameCraft-Bench asks for a complete game and replayable inputs \cite{r133,r19}. GameGen-Verifier can inject state and exercise a rule directly \cite{r134}. A door may open after a tester inserts the key into the player's inventory while remaining unreachable in ordinary play. Replay the route from the starting level to test whether the key can be obtained, then isolate the door transition to find the source of a failure. Section~\ref{sec:games-eval} distinguishes these checks from launch and delivery.

3AGameFactory-GameBench uses a playable prototype with reserved asset slots, then tests the integration code that connects generated assets to game logic. Unity, Godot, Three.js and Unreal Engine 5 expose frames, events and state traces. A missing slot, a broken mechanic and a poor asset therefore call for different revisions. The principal refinement comparison fixes the starting project and supplied assets on 13 large Unity or Unreal tasks \cite{gamefactory_bench26}.

\subsubsection{Exploration and predictive models}
Voyager stores Minecraft skills as programs over the Mineflayer interface \cite{r135}. This lets a later task call a validated procedure instead of inferring every action again. Reuse depends on the skill's preconditions. A procedure written for an available tool or a known inventory can fail in a new starting state. WorldCoder instead writes transition and reward functions that a planner can query \cite{r136}. A wrong transition matters most when the plan depends on it. Testing a skill under varied starting conditions and checking the transitions a planner actually uses expose different risks. Table~\ref{tab:old17} describes the settings used to test those roles.

\subsubsection{Training experiences and objectives}
Generating a training environment moves the programmer's work upstream. GenSim authors tasks and demonstrations for a learner. GenSim2 adds generated demonstrations for articulated objects and longer procedures, with human-labelled keypoints and screening of task solvers \cite{r137,r138}. A successful scripted demonstration establishes that the generated task can be completed. Policy evaluation tests whether the examples teach a learner to complete it from new starts. RoboUniverse-10K constructs resettable simulations, reference solutions, and verifiers in Isaac Sim from robot videos. It audits physical plausibility, resets and verifier behavior and tests transfer on held-out simulated tasks \cite{liu2026robouniverse}. These choices let researchers train over many variations that would be costly to set up by hand. Their value depends on whether the variations cover behaviors that matter outside the generated scene.

Eureka and DrEureka expose a different lever by generating reward code and, in DrEureka, simulator randomization settings \cite{r139,r140}. A reward can be executed and revised like other code, but a plausible expression can still teach the wrong shortcut. Test the resulting learner on scenarios or hardware outside reward development. The output to judge is the acquired behavior, alongside the program that shaped it.

\subsubsection{Policy construction and control}
Code as Policies generates Python logic that processes perception outputs, computes geometry, and composes control primitives; hierarchical generation supplies undefined functions. These programs can express feedback control as well as waypoint sequences, but their capabilities depend on the provided APIs and prompting examples \cite{r3}. The generated policy supplies high-level control logic, while the existing sensing and control stack supplies the underlying primitives. Physical trials test this combination of generated control logic and supplied primitives under the robot's operating conditions. Pixel Code Policy learns executable visual feature extraction, motion, and stateful task logic from demonstrations. Its evaluation covers 15 physical tasks and all 50 RoboTwin 2.0 tasks \cite{jiang2026pixelcodepolicy}.

CodeActionBench examines online programs in controlled environments \cite{r141}; ACE-CaP-0 uses development demonstrations, simulation and physical trials before evaluating frozen code \cite{r142}; SEAR studies retention and later application of executable skills \cite{r143}. The practical deployment decision is whether to retain a validated program for repeated control or continue to infer actions online. Frozen code can respond to runtime state, but changes in sensing, object configuration and available primitives can invalidate its assumptions. Operators may stage scenes, supply demonstrations, approve transitions or confirm outcomes. Deployment records should identify who stages the trial, approves transitions, and confirms the outcome. Irreversible actions require particular attention to those approvals.

Retaining a program makes sense when the same contract recurs and the executor supplies the observations needed to check it. The game author often controls the rules and can replay a test exactly. On hardware, the robot can begin from a changed object pose or encounter a slipped grasp. The program needs runtime checks, and trials need to cover those states. That difference explains why a script that works in a staged demonstration is a starting point for deployment, while a game replay can be a useful regression test from the first revision.

\begin{table}[htbp]\centering
\caption{One robot placement as repetition, pose variation, and observability change. All routes face the same placement and clearance check.}\label{tab:old16}
\begingroup\CtwoTableSetup
\begin{tabularx}{\linewidth}{@{}>{\raggedright\arraybackslash\hsize=1.15\hsize\linewidth=\hsize}XG>{\raggedright\arraybackslash\hsize=0.88\hsize\linewidth=\hsize}X>{\raggedright\arraybackslash\hsize=1.15\hsize\linewidth=\hsize}XG>{\raggedright\arraybackslash\hsize=0.72\hsize\linewidth=\hsize}X>{\raggedright\arraybackslash\hsize=1.10\hsize\linewidth=\hsize}X@{}}
\toprule
\CtwoTableHead{Stage} & \CtwoTableHead{Baseline} & \CtwoTableHead{Code} & \CtwoTableHead{Use} & \CtwoTableHead{Check} \\
\midrule
\CtwoStage{1}{One staged trial} & Online plan & Fixed routine & \CtwoRoute{Direct} & Placement + clearance \\[3pt]
\CtwoStage{2}{Repeated trials} & Reuse native action & Reuse routine & \CtwoRoute{Direct}\newline if replayable & Pass per trial \\[3pt]
\CtwoStage{3}{Visible pose shifts} & Replan from pose & Sense $\to$ set target & \CtwoRoute{Code}\newline tested range & Boundary poses \\[3pt]
\CtwoStage{4}{Unreliable pose} & Inspect + restage & Stop $\to$ report state & \CtwoRoute{Review} & Operator checks pose \\
\bottomrule
\end{tabularx}
\endgroup

\end{table}

The different program roles imply different deployment requirements, from coherent gameplay to physically successful control. Detailed protocols are centralized in Section~\ref{sec:games-eval}.
\phead{Deployment boundary} A game handoff can include the project, its assets, and replay traces for important rules. A robot handoff needs the verified range of starting states, supported sensing and control primitives, and recovery conditions. Use simulation to explore variations cheaply and trials on the deployed platform to assess the behavior that depends on hardware.
\FloatBarrier

\subsection{Research software and scientific workflows}\label{sec:science}
A coding agent can turn a proposed scientific procedure into something another researcher can inspect and run. The same capability serves different purposes. A simulation configuration declares what is being modeled, a generated equation proposes what relation to test, and a proof script constructs a derivation. The useful contribution is an inspectable connection between the claim and the procedure that produced the evidence. Table~\ref{tab:old18} follows one estimate and figure from archived replay through reconstruction and then to a sensitivity analysis.

What the code changes also determines how the result can be interpreted. A changed seed measures variability in a fixed experiment. A changed function proposes a new hypothesis for the same observations. A changed formal statement poses a new proof obligation. Keeping those choices distinct gives downstream execution a clear scientific question to answer.

\begin{table}[htbp]\centering
\caption{One scientific estimate and figure as the replay route and scope of the analysis change. The data and target estimand remain fixed.}\label{tab:old18}
\begingroup\CtwoTableSetup
\begin{tabularx}{\linewidth}{@{}>{\raggedright\arraybackslash\hsize=1.15\hsize\linewidth=\hsize}XG>{\raggedright\arraybackslash\hsize=0.88\hsize\linewidth=\hsize}X>{\raggedright\arraybackslash\hsize=1.15\hsize\linewidth=\hsize}XG>{\raggedright\arraybackslash\hsize=0.72\hsize\linewidth=\hsize}X>{\raggedright\arraybackslash\hsize=1.10\hsize\linewidth=\hsize}X@{}}
\toprule
\CtwoTableHead{Stage} & \CtwoTableHead{Baseline} & \CtwoTableHead{Code} & \CtwoTableHead{Use} & \CtwoTableHead{Check} \\
\midrule
\CtwoStage{1}{Clean replay} & Run archive & Reconstruct & \CtwoRoute{Direct} & Estimate + figure \\[3pt]
\CtwoStage{2}{Missing state} & Restore manually & Pin inputs $\to$ rebuild & \CtwoRoute{Code}\newline if checkable & Reference result \\[3pt]
\CtwoStage{3}{$+$ Sensitivity} & Duplicate analysis & Vary assumption $\to$ rerun & \CtwoRoute{Hybrid} & Paired change + estimand \\
\bottomrule
\end{tabularx}
\endgroup

\end{table}
\subsubsection{Experimental programs and executable hypotheses}
AI Scientist-v2 records each experiment as a search-tree node containing a plan and a Python implementation. An execution error can lead to a child node that attempts a repair. After a successful run, measurements and plots help determine which branch to pursue. The relationship between nodes also specifies what comparison is being made. An ablation changes a component of the parent experiment, a replication changes its random seed, and an aggregation step generates code to summarize repeated runs. A numerical difference between nodes consequently has different interpretations depending on the edit that produced the child. Differences across seeds bear on the variability of a result, while a change following an ablation bears on the contribution of the component removed \cite{r144}.

When a paper specifies the method in advance, the target for revision comes from the paper. Lin et al. use one agent to review intermediate artifacts against the instructions for each generation step and another to revise them. At the coding stage, those instructions include implementing the method described in the paper and using the configuration established during planning \cite{r153}. In both workflows a revision needs a reference. The published method supplies it for an implementation repair. For an exploratory branch, the parent configuration and the intended intervention together specify what the new run can be compared with.

AlphaEvolve searches over executable programs by mutating their code and using evaluator scores to select the next candidates. It found a procedure for multiplying two $4\times4$ complex matrices with 48 scalar multiplications \cite{novikov2025alphaevolve}. In symbolic regression, the generated program can represent the scientific hypothesis itself. In LLM-SR, the model writes functions that express candidate equations. Each function specifies how measured variables interact. For a candidate $p$, the optimizer can fit its coefficients by minimizing squared error,

\begin{equation}\widehat{\theta}_p\in\arg\min_\theta\sum_{(x_i,y_i)\in D_{\mathrm{fit}}}(y_i-p(x_i;\theta))^2.\end{equation}
Here $D_{\mathrm{fit}}$ contains the observed input--target pairs $(x_i,y_i)$, and $\theta$ denotes the numerical coefficients of candidate program $p$. The optimizer fits the numerical coefficients of a fixed candidate. The model proposes new structures, each of which represents a different hypothesis \cite{r145}.

Where a reference expression is known, its structure provides a further target alongside held-out predictive accuracy. LLM-SRBench includes transformed and synthetic problems to reduce the advantage of recognizing familiar equations. Across its 239 problems the best system evaluated by the authors achieved 31.5\% on their model-judged symbolic-accuracy measure \cite{r154}. A structural match under that protocol, a low prediction error, and agreement with a new physical measurement answer different questions. To distinguish two plausible formulas experimentally, a researcher needs observations where the predictions diverge.

\subsubsection{From simulation to physical measurement}
In computational fluid dynamics, the generated artifact may specify the problem while an established numerical package solves it. ChatCFD produces OpenFOAM case files, including initial and boundary conditions. An executable choice can describe an unintended flow. In an airfoil case, for example, a generic inlet or outlet treatment can take the place of the prescribed freestream conditions. The solver can then converge on a solution to the problem it was actually given. Fan et al. report that 82.1\% of 315 benchmark cases ran successfully and 68.12\% of the same 315 met their physical-fidelity criterion. Inspecting the generated case helps relate a discrepancy in the flow to the particular condition the program imposed \cite{r146}.

The Quantum ESPRESSO task in FrontierSWE v2 assigns the model part of the solver itself. From public cases and expected outputs, the agent is asked to implement the self-consistent-field core of pw.x, Quantum ESPRESSO’s electronic-structure solver, in Rust. A separate evaluator rebuilds the submission and tests perturbed cases against reference results. It also checks relations between the submitted program’s own outputs, including consistency between forces and changes in total energy \cite{r147}. For atomic configuration $R$, let $e_{i\alpha}$ select coordinate $\alpha$ of atom $i$. A central-difference illustration of the check is

\begin{equation}F_{i\alpha}^{\mathrm{code}}(R)\simeq-\frac{E(R+h e_{i\alpha})-E(R-h e_{i\alpha})}{2h}.\end{equation}

Here $E$ is the total energy computed by the submitted solver. All other inputs and numerical settings are held fixed as the selected coordinate is displaced. The displacement must be small enough to approximate a local derivative and large enough for the energy difference to be resolved. A mismatch can expose a force implementation inconsistent with its own energy calculation. A common error in both routes may still preserve the relation, which explains the value of the reference calculations alongside this test.

\begin{figure}[htbp]\centering
\includegraphics[width=\linewidth]{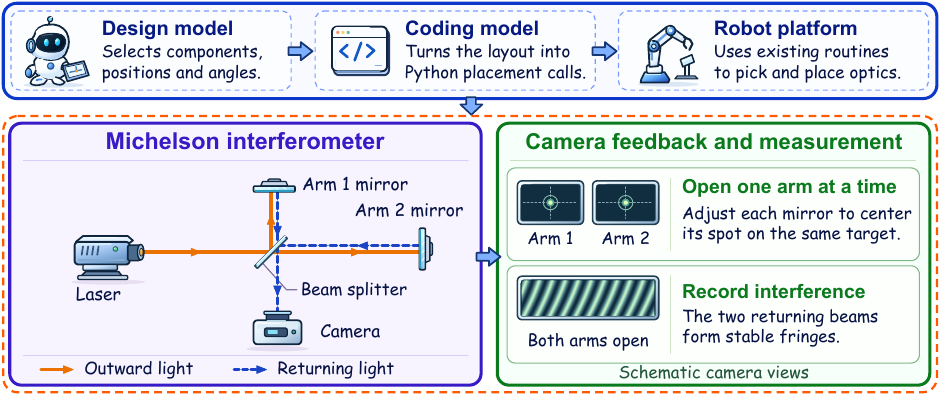}
\caption{Program-mediated alignment of a Michelson interferometer. A camera guides alignment of each arm separately and records interference with both arms open. Camera views are schematic. Uddin et al.\ \cite{r148} show the experimental fringe image in their Figure~3A.}\label{fig:old10}\label{fig:old11}
\end{figure}

In a laboratory, a generated program can help produce the observation against which a design is judged. Uddin et al. asked a system to lay out a Michelson interferometer for a specified direction of the incoming laser beam. A design model returned component identities, positions, and orientations. A coding model translated these into a Python routine invoking existing functions for identifying, picking up, and placing components. Placement alone left a fine-alignment problem. The platform used camera feedback, blocking each arm in turn to center the beams, and adjusted the mirrors. With both arms open, the camera recorded a stable interference pattern \cite{r148}. Figure~\ref{fig:old10} shows why the camera is informative at two stages. It first supplies a geometric observation about an individual beam and then records a response that depends on both optical paths. As in the embodied systems of Section~\ref{sec:games}, the program acts through a physical interface. Here the outcome of interest is an optical measurement made with the assembled instrument.

\subsubsection{Reconstructing published results}
Code is particularly valuable when a colleague needs to rerun a result after moving the project to another environment. PaperBench asks agents to reconstruct the implementation from a paper and replay it on a fresh machine. CORE-Bench also tests scenarios that start from the authors' archived artifacts \cite{r155,r156}. Those starting points impose different work: reading a saved value, restoring an environment, or reconstructing the procedure. The researcher can ask for a named result and inspect the exact inputs and commands that regenerated it. Section~\ref{sec:science-eval} compares the protocols used to judge these outcomes.

Fresh execution and diagnosis address different problems. Muttakin et al. could execute 40 of 100 published packages but reproduce the reported results in 14 \cite{r157}. Zhang and Zhu inserted faults that left packages executable, including some that preserved the reported estimate \cite{r158}. A successful replay can therefore be followed by an inspection of how the result was obtained. Versioned scripts and input snapshots make it possible to localize a discrepancy to an assumption, a transformation, or a dependency.

Earlier studies of research notebooks show why reading a stored output and regenerating it are separate tasks. A saved figure may come from a cell that used a variable defined later on the page or from a definition subsequently edited in the running session. Pimentel et al. document how execution order, hidden state, and missing dependencies interfere with notebook re-execution. Wang et al. approach restoration as a program-analysis problem, looking for an environment and cell order that can regenerate the stored results \cite{r159,r160}. When an agent converts such a notebook into a script, starting it in a clean interpreter tests whether the script reconstructs the state that produced the plotted value.

PaperBenchX extends fresh-environment reproduction to 93 tasks across 12 research areas. Its weighted rubrics check which requested results are recovered after clean replay, including cases that reproduce only part of a paper \cite{wu2026paperbenchx}. Cosmological parameter inference illustrates what a reconstruction can recover when the computations themselves differ. Laverick et al. used cmbagent to reconstruct parameter constraints from the Atacama Cosmology Telescope (ACT) Data Release 6 measurements of gravitational lensing of the cosmic microwave background. The system drew on curated research papers and software tutorials, generated Cobaya configurations and code to launch Markov chain Monte Carlo jobs, and ran the sampling workflow. A researcher reviewed the agents’ proposals throughout and approved execution after inspecting the scripts. The domain software supplied the likelihood and numerical calculations. The generated code connected those components into an analysis of a particular dataset \cite{r149}.

The new analysis used neural-network emulators in classy\_sz to accelerate theoretical predictions, while the original analysis used CAMB. In subsequent sessions, the system retrieved the public ACT chains and plotted their parameter contours beside those from the new runs. The authors report nearly overlapping contours and attribute the small remaining differences to numerical precision settings \cite{r149}. Individual draws from two stochastic runs can differ even when they represent similar posterior distributions. The relevant comparison here concerns the parameter constraints. Regenerating the plot would require the plotting script and its input chains. Investigating a difference between the chains also requires the data release, likelihood, theory implementation, and sampling configuration. Workflow Run RO-Crate provides a general way to associate an execution with its software, parameters, inputs, and outputs, making these dependencies available for inspection \cite{r161}.

\subsubsection{Sensitivity to the analysis program}
Reconstructing one analysis asks how closely it recovers a specified result. Generating several analyses allows a different question to be asked of the same observations. Bertran et al. held the dataset, hypothesis, and estimand fixed within each task. The estimand is the quantity all the programs are intended to estimate. They varied the underlying language model and the prompt specifying the analyst’s role, and each agent wrote and ran its own analysis. An AI auditor read the execution record, code, and outputs to screen for methodological problems, including departures from the intended estimand. Across the three study tasks, 3,303 of 4,946 runs passed the authors' methodological screening \cite{r150}.

The American National Election Studies (ANES) case illustrates how analysis programs can yield different estimates for a fixed research target \cite{r150}. The domain-level question is which program choices preserve the intended estimand.

Maintaining scientific software adds a different acceptance criterion. SWE-bench Science pairs repair tasks with and without explicit scientific guidance while retaining the repository and executable engineering context \cite{xu2026swescience}. A familiar pattern in numerical work is a patch that makes a test pass under one unit convention while leaving callers that use another convention inconsistent. Evaluate the scientific invariant on cases held back from implementation and ask a domain expert to review any proposed change in the underlying assumption.

\subsubsection{Formal proof and statement review}
A proof assistant supplies an execution environment with a different kind of feedback. In Lean, a tactic script operates on a proof state. It may discharge a goal or replace it with obligations that carry local hypotheses. Elaboration constructs a proof term p, and the kernel checks a judgment conventionally written \ensuremath{\Gamma} \ensuremath{\vdash}p : T. Here T is the proposition as formalized and \ensuremath{\Gamma} supplies the relevant declarations and assumptions. The script is a procedure for constructing the term. A reader with the formal development can run the kernel on the proof term and check the derivation directly \cite{r162,r163}.

Intermediate statements can organize learning as well as proof development. To construct cold-start training data for DeepSeek-Prover-V2, Ren et al. recursively solved subgoals, assembled their proofs into a complete derivation, and paired that derivation with the reasoning that motivated its decomposition \cite{r164}. During a proof project, an intermediate statement gives different contributors a shared interface. Anthropic asked a team of 1,000 agents running an early version of Claude Fable 5.2 to reconstruct a Lean proof of Fermat’s Last Theorem. It supplied the final statement, 59 intermediate targets and their definitions, a brief outline of the classical route, and 47 lemmas from an earlier formalization. Agents split difficult targets further, checked proofs locally, and contributed them to a shared repository. Anthropic reports that the final theorem checked. Some supplied milestones lay on alternative routes and were unnecessary for the completed proof \cite{r151}. The starting materials consequently matter as much as the final check when assessing which parts of the argument the team supplied.

Reviewing the formal assumptions can reveal a mismatch with the original problem even when the kernel accepts the proof. PutnamBench is a benchmark of formalized competition problems introduced by Tsoukalas et al. \cite{tsoukalas2024putnambench}. In their evaluation of DeepSeek-Prover-V2, Ren et al. initially counted 49 solutions. They retained 47 after excluding two problems with misformulated statements \cite{r164}. Their separate analysis of a periodic-word problem in an earlier release of CombiBench \cite{liu2025combibench} shows how such an error can arise. The intended premise says that N is the smallest positive period of a word W. Its encoding ruled out every natural-number period $k<N$, including zero. But $W(i+0)=W(i)$ holds for every i. When $N>0$, the premise contradicts itself and permits a proof of the conclusion without the intended combinatorial argument. Restoring the restriction $0<k<N$ changes the proof obligation \cite{r164}.

Statement review can also lead to a new research proof. In AlphaProof Nexus, agents can propose auxiliary lemmas, edit a Lean development in permitted regions, and use feedback from Lean or a specialized prover to resolve subgoals. Tsoukalas et al. report that their system solved nine of the 353 then-formalized Erdős problems it attempted. Experts reviewed the solved statements against the original conjectures. In problem 125, concerning sums of integers with restricted digit representations, expert review changed the formal target from natural density to lower density. The agent then proved that the lower density is zero. This leaves open whether the proportion of integers in the set converges to zero or has no limit. The corrected proof thus answers the intended question while leaving the existence of the natural-density limit unsettled \cite{r152}.

Scientific evaluation protocols appear in Section~\ref{sec:science-eval}.

\phead{What to hand off to a researcher} Preserve the input snapshot, assumptions, software versions, and execution commands with the output. For a simulation, attach an independent result or physical measurement against which the model can be checked. For an analysis, identify the estimand and the operations that transform the data. For a proof, record the formal statement and assumptions alongside the verified derivation. A collaborator should be able to rerun the procedure and trace why the result supports the intended claim.
\FloatBarrier

\subsection{Comparative perspective}\label{sec:compare}
A program earns its role when it makes a task easier to control, check or repeat. The relevant comparison changes with the request. Choosing a camera path and confirming what the audience sees involve different evidence. Rebuilding a chart with new data and repeating an approved payment differ in what another execution can do. Table~\ref{tab:old19} pairs domains around three decisions: express a shared relation, distinguish plausible failures, and repeat safely. The comparisons below use those distinctions to explain which interface fits a task.

\begin{table}[htbp]\centering
\caption{Three cross-domain decision rules. Each pair exposes a shared reason to program and the condition that limits the choice.}\label{tab:old19}
\begingroup\CtwoTableSetup
\begin{tabularx}{\linewidth}{@{}>{\raggedright\arraybackslash\hsize=1.07\hsize\linewidth=\hsize}XG>{\raggedright\arraybackslash\hsize=0.95\hsize\linewidth=\hsize}X>{\raggedright\arraybackslash\hsize=0.98\hsize\linewidth=\hsize}XG>{\raggedright\arraybackslash\hsize=0.96\hsize\linewidth=\hsize}X>{\raggedright\arraybackslash\hsize=1.04\hsize\linewidth=\hsize}X@{}}
\toprule
\CtwoTableHead{Test} & \CtwoTableHead{Pair} & \CtwoTableHead{Gain} & \CtwoTableHead{Limit} & \CtwoTableHead{Use} \\
\midrule
\textbf{Express relation} & Flange / linked chart & One edit $\to$ dependent updates & Native binding already works & Keep link or script across tools \\[3pt]
\textbf{Distinguish failure} & Grasp / prediction & Intermediate state / new input & Same final state / same fit & Add a discriminating observation \\[3pt]
\textbf{Repeat safely} & Report / order batch & Reuse procedure & Interface drift / second write & Revalidate / confirm committed state \\
\bottomrule
\end{tabularx}
\endgroup

\end{table}

\begin{surveybox}{What to Hand Off}
\textbf{Editable artifact.} For a chart, retain the source data, transformation, and rendering instructions so another person can update a value and check the resulting view.
\par\smallskip
\textbf{Constructed environment.} For a playable level, retain the rules, assets, and starting state so another person can replay a test and inspect the resulting behavior.
\par\smallskip
\textbf{Operation on an existing system.} Retain the relevant starting state, the requested change, and the evidence from the resulting records. These records let another person verify the update without repeating a write.
\end{surveybox}

\textbf{What can the program control?}  A flange model can put the bolt pattern behind a single dimension, so a later edit propagates through geometry that shares that parameter. A video program can give several shots a common camera path, but the renderer still determines surface appearance. The WorldDraft checks in Table~\ref{tab:comparative-evidence} show that appearance can cross that boundary even when the specification aims to control motion \cite{r6}. A program is a good interface for a relationship the runtime can express. A learned generator or a manual tool remains useful for texture, visual judgment or other choices the programmable surface leaves open.

\textbf{Which checks can distinguish causes?}  A repository test can isolate a failed function call from a semantic regression. In a tabletop routine, logs identify the commanded position and sensing establishes where the object stopped. A correct command followed by an incorrect final position points toward execution, while the wrong target points back to interpretation. The same distinction applies to displays. A scene predicate can confirm that an object exists, and a camera view can establish whether it is visible \cite{r114}. Output checks that measure different requirements can locate a failure and guide a change to the responsible component. A single success score records the outcome and leaves these causes unresolved.

\textbf{What changes on the next run?}  Re-rendering a chart from a fixed snapshot usually produces a replacement artifact. Repeating a workflow against a live application can create a second record or operate on newly changed inputs. Chart updates benefit from a parameterized source and independent data checks. Live operations benefit from the same explicit dependencies, along with recorded effects and a decision about when retries are allowed. For one-off tasks, a direct GUI action can avoid writing and maintaining a script. For recurring jobs, the program makes the procedure reusable when the system exposes suitable state and controls. A mixed interface can use code for the run and leave unresolved choices or authorization to the user.

\textbf{What can transfer across domains?}  A browser script uses browser-specific operations. A procedure for tracing dependencies can be adapted to a CAD runtime. When an agent identifies the records behind a chart total or the features controlled by a CAD dimension, it uses the same idea to find what an edit will affect. To test transfer, compare the agent with and without that procedure on a new task using the same target runtime and acceptance checks. Section~\ref{sec:discussion-transfer} develops this comparison.

The application results lead to three recurring comparisons. In repository repair and live software operation, success often depends on access to the affected state and the ability to check the write. In documents, media, and CAD, an editable deliverable has value when a subsequent request can exercise a retained dependency. In games, robots, and scientific workflows, the same program can support replay while external observation determines whether it captures the behavior, movement, or measurement of interest. These differences explain why an application study needs to report what the program controls, what it leaves to the existing system, and which outcome was independently checked.

\FloatBarrier
\section{Discussion and Future Directions}\label{sec:open}

Operating systems, browsers, game engines, and design tools support very different kinds of production, yet all run on code. At the machine level, their instructions are encoded in binary. The variety of systems built on this common representation suggests a broader question. For any object or process in the physical world, could a sufficiently long but finite binary encoding fully represent its structure, state, and evolution?

\begin{figure}[htbp]\centering
\includegraphics[width=\linewidth]{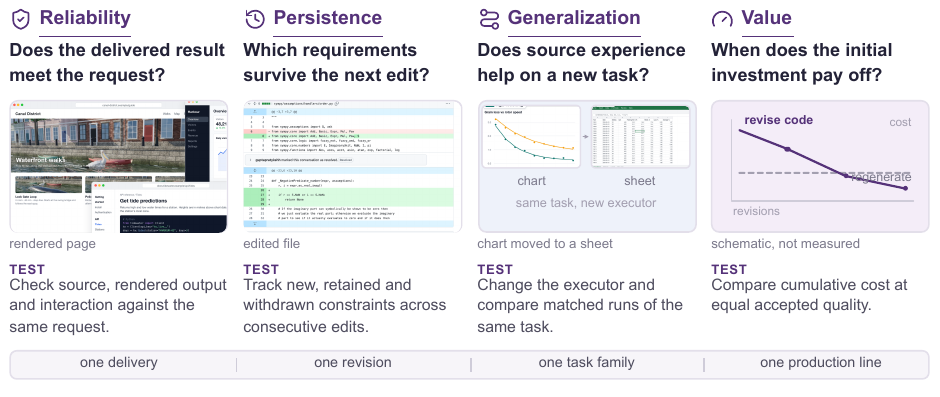}
\caption{Four questions for research on code-mediated generation, derived from the seven application domains. Each pairs a claim about the value of code with a way to test it.}\label{fig:old15}
\end{figure}

We leave this as an open conjecture. For Code2Anything, a tractable question comes first. What must code capture to produce an artifact, reproduce a behavior, or bring about a particular change in the world? As models become better at writing executable representations, using domain tools, and revising their code after observing the outcome, more kinds of production may become accessible through coding. Figure~\ref{fig:old15} identifies four practical questions that help assess where this approach has value.

\subsection{The Reach of Digital Representation}\label{sec:discussion-reliability}

Code can represent an object's structure, current state, and rules of change. A door illustrates the difference. Geometry describes the door and its hinges, a joint constraint specifies how it can rotate, and interaction rules determine what happens when it is unlocked, pushed, or blocked. Geometry and motion may suffice for an animation. A robot opening the same door also needs to locate the handle, determine the door's current state, and observe whether the door moves when it applies force.

A complete representation of the object and a sufficient representation for a task pose different research questions. The latter can be tested by varying what the code captures and observing the effects. Which properties must be represented for the desired behavior to persist under new conditions? When does an omitted property change the outcome? Executable code makes those choices testable. We can change one modeled relation, run the system again, and observe the consequences.

\subsection{From Generating Artifacts to Generating Production Processes}\label{sec:discussion-persistence}

When code specifies how an artifact is made, one generation can yield a workflow for subsequent tasks. A data-driven video, for example, can organize metric calculation, charts, narration, and timing within the same project. When new data arrive, the workflow updates the chart and its explanation. It can also produce versions in different languages or aspect ratios while retaining the underlying content structure. Code maintains the dependencies among those steps and coordinates their updates.

We expect this approach to be especially valuable when production involves recurring revisions, multiple versions, or delivery across media. As more production steps can be organized through code, the speed at which models generate and revise usable code may become a bottleneck for overall productivity. Evaluation should follow the workflow beyond its first deliverable. Can it accept new inputs, accommodate a changed requirement, or produce an acceptable version after someone else takes over? Work on visual artifact editing finds that executable representations support edits involving dependencies, while inferring dependencies left implicit in the request remains difficult~\cite{r168}.

\begin{figure}[htbp]\centering
\includegraphics[width=\linewidth]{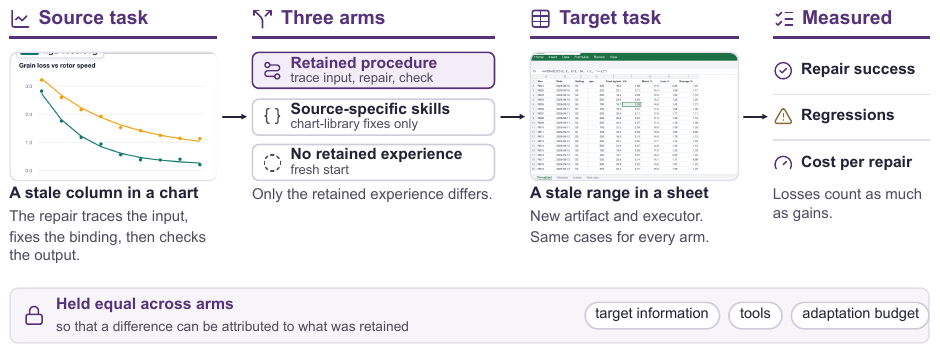}
\caption{A proposed transfer study. A chart repair supplies a dependency-tracing procedure. On a spreadsheet with a broken range, compare access to that procedure, source-specific skills, and no retained experience. Use the same target cases and budgets to identify both useful and harmful transfer.}\label{fig:old16}
\end{figure}

\phantomsection\label{sec:discussion-transfer}
The value of a reusable procedure also depends on what carries over to another setting. Figure~\ref{fig:old16} illustrates how to test whether a dependency-tracing procedure learned from a chart repair helps on a spreadsheet task. Compare access to the procedure, access to source-specific skills, and a fresh start under the same target conditions and budget.

\subsection{From Digital Representation to Physical Production}

In a digital environment, code can update the state maintained by the engine. In a physical environment, devices act on the world and sensors return partial observations of the result. Parts vary within tolerances, instruments drift, and relevant details may be occluded. Code therefore also has to specify what to observe next, how that observation should inform the next action, and when the existing plan should be revised.

Optical alignment provides a concrete example. A recent system combines optical layout design, robotic assembly, vision-based alignment, and measurement. After assembly, the system uses observations to assess alignment and refine it. A further step would be to use physical measurements to identify which assumptions in the executable representation need revising. Part inspection, instrument configuration, and precision alignment are suitable early test cases because they have measurable targets and provide separate evidence for detecting a deviation, diagnosing its cause, and recovering from it. The optical system demonstrates parts of this loop in a controlled setting (\href{https://pmc.ncbi.nlm.nih.gov/articles/PMC13488923/}{AI-driven robotics for optics}).

\subsection{Emerging Applications and Future Directions}\label{sec:discussion-value}

The following scenarios share a division of labor. A model writes or revises high-level logic when needed, while an engine, controller, renderer, or scientific tool executes it at the appropriate timescale. The question in each case is what this division makes possible for the user.

\phead{Game worlds with rules that can change during play} A game can offer greater freedom by allowing players to introduce actions with persistent consequences. For example, after a player builds a dam upstream, the system could add rules governing how the dam affects water flow, farmland, and the routes of non-player characters. Recent programmable world models already separate persistent state updates from visual generation (\href{https://arxiv.org/abs/2609.10540}{Programmable World Model}). We anticipate that a coding agent could extend local rules during play while the engine continues to handle real-time interaction and physics. A key test is whether the new rules coexist with existing mechanics and yield consistent effects when the player returns to the world later.

\phead{Embodied tasks that can recover from unexpected events} To put away objects in an unfamiliar kitchen, a robot may need to check whether a cabinet opens, determine whether an object fits, and decide whether to inspect, try another approach, or pause when a drawer jams. Generated code can specify the order, conditions, and recovery steps that connect existing skills. The controller executes the motions. Progress can be measured by whether the same task is completed across changed layouts, unseen objects, and recoverable failures.

\phead{Video production through editable scenes} To move a stage light behind a performer and to their left, a coding agent can update the light's position in the scene. The renderer then resolves shadows, reflections, and the effect of the edit across relevant shots. Reusing the scene, assets, and camera settings could reduce the cost of repeated revisions. When a video model supplies the appearance, the output also has to preserve the prescribed motion, events, and camera trajectory. A useful comparison would measure end-to-end cost and human review effort across several revisions at matched visual quality~\cite{r6}.

\phead{Scientific workflows that select the next computation or experiment} In thermal design, a model could combine physical models, solvers, and experimental tools in a workflow that adapts to intermediate results. Low-cost simulations could screen candidates, higher-fidelity simulations could resolve close cases, and physical experiments could distinguish predictions that remain plausible. Code makes the decision about where to spend the next unit of computation or experimental effort explicit and executable. The gain can be tested under matched budgets by measuring time to a target prediction error or how early the workflow detects that an assumption conflicts with measurements (\href{https://doi.org/10.1145/3801959}{Multi-Fidelity Methods for Optimization}, and \href{https://www.nature.com/articles/s41586-026-10898-6}{Designing Physics Experiments with Artificial Intelligence}).

Whether finite binary representations can fully describe the world remains open. The nearer research agenda is to identify which relationships must be encoded, which tools can realize them, and what observations can guide their revision. Progress on these questions will show which new worlds, actions, images, and forms of scientific evidence can be produced through coding.

\FloatBarrier
\section{Conclusion}

This survey examined how coding agents use code as an interface for generation and control across seven application domains. Code makes selected rules, operations, and dependencies explicit, while domain tools turn them into artifacts, environments, and actions. Across these domains, the evidence for success comes from what the system produces or changes, what it preserves during revision, and what can be reused when the task or environment changes.

The directions in Section~\ref{sec:open} point to a shift from generating individual outputs to generating workflows that can keep producing and adapting those outputs. A game engine could run new rules introduced during play. A robot could revise how it combines skills after an unexpected observation. A video could be revised by changing the scene that produced it, with the change carried across shots. A scientific workflow could use intermediate results to choose the next simulation or experiment. In each case, the model writes and revises the logic, while the downstream tools execute it at their own timescales. As more of the workflow takes this form, the speed at which agents can generate and revise usable code may become a bottleneck for production.

Whether a finite binary encoding can fully represent any object or process in the physical world remains open. A concrete research question follows from that conjecture. Which relationships must code capture for a tool to reproduce a desired behavior, and which observations would reveal that an assumption needs to change? Answering this question in both digital and physical settings will help establish how far code can extend as a production interface.

\FloatBarrier

\FloatBarrier
\clearpage
{\small\setlength{\bibsep}{0.5pt plus 0.3pt}\bibliographystyle{unsrtnat}\bibliography{references}}
\end{document}